\documentclass[10pt,twocolumn,letterpaper]{article}

\usepackage[pagenumbers]{cvpr}

\usepackage{cuted} %

\usepackage{currfile} %

\usepackage{caption} %

\usepackage{tabularx}
\usepackage{multirow}
\usepackage{nicematrix}
\usepackage{tikz}
\usepackage{pgfplots}
\pgfplotsset{compat=1.18}
\usetikzlibrary{arrows.meta,positioning,fit}
\usepackage{xspace}
\newcommand{\project}{\mbox{SolarWM-Lite}\xspace}
\newcommand{\solarmodel}{\mbox{SolarWM-H3-Lite}\xspace}
\newcommand{\solarbaseline}{\mbox{SolarWM-H3}\xspace}

\usepackage[T1,OT1]{fontenc}
\usepackage{fontawesome5}

\definecolor{cvprblue}{rgb}{0.21,0.49,0.74}
\usepackage[pagebackref,breaklinks,colorlinks,allcolors=cvprblue,hypertexnames=false]{hyperref}

\def\confName{CVPR}
\def\confYear{2027}

\definecolor{solarbronze}{HTML}{8B6B3F}
\title{\textcolor{solarbronze}{SolarWM-Lite:} Less Is More for Interactive World Models}
\newcommand{\reportdate}{2026.12}
\newcommand{\projectwebsite}{https://junchao-cs.github.io/SolarWM-Web/}
\newcommand{\authormark}[1]{\textsuperscript{#1}}
\author{%
  Junchao Huang\authormark{1,2},\enspace Shengju Qian\authormark{4},\enspace
  Zixin Zhang\authormark{6},\enspace Zhuoran Zhao\authormark{5,6}\\ Guian Fang\authormark{3},\enspace
  Dongyue Lu\authormark{3},\enspace Xinye Li\authormark{4},\enspace Yue Su\authormark{7},\enspace
  Xianghao Kong\authormark{5},\enspace Yihua Du\authormark{6}\\
  Zhuotao Tian\authormark{2},\enspace Xinting Hu,\enspace Shaoshuai Shi,\enspace
  Xin WANG,\enspace Li Jiang\authormark{1,2,\textdaggerdbl}}
\newcommand{\affiliations}{%
  \authormark{1}CUHK-SZ\quad \authormark{2}SLAI\quad \authormark{3}NUS\quad
  \authormark{4}CUHK\quad \authormark{5}HKUST\quad \authormark{6}HKUST-GZ\quad
  \authormark{7}HKU}
\hypersetup{
  pdftitle={SolarWM-Lite: Less Is More for Interactive World Models},
  pdfauthor={Junchao Huang, Shengju Qian, Zixin Zhang, Zhuoran Zhao, Guian Fang,
    Dongyue Lu, Xinye Li, Yue Su, Xianghao Kong, Yihua Du, Zhuotao Tian,
    Xinting Hu, Shaoshuai Shi, Xin WANG, Li Jiang}}
\input{frontmatter}

\begin{document}
\maketitle
\begin{strip}
\centering
\includegraphics[width=\linewidth]{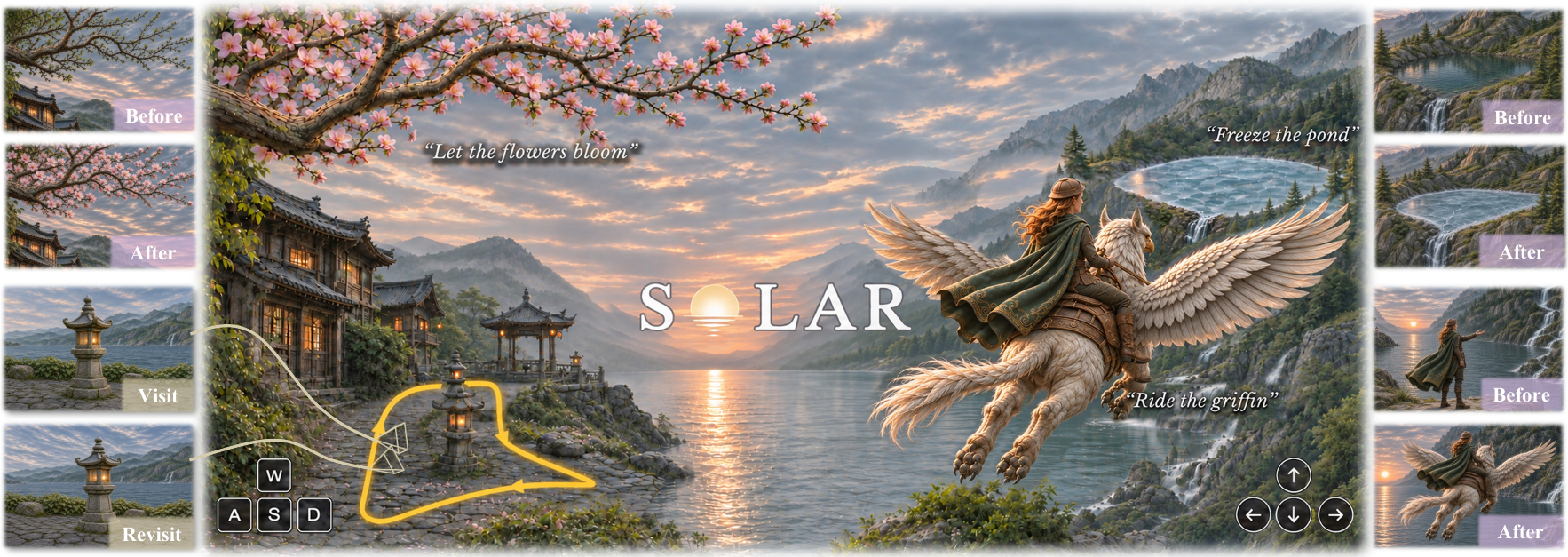}
\captionsetup{hypcap=false}
\captionof{figure}{\textbf{\project: less is more.}
Using 67k curated clips (under 5\% of the original corpus) and one-fifth of the bidirectional training steps, \solarmodel reduces FVD by 23\%.
Its bidirectional model and four-step student with Memory LoRA rank first among compared models on WBench and Orbia, respectively.
The student supports real-time keyboard camera control at 768p and 24.4\,FPS.
Plug-in Event and Memory LoRAs are trained on the Stage~1 model and transferred to the Stage~2 student without further distillation.}
\vspace{2mm}
\captionsetup{hypcap=true}
\label{fig:\currfilebase}%
\end{strip}

\begin{abstract}
Interactive video world models are usually improved with more data and more training steps, and each new capability often requires re-running the full pipeline of bidirectional training, teacher-forced training, and DMD.
We present \project, a training framework, and \solarmodel, its 33B camera-controlled world model.
For data, we curate 67k clips, under 5\% of a 1.43M-clip corpus, balancing event-rich dynamics, aligned audio, and clean camera motion.
This reduces FVD by 23\% with one-fifth the bidirectional adaptation steps while preserving MiniMax-H3's native audio-video and text-prompted event generation capabilities.
For capabilities, we train each LoRA once on the teacher-forced causal model and plug it directly into the distilled 4-step student, adding text-triggered events or scene memory without re-distillation.
Experiments show that our bidirectional model ranks first on the short-clip WBench benchmark, and our 4-step student with Memory LoRA ranks first on the long-rollout Orbia benchmark while generating 768p video at 24.4\,FPS.
\end{abstract}

\section{Introduction}
\label{sec:intro}

Interactive video world models predict future observations in response to camera motion, player actions, or semantic instructions, which turns a video generator into an environment that users can explore and control~\citep{bruce2024genie,valevski2024gamengen,mao2025yume,he2025matrixgame2}.
Recent systems produce increasingly realistic interaction in games and open visual domains~\citep{dreamxteam2026dreamx,zhu2026sanawm,gao2026lingbot2,jiang2026abotworld}, with uses in simulation, embodied learning, and interactive content creation.
Moving from short clips to interactive long-horizon rollout, however, requires the model to keep visual quality and temporal coherence over long horizons while still responding to every control signal~\citep{wang2026matrixgame3,alayaworld2026v11,huang2026livelonghorizoninteractivevideo}.

The prevailing route to this goal is to add more: more data, more training steps, and another full run of the training pipeline for every new capability.
On the data side, world models are trained on large mixtures of heterogeneous corpora whose sources differ in temporal scale, visual quality, motion distribution, and camera conventions~\citep{ju2024miradata,ling2023dl3dv,wang2025spatialvid,li2025sekai}.
Such mixtures are expensive to curate and to train on, and each additional source may bring supervision that conflicts with the others.
On the model side, a few-step causal generator is typically obtained through a multi-stage pipeline of bidirectional training, teacher-forced autoregressive (AR) initialization~\citep{chen2024diffusion,gu2026anyflowanystepvideodiffusion}, and distribution matching distillation (DMD)~\citep{yin2024one,huang2026self,zhuang2026selfgradientforcing}.
The distilled model is tied to the conditions it was trained with.
Adding a new capability afterwards, such as reacting to text-specified events or remembering content that the camera revisits~\citep{huang2025memoryforcingspatiotemporalmemory,yu2026mosaicmem,riemanndynamics2026matrixgame35}, usually means collecting new data and running bidirectional training, teacher-forced training, and DMD again.
The cost of an interactive world model therefore grows with both the size of its corpus and the number of capabilities it supports.

In this paper, we ask how much of this cost is actually necessary.
Our \project framework trains \solarmodel, a 33B camera-controlled world model built on MiniMax-H3~\citep{minimax2026h3} (\cref{fig:teaser}).
We reuse the SolarWM data engine and three-stage recipe~\citep{huang2026solarwmopendatascalable}.
The data engine converts 1.43M clips from ten sources into a single frame-aligned contract of video, audio, metric camera, captions, and quality metadata, and the recipe consists of bidirectional camera-control learning, teacher-forced causal initialization, and DMD.
Camera control is injected through projective positional encoding fused into the existing self-attention, so the backbone needs no extra branch.
On this foundation, we find that doing less pays off in two places.

First, \emph{less data and a shorter schedule give a better model.}
Interactive rollout needs clips in which the scene changes during the shot, the soundtrack matches the picture, and the camera trajectory is clean enough to learn control from.
Most clips in a large corpus satisfy only some of these properties, so adding them brings cost without bringing the right supervision.
We therefore keep only 67k key clips, under 5\% of the processed corpus, and balance them around these properties.
Many of the selected clips contain agent actions or environment changes with structured event descriptions.
Every clip has a metric camera trajectory, and the selection favors clips whose audio matches the picture.
On this subset, 4k bidirectional steps are enough.
Compared with the 1.43M-clip baseline, \solarmodel uses over $20\times$ less data and one-fifth the training steps, yet reduces FVD by 23\%.
On the navigation split of WBench, this bidirectional model ranks first among the compared models with an overall score of 82.7, 8.0 points above the full-corpus \solarbaseline bidirectional model.

Second, \emph{a new capability needs one short stage instead of a new pipeline.}
We train a small capability LoRA once on the frozen teacher-forced causal model and plug it directly into the distilled 4-step student.
Our intuition is that distillation changes how the model samples, while the capability LoRA changes what the model generates under a new condition, so the two compose without further training.
We build two such adapters:
the event LoRA adds text-specified events whose tokens are visible only to chunks from the trigger point onward, so an event can be triggered at any chunk while the history before it stays unchanged, and successive events stream in without further training.
The memory LoRA retrieves previously generated views that overlap the target camera and feeds them back as memory tokens that keep their own camera poses.
Each capability thus costs a single teacher-forced LoRA run, with no capability-specific teacher and no re-run of bidirectional training or DMD, while the composed model keeps 4-step long-horizon rollout.
With the memory LoRA, the 4-step student ranks first on the long-rollout Orbia benchmark with an overall score of 81.4.

\noindent Our main contributions are as follows:
\begin{itemize}
\item A less-is-more training recipe: 67k curated key clips and a 4k-step bidirectional schedule reduce FVD by 23\% over training on all 1.43M clips. We will open-source this subset as a compact training set for interactive world models.
\item Plug-in capability LoRAs: event and memory adapters trained once on the teacher-forced causal model transfer directly to the distilled few-step student, without re-running bidirectional training or DMD.
\item Training and inference for \solarmodel, a 33B camera-controlled world model with 4-step long-horizon rollout. Each stage trains only LoRAs on the frozen backbone. Inference optimizations raise DiT throughput from 7.1 to 31.5\,FPS for real-time rollout at 24.4\,FPS with a 0.58\,s action-to-first-frame latency.
\end{itemize}

\begin{figure*}[t]
\centering
\includegraphics[width=\linewidth]{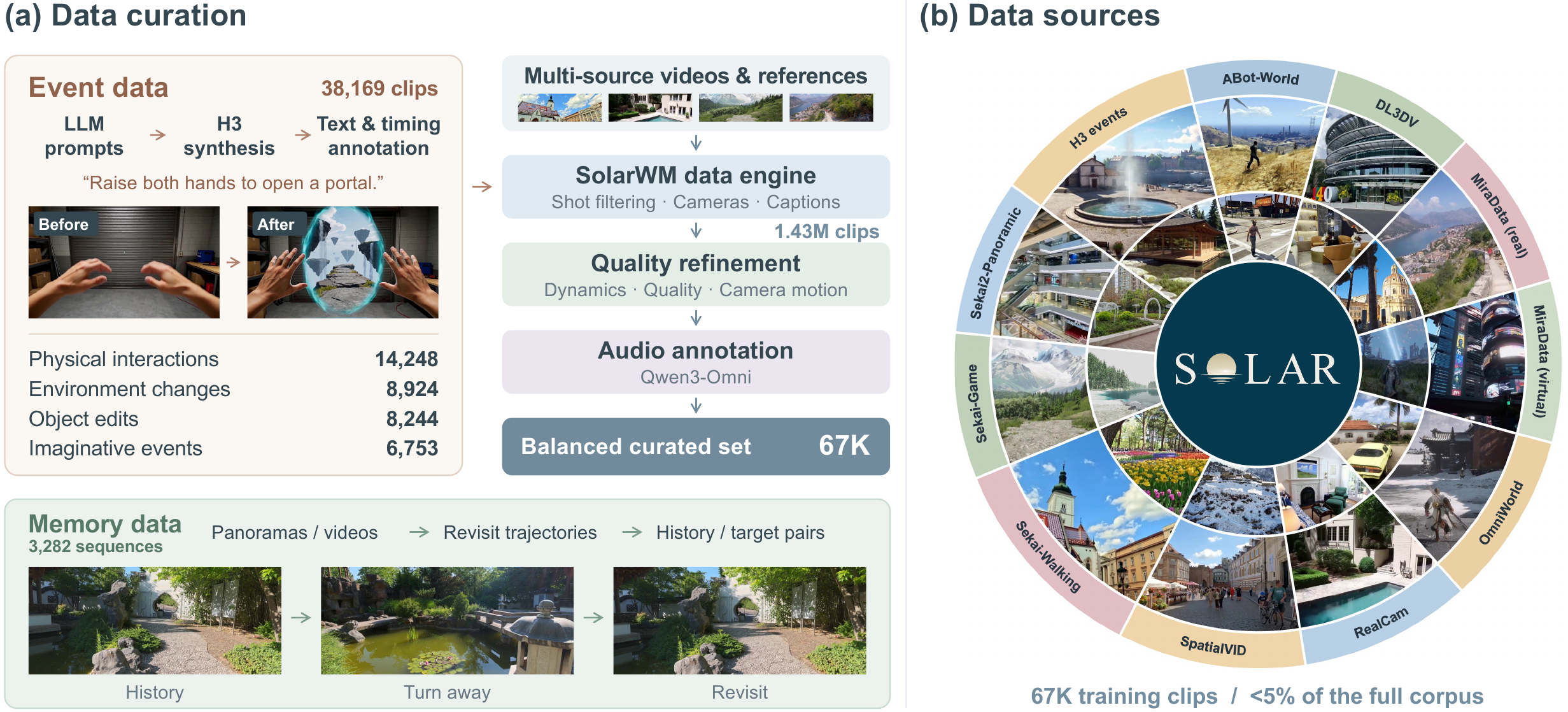}
\caption{\textbf{Data curation and source diversity.}
(a) We select clips from the SolarWM data engine based on dynamics, visual quality, and camera motion, and add audio descriptions with Qwen3-Omni.
Event data are synthesized from LLM-generated prompts and annotated with event text and timing; memory data use revisit trajectories constructed from panoramas and videos to form history--target pairs.
(b) The curated set spans real-world and virtual environments, combining videos, game footage, panoramas, and synthetic events.}
\label{fig:data-curation}
\end{figure*}

\section{Related Work}
\label{sec:related}

\noindent\textbf{Interactive video world models.}
Interactive video world models extend passive video generation into visual simulation, rolling out future observations in response to actions, camera motion, or semantic instructions.
Early systems focus on game environments~\citep{bruce2024genie,alonso2024diamond,valevski2024gamengen,guo2025mineworld,zhang2025matrixgame,he2025matrixgame2}, while recent models support open-domain exploration with longer rollouts and more efficient interaction~\citep{mao2025yume,sun2025worldplay,alayaworld2026v11,parkerholder2025genie3,robbyant2026lingbot,gao2026lingbot2,jiang2026abotworld,dreamxteam2026dreamx,zhu2026sanawm,wang2026matrixgame3,huang2026livelonghorizoninteractivevideo}.
Their training combines video--text corpora~\citep{bain2021frozen,wang2023internvid,chen2024panda70m,ju2024miradata}, camera-annotated datasets~\citep{ling2023dl3dv,zheng2025realcam,wang2025spatialvid,bai2025recammaster}, and multi-domain collections~\citep{zhou2025omniworld,li2025sekai,ye2026mind,jiang2026abotworld}.
Data curation has proved effective in language~\citep{zhou2023limaalignment}, image~\citep{dai2023emuenhancingimagegeneration}, and video generation~\citep{blattmann2023stablevideodiffusionscaling}.
Using SolarWM's data engine~\citep{huang2026solarwmopendatascalable}, we study how curated data and modular adapters reduce the cost of training and extending these models.

\noindent\textbf{Modular adaptation and distillation.}
Causal generation and few-step distillation~\citep{chen2024diffusion,yin2025slow,huang2026self,zhu2026causal,zhao2026causalforcingscalablefewstep,gu2026anyflowanystepvideodiffusion,yin2024one,zhuang2026selfgradientforcing} underpin SolarWM's three-stage training~\citep{huang2026solarwmopendatascalable}: bidirectional camera-control learning (Stage~0.5), teacher-forced causal initialization (Stage~1), and DMD (Stage~2).
Adapters add conditions to frozen generators~\citep{hu2022lora,zhang2023addingconditionalcontroltexttoimage}, and separately trained LoRAs can be composed~\citep{gu2023mixofshowdecentralizedlowrankadaptation,shah2026ziplorasubjectstyleeffectively}.
LCM-LoRA, ReWorld make acceleration or distillation reusable through LoRAs~\citep{Luo2023LCMLoRAAU,chen2026reworldinteractiveworldmodel}.
Independently trained causal and few-step adapters can compose~\citep{li2026realtimejointaudiovideogeneration}, although transferring base-model LoRAs to distilled models can degrade performance~\citep{wang2026exploringdatafreeloratransferability}.
We train each \emph{capability} LoRA on the student's frozen Stage~1 initializer and plug it into the fixed Stage~2 student without redistillation.

\noindent\textbf{Events and memory in world models.}
Genie~3 introduces promptable world events~\citep{parkerholder2025genie3}, GameGen-X and Hunyuan-GameCraft-2 control game content through instructions~\citep{che2024gamegenxinteractiveopenworldgame,tang2026hunyuangamecraft2instructionfollowinginteractivegame}, and WorldCanvas specifies events with text, trajectories, and reference images~\citep{wang2025worldcanvaspaintingpromptable}.
LingBot-World~2.0 and DreamX-World add text-driven events to real-time models~\citep{gao2026lingbot2,dreamxteam2026dreamx}, while LongLive switches prompts by recomputing the KV cache~\citep{yang2025longliverealtimeinteractivelong}.
For memory, VMem and MosaicMem use surfels or patches lifted to 3D~\citep{li2025vmemconsistentinteractivevideo,yu2026mosaicmem}, WorldMem attends to stored frames and states~\citep{xiao2026worldmemlongtermconsistentworld}, and LongLive-RAG retrieves past latents with learned embeddings~\citep{hu2026longliveraggeneralretrievalaugmentedframework}.
Matrix-Game~3.0/3.5 and DreamX-World incorporate memory into causal training and distillation~\citep{wang2026matrixgame3,riemanndynamics2026matrixgame35,dreamxteam2026dreamx}.
Revisit supervision uses simulated trajectories~\citep{huang2025memoryforcingspatiotemporalmemory} or palindrome augmentation~\citep{chen2026reworldinteractiveworldmodel}.

\section{Method}
\label{sec:method}

\begin{figure*}[!t]
\centering
\includegraphics[width=\linewidth]{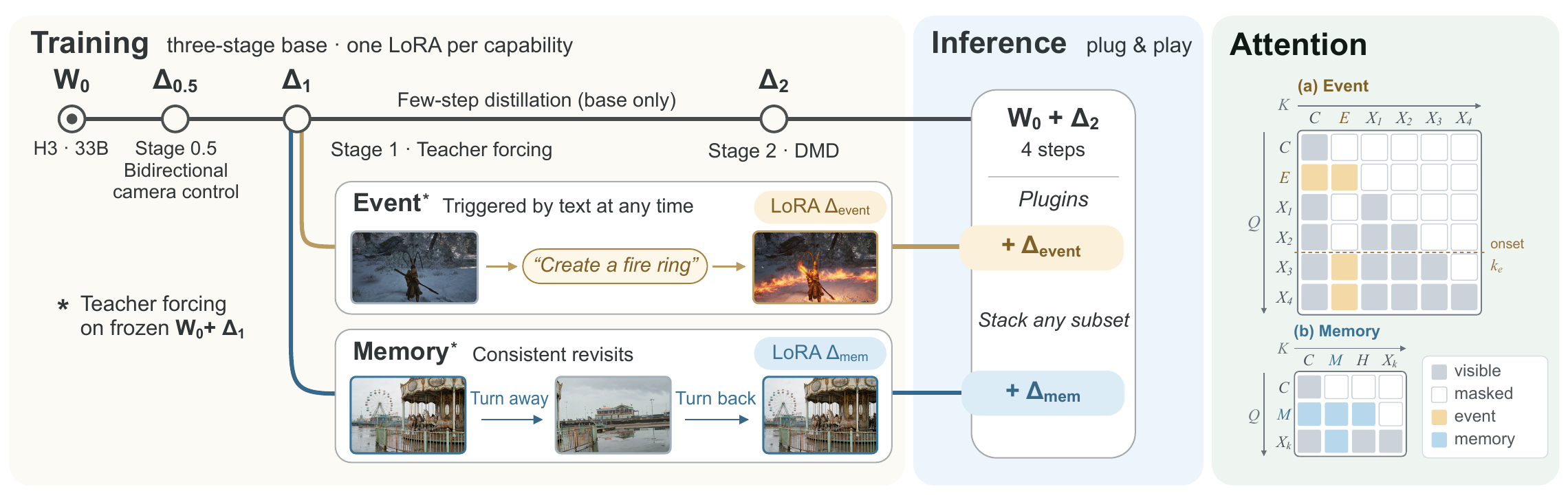}
\caption{\textbf{Shared base training and capability transfer.}
The shared base is trained in three stages: bidirectional camera control, causal training with teacher forcing, and base-only few-step distillation via DMD.
Event and Memory LoRAs are trained separately with teacher forcing on the frozen Stage~1 model, enabling text-triggered events and consistent scene revisits.
Each capability LoRA is then plugged into the fixed four-step Stage~2 student, adding event control or scene memory without further distillation.
\emph{Attention} (rows: queries; columns: keys):
(a) event tokens $E$ read only $C$ and $E$, and chunks see $E$ from the onset $k_e$ on;
(b) the current chunk reads memory $M$ and history $H$, but $M$ can only read $C$, $M$, $H$.
}
\label{fig:plugin_lora}
\end{figure*}

\begin{figure}[!t]
\centering
\includegraphics[width=\linewidth]{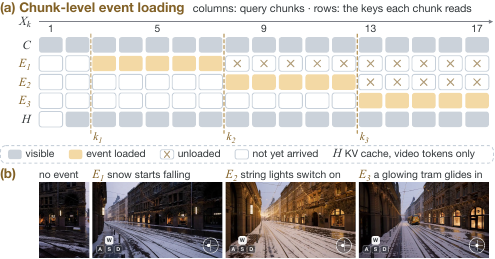}
\caption{\textbf{Multi-event streaming.}
(a) Events are loaded at onset and replaced by the next. Their tokens never enter the KV cache.
(b) A walking-camera rollout triggers snowfall, a lighting change, and a tram arrival at 1.5, 5.1, and 8.6\,s, respectively.
Snow and lighting changes persist after their event tokens are unloaded, remaining visible when the tram arrives.}
\label{fig:multievent}
\end{figure}

\subsection{Overview and Preliminaries}
\label{sec:prelim}

\solarmodel learns camera control from curated audio-visual clips.
Event and memory adapters learned on its causal initializer transfer to the distilled student.

\noindent\textbf{Backbone and notation.}
We use MiniMax-H3~\citep{minimax2026h3} for joint video and audio generation, with LoRAs on its frozen weights $W_0$.
For chunk $k$, $\mathbf z_0^k$ and $\mathbf z_t^k$ denote clean and noisy latents; $\mathbf c$ contains text, image-anchor, and camera conditions.
$C$, $X_k$, and $H$ denote shared condition tokens, current chunk tokens, and recent cached history.

\noindent\textbf{Camera conditioning.}
We fuse PRoPE~\citep{li2025cameras} into existing self-attention as in~\citep{yu2026mosaicmem}.
For a frame with world-to-camera transform $V_i$ and normalized intrinsics $\bar K_i$, let $P_i=\bar K_i V_i$, with translations log-compressed.
On the encoded channels, attention depends on relative projective geometry:
\begin{equation}
  \hat{\mathbf q}_i=P_i^\top\mathbf q_i,\quad
  \hat{\mathbf k}_j=P_j^{-1}\mathbf k_j,\quad
  \hat{\mathbf q}_i^\top\hat{\mathbf k}_j
  =\mathbf q_i^\top P_iP_j^{-1}\mathbf k_j.
  \label{eq:prope}
\end{equation}
Values are transformed by $P_j^{-1}$ and outputs by $P_i$; the remaining channels retain H3's multimodal RoPE.
This adds camera control without a separate branch or attention pass.

\subsection{Data Curation and Supervision}
\label{sec:data}

\noindent\textbf{Curated base data.}
We reuse SolarWM's data engine~\citep{huang2026solarwmopendatascalable} to align video, audio, metric cameras, and captions on a common timeline (\cref{fig:data-curation}).
Selection favors event-rich dynamics, aligned sound, and clean camera motion, with quality screening by Kimi-K3~\citep{kimiteam2026kimik3openfrontier} and audio annotation by Qwen3-Omni~\citep{xu2025qwen3omnitechnicalreport}.
We balance event, audio-visual, and exploration clips into a compact base mixture.

\noindent\textbf{Event supervision.}
LLM-generated prompts drive H3 synthesis; the resulting clips are annotated with an event description and its observed onset.
The Event LoRA mixture adds imaginative and hand-interaction events to the base data, alongside ordinary clips without event conditions.

\noindent\textbf{Revisit supervision.}
Panoramic images provide camera rotations with repeated departures and returns, while moving panoramic videos add translation and parallax.
These trajectories pair a target view with earlier observations that have left the recent context window.
We keep trajectories from the same scene in one split and mix revisit sequences with ordinary base clips.
This teaches memory use while retaining supervision for ordinary generation.

\subsection{Three-Stage Training and Capability Transfer}
\label{sec:caplora}

The base model follows SolarWM's three-stage recipe~\citep{huang2026solarwmopendatascalable} (\cref{fig:plugin_lora}).
On frozen $W_0$, successive stages update one LoRA through checkpoints
$\Delta_{0.5}\rightarrow\Delta_1\rightarrow\Delta_2$.

\noindent\textbf{Stage~0.5: bidirectional camera-control learning.}
Starting from the pretrained backbone, we learn camera-conditioned generation with bidirectional attention and the native flow-matching objective:
\begin{equation}
  \mathcal L_{\mathrm{bid}}
  =\mathbb E\bigl[\|f_{W_0+\Delta_{0.5}}(\mathbf z_t,t,\mathbf c)-\mathbf u_t\|_2^2\bigr],
  \label{eq:bid}
\end{equation}
where $\mathbf u_t$ is the backbone's velocity target.

\noindent\textbf{Stage~1: teacher-forced causal initialization.}
We switch to causal attention: each noisy chunk sees clean ground-truth history and no future chunks.
The inherited AnyFlow objective~\citep{gu2026anyflowanystepvideodiffusion} supervises transitions between sampled noise levels $(t,r)$.
For dataset $\mathcal D$, the teacher-forced objective is
\begin{equation}
  \mathcal L_{\mathrm{TF}}(W;\mathcal D)
  =\mathbb E_{\mathcal D,t,r}\!
  \left[\sum_k\ell_{\mathrm{AF}}\!
  \left(f_W;\mathbf z_t^k,t,r,\mathbf z_0^{<k},\mathbf c,A_k\right)\right],
  \label{eq:tf}
\end{equation}
where $A_k$ is an optional capability condition, empty for base training.
This establishes the causal initializer used both by Stage~2 and by capability training.

\begin{samepage}
\noindent\textbf{Stage~2: DMD.}
We train the causal student on its own generated history using DMD~\citep{yin2024one,zhuang2026selfgradientforcing}:
\begin{equation}
  \nabla_\psi\mathcal L_{\mathrm{DMD}}
  =\mathbb E\bigl[J_{G_\psi}^{\top}w(t)
  (s_{\mathrm{fake}}-s_{\mathrm{real}})\bigr],
  \label{eq:dmd}
\end{equation}
\end{samepage}
where $G_\psi$ is the student, $s_{\mathrm{real}}$ the frozen Stage~0.5 teacher score, and $s_{\mathrm{fake}}$ a learned score of the student's distribution.
Training on generated rollouts addresses the gap between teacher-forced history and autoregressive inference.

\noindent\textbf{Capability transfer.}
For each capability, we freeze $W_0+\Delta_1$ and optimize a fresh adapter:
\begin{equation}
\begin{gathered}
  \Delta_{\mathrm{cap}}^\star
  =\arg\min_{\Delta_{\mathrm{cap}}}
    \mathcal L_{\mathrm{TF}}
    (W_0+\Delta_1+\Delta_{\mathrm{cap}};\mathcal D_{\mathrm{cap}}),\\
  W_{\mathrm{inference}}
  =W_0+\Delta_2+\Delta_{\mathrm{cap}}^\star.
\end{gathered}
\label{eq:cap_transfer}
\end{equation}
Ordinary clips without the extra condition help retain base behavior.
The adapter learns to use its condition, while the fixed Stage~2 student supplies few-step rollouts.
Neither capability needs a new teacher or distillation run.

\subsection{Event and Memory Conditioning}
\label{sec:conditioning}

\subsubsection{Event Conditioning}
\label{sec:event}

An event description is encoded by the frozen text encoder and refiner into tokens $E$.
These tokens read only shared conditions and one another, $\mathcal V(E)=C\cup E$ (\cref{fig:plugin_lora}).
For onset chunk $k_e$, we modify the base causal visibility $\mathcal V_0$ as
\begin{equation}
  \mathcal V(X_k)=
  \begin{cases}
    \mathcal V_0(X_k), & k<k_e,\\
    \mathcal V_0(X_k)\cup E, & k\ge k_e.
  \end{cases}
\label{eq:event_mask}
\end{equation}
The shared conditions $C$ cannot read $E$, so the new event condition has no path to chunks before its onset.
Event timing is controlled by visibility alone, and previously generated history need not be recomputed.

\noindent\textbf{Multi-event streaming.}
\label{sec:multievent}
Sequential events use the same single-event interface without additional training (\cref{fig:multievent}).
Each $E_m$ is encoded independently when it arrives, with positions starting after $C$.
At onset $k_m$, we load $E_m$ into attention and unload the preceding event tokens.
After the first onset, let $m(k)=\max\{m:k_m\le k\}$ index the latest event.
Each chunk then sees
\begin{equation}
  \mathcal V(X_k)=\mathcal V_0(X_k)\cup E_{m(k)}.
  \label{eq:multi_event}
\end{equation}
Before any event starts, visibility remains $\mathcal V_0$.
Each chunk therefore sees at most one event, matching the training interface and keeping event-token cost independent of the number of past events.
Event tokens are never cached; after unloading, their effects can persist through generated video history in the KV cache $H$, which later chunks attend to.
Retaining all event tokens can repeat completed actions or cause conflicting changes to the same object.

\subsubsection{Memory Conditioning}
\label{sec:MemoryTraining}

\noindent\textbf{Storage and retrieval.}
We store generated latent frames with their camera parameters in a bank $\mathcal B$.
For each query chunk, view overlap and camera proximity select frames outside the recent context window.
They enter as clean video tokens $M$ that share one fixed temporal RoPE index ($-1$, before the video timeline) and keep their spatial positions, so RoPE does not encode when or in what order they were generated; their own camera parameters are encoded by PRoPE (\cref{eq:prope}).
The model can thus locate past observations relative to the current view without a separate memory encoder, learned retriever, or explicit 3D scene representation.
Only the bank grows with rollout length; recent history and retrieved tokens per chunk remain bounded.

\noindent\textbf{Causal memory access.}
The current chunk reads $M$ and $H$, while $M$ reads only $C$, $M$, and history preceding the query (\cref{fig:plugin_lora}).
$C$ cannot read $M$.
During training, each query owns its retrieved memory group; memory selected for a later query is hidden from earlier chunks.
These rules prevent future-target leakage through the memory path.
The adapter is supervised by the target generation objective in \cref{eq:tf}, with no retrieval or reconstruction loss.
At inference, the bank contains only completed generated frames, so recall is grounded in the model's own past output.

\subsection{Real-Time Inference}
\label{sec:Realtime}

We reduce DiT overhead through full-model compilation, attention-backend selection, reuse of invariant computations across denoising steps, and CUDA Graph replay for denoising and KV-cache refresh.
These optimizations preserve the model's capability while avoiding repeated work and runtime scheduling overhead.
The single-latent streaming VAE decoder~\citep{chen2026h3streaming} decodes each available latent without waiting for future latents.
Together, cached causal generation and streaming decoding allow camera updates and chunk-level event loading during an ongoing rollout.
See \cref{sec:runtime_results} for runtime measurements and the supplementary material for details of inference acceleration techniques.

\section{Experiments}
\label{sec:experiments}

\subsection{Setup}
\label{sec:exp_setup}

\noindent\textbf{Training data.}
Our base model uses 67k curated clips from the pipeline in \cref{fig:data-curation}, under 5\% of the SolarWM corpus.
For Event LoRA training, we add 12.4k imaginative and hand-interaction event clips to this base mixture, retaining ordinary clips without event conditions.
Memory LoRA uses 3.3k revisit sequences mixed with base clips.

\noindent\textbf{Models and evaluation.}
We adapt the 33B MiniMax-H3 backbone with LoRAs, keeping its pretrained weights frozen.
Videos are generated at $768\times1344$ resolution.
We compute FVD for the bidirectional models of \solarbaseline and \solarmodel on the same held-out test set of 128 samples.
We compare bidirectional and few-step models on WBench's navigation split (\cref{tab:wbench}), evaluating visual quality and camera control over short sequences.
We further assess the four-step student with Memory LoRA on Orbia's long-horizon exploration and revisit rollouts (\cref{tab:orbia}).

\begin{table*}[t]
  \centering
  \caption{\textbf{Comparative study with SoTA world models} on the WBench \cite{ying2026wbench} navigation split (158 cases). Group rows report the five dimension averages, indented rows their metrics, and
  parentheses the sampling steps (bidir.\ denotes bidirectional generation). Scores of other methods are taken from the official leaderboard, and \solarbaseline is evaluated with the official released weights. Best results are shown in \textbf{bold} and 2nd-best results are \underline{underlined}.}
  \label{tab:wbench}
  \begingroup
  \definecolor{scoreblue}{RGB}{232,240,249}
  \definecolor{summarypurple}{RGB}{242,236,248}
  \setlength{\tabcolsep}{1pt}
  \setlength{\aboverulesep}{1pt}\setlength{\belowrulesep}{1pt}
  \renewcommand{\arraystretch}{1.10}\scriptsize
  \begin{NiceTabular}{@{}p{72pt}*{10}{>{\centering\arraybackslash}p{\dimexpr(\textwidth-72pt-32pt-87pt-25pt)/12\relax}}>{\centering\arraybackslash}p{25pt}*{2}{>{\centering\arraybackslash}p{\dimexpr(\textwidth-72pt-32pt-87pt-25pt)/12\relax}}*{3}{>{\centering\arraybackslash}p{29pt}}@{}}
  \CodeBefore
    \columncolor{scoreblue}{16,17}
    \rowcolor{summarypurple}{3,10,13,15,24}
  \Body
  \toprule[.8pt]
  \addlinespace[3pt]
   & {\fontsize{6}{6.8}\selectfont \shortstack{EVOKE\\Turbo}} & {\fontsize{6}{6.8}\selectfont \shortstack{XGEN\\Jing}} & \multicolumn{2}{c}{\fontsize{6}{6.8}\selectfont \shortstack{JoyAI\\Echo-1.5}} & {\fontsize{6}{6.8}\selectfont \shortstack{Helix\\World}} & \multicolumn{2}{c}{\fontsize{6}{6.8}\selectfont
  \shortstack{LingBot-World\\\makebox[\dimexpr(\textwidth-72pt-32pt-87pt-25pt)/12+1pt\relax]{v1}\makebox[\dimexpr(\textwidth-72pt-32pt-87pt-25pt)/12+1pt\relax]{v2}}} & {\fontsize{6}{6.8}\selectfont \shortstack{Happy\\Oyster}} & {\fontsize{6}{6.8}\selectfont \shortstack{SANA\\WM}} & {\fontsize{6}{6.8}\selectfont \shortstack{Genie\\3}} &
  {\fontsize{6}{6.8}\selectfont \shortstack{HY-World\\1.5}} & {\fontsize{6}{6.8}\selectfont \shortstack{Matrix\\Game 3}} & {\fontsize{6}{6.8}\selectfont \shortstack{YUME\\1.5}} & {\fontsize{6}{6.8}\selectfont \resizebox{29pt}{\height}{\solarbaseline}} & \multicolumn{2}{c}{\fontsize{6}{6.8}\selectfont \textbf{\solarmodel}} \\
  \textbf{Metric} & {\fontsize{5.8}{6.5}\selectfont (3-step)} & {\fontsize{5.8}{6.5}\selectfont (bidir.)} & {\fontsize{5.8}{6.5}\selectfont (4-step)} & {\fontsize{5.8}{6.5}\selectfont (bidir.)} & {\fontsize{5.8}{6.5}\selectfont (4-step)} & {\fontsize{5.8}{6.5}\selectfont (4-step)} & {\fontsize{5.8}{6.5}\selectfont (4-step)} &
  {\fontsize{4.8}{6.5}\selectfont (unknown)} & {\fontsize{5.8}{6.5}\selectfont (4-step)} & {\fontsize{4.8}{6.5}\selectfont (unknown)} & {\fontsize{5.8}{6.5}\selectfont (4-step)} & {\fontsize{4.8}{6.5}\selectfont (unknown)} & {\fontsize{5.8}{6.5}\selectfont (bidir.)} & {\fontsize{5.8}{6.5}\selectfont (bidir.)} &
  {\fontsize{5.8}{6.5}\selectfont (4-step)} & {\fontsize{5.8}{6.5}\selectfont (bidir.)} \\
  \midrule[.5pt]
  \textbf{Video quality} & 81.9 & \underline{82.4} & 81.1 & 81.5 & 79.2 & 79.4 & 81.8 & 77.3 & 79.3 & 75.2 & 78.1 & 75.5 & 77.6 & 77.4 & 79.2 & \textbf{84.7} \\
  \hspace{.6em}Aesthetic & \underline{65.2} & 64.1 & 64.2 & 63.6 & 63.5 & 62.6 & 64.4 & 56.6 & 60.9 & 51.6 & 60.1 & 46.4 & 58.7 & 61.5 & 62.5 & \textbf{65.6} \\
  \hspace{.6em}Imaging & 67.5 & 69.8 & 66.3 & 66.3 & 68.3 & 63.8 & 67.5 & 63.9 & 63.7 & 59.3 & 65.4 & \underline{70.0} & 63.3 & 65.0 & 66.2 & \textbf{70.6} \\
  \hspace{.6em}Flickering & \underline{94.3} & 90.9 & 92.8 & 92.9 & 93.7 & 92.4 & 91.4 & 94.0 & 93.9 & \textbf{95.0} & 93.5 & 86.3 & 93.0 & 93.4 & 92.0 & 92.1 \\
  \hspace{.6em}Dynamic & 90.5 & \underline{98.7} & 94.3 & \underline{98.7} & 85.4 & 95.6 & 96.2 & 94.2 & 95.6 & 92.4 & 91.1 & 97.5 & 96.8 & 84.8 & 86.7 & \textbf{100.0} \\
  \hspace{.6em}Smoothness & 97.6 & 98.0 & 97.2 & 97.3 & 97.5 & 96.0 & 96.5 & 97.0 & \underline{98.1} & 97.8 & \underline{98.1} & 95.4 & 97.0 & 97.5 & 96.9 & \textbf{98.3} \\
  \hspace{.6em}HPSv3-Norm & \underline{76.3} & 73.1 & 71.8 & 70.1 & 66.4 & 65.7 & 74.6 & 58.3 & 63.5 & 55.2 & 60.5 & 57.1 & 57.0 & 62.1 & 71.0 & \textbf{81.5} \\
  \midrule[.3pt]
  \textbf{Setting} & 82.1 & \textbf{90.3} & 77.5 & 79.4 & 76.5 & 77.9 & 76.8 & 74.2 & 76.1 & 72.5 & 72.2 & 63.6 & 72.4 & 72.3 & 76.9 & \underline{88.2} \\
  \hspace{.6em}Scene & 71.3 & \textbf{86.1} & 64.8 & 66.0 & 58.9 & 63.4 & 66.7 & 57.4 & 61.6 & 61.1 & 53.5 & 48.9 & 53.1 & 55.4 & 65.1 & \underline{84.2} \\
  \hspace{.6em}Subject & 92.8 & \textbf{94.6} & 90.1 & 92.7 & \underline{94.2} & 92.4 & 86.9 & 91.1 & 90.5 & 83.8 & 90.8 & 78.4 & 91.7 & 89.2 & 88.8 & 92.2 \\
  \midrule[.3pt]
  \textbf{Interaction} & 83.9 & 75.6 & \underline{87.9} & 86.6 & 86.4 & 79.2 & 82.8 & 84.9 & 82.2 & 73.4 & 86.8 & 83.6 & 71.4 & 82.6 & \textbf{91.3} & 87.6 \\
  \hspace{.6em}Navigation & 83.9 & 75.6 & \underline{87.9} & 86.6 & 86.4 & 79.2 & 82.8 & 84.9 & 82.2 & 73.4 & 86.8 & 83.6 & 71.4 & 82.6 & \textbf{91.3} & 87.6 \\
  \midrule[.3pt]
  \textbf{Consistency} & 88.1 & 88.1 & \underline{88.3} & \textbf{89.8} & 86.4 & 84.9 & 86.5 & 84.3 & 80.7 & 82.6 & 86.9 & 74.5 & 80.1 & 85.8 & 87.7 & 87.7 \\
  \hspace{.6em}Background & 92.9 & 92.5 & \underline{93.6} & \textbf{93.9} & 92.9 & 90.9 & 92.5 & 91.4 & 90.5 & 90.7 & 92.7 & 85.7 & 90.3 & 92.4 & 92.9 & 93.0 \\
  \hspace{.6em}Spatial & 88.8 & 87.4 & 86.8 & \textbf{90.7} & 80.7 & 77.2 & 82.3 & 77.7 & 77.1 & 79.9 & \underline{90.6} & 81.0 & 71.5 & 80.6 & 90.5 & 80.9 \\
  \hspace{.6em}Gated Spatial & 82.7 & \textbf{87.2} & 79.8 & 83.8 & 77.1 & 76.9 & 78.7 & 75.8 & 76.4 & 78.4 & 84.9 & 80.4 & 71.4 & 73.5 & \underline{86.2} & 80.5 \\
  \hspace{.6em}Segment & \textbf{100.0} & 96.8 & 98.7 & \underline{99.4} & \textbf{100.0} & 98.1 & 98.1 & 96.2 & 97.5 & 93.6 & \textbf{100.0} & 89.8 & \underline{99.4} & 98.7 & \textbf{100.0} & 98.7 \\
  \hspace{.6em}Perspective & 71.9 & 78.6 & 83.1 & 84.1 & 74.2 & 82.8 & \underline{84.5} & 75.0 & 49.0 & 54.5 & 62.5 & 13.3 & 48.0 & 76.9 & 64.0 & \textbf{88.8} \\
  \hspace{.6em}Subject & 91.9 & \underline{92.1} & 90.0 & 90.2 & 90.8 & 88.6 & 88.9 & 91.5 & 85.4 & 90.4 & 89.1 & 83.0 & 88.8 & 90.7 & 91.4 & \textbf{93.1} \\
  \hspace{.6em}Geometric & \textbf{94.3} & 91.4 & 92.5 & 93.6 & 93.8 & 85.4 & 87.1 & 87.2 & 88.7 & 88.6 & 92.0 & 87.6 & 88.0 & 91.6 & \underline{94.0} & 89.4 \\
  \hspace{.6em}Photometric & 82.5 & 78.6 & 82.0 & 82.5 & 81.7 & 79.1 & 79.8 & 79.8 & 81.2 & \textbf{84.5} & 83.1 & 75.3 & \underline{83.3} & 82.0 & 82.8 & 77.2 \\
  \midrule[.3pt]
  \textbf{Physical} & \textbf{74.0} & \underline{73.3} & 70.1 & 70.6 & 70.9 & 65.7 & 69.1 & 63.5 & 61.9 & 65.7 & 66.3 & 59.3 & 65.2 & 55.7 & 67.3 & 65.5 \\
  \hspace{.6em}Causal Fidelity & \textbf{86.1} & \underline{85.6} & 79.6 & 80.4 & 81.6 & 72.5 & 76.7 & 69.3 & 67.2 & 71.7 & 74.0 & 64.7 & 72.7 & 54.1 & 72.3 & 70.0 \\
  \hspace{.6em}Visual Plausibility & \underline{61.9} & 61.0 & 60.7 & 60.8 & 60.3 & 58.8 & 61.4 & 57.6 & 56.5 & 59.7 & 58.6 & 54.0 & 57.7 & 57.3 & \textbf{62.2} & 60.9 \\
  \bottomrule[.8pt]
  \end{NiceTabular}
  \endgroup
  \end{table*}

\begin{table*}[t]
\centering
  \caption{\textbf{Comparative study with SoTA world models} on Orbia \cite{lu2026orbia} (720 cases). We report the overall score and its six dimensions for camera- or action-controlled models, with sampling
  steps in parentheses. Baseline scores are taken from the official leaderboard. Higher scores are better. Best results are shown in \textbf{bold} and 2nd-best results are \underline{underlined}.}
\label{tab:orbia}
\begingroup
\definecolor{scoreblue}{RGB}{232,240,249}
\definecolor{summarypurple}{RGB}{242,236,248}
\setlength{\aboverulesep}{1pt}\setlength{\belowrulesep}{1pt}
\setlength{\tabcolsep}{1pt}\renewcommand{\arraystretch}{1.14}\scriptsize
\begin{NiceTabular}{@{}p{76pt}*{12}{>{\centering\arraybackslash}p{\dimexpr(\textwidth-76pt-28pt-64pt)/12\relax}}*{2}{>{\centering\arraybackslash}p{32pt}}@{}}
\CodeBefore
  \columncolor{scoreblue}{15}
  \rowcolor{summarypurple}{2}
\Body
\toprule[.8pt]
\addlinespace[3pt]
\textbf{Metric} & {\fontsize{6.4}{7.2}\selectfont \shortstack{World\\Crafter\\(6-step)}} & {\fontsize{6.4}{7.2}\selectfont \shortstack{Lyra2\\(4-step)}} & {\fontsize{6.4}{7.2}\selectfont \shortstack{EVOKE\\(3-step)}} & {\fontsize{6.4}{7.2}\selectfont \shortstack{Echo-WM\\(4-step)}} & {\fontsize{6.4}{7.2}\selectfont \shortstack{Matrix\\Game 3.5\\(3-step)}} & {\fontsize{6.4}{7.2}\selectfont \shortstack{HY\\Nomas\\(8-step)}} & {\fontsize{6.4}{7.2}\selectfont \shortstack{Alaya\\World\\(4-step)}} & {\fontsize{6.4}{7.2}\selectfont \shortstack{Genie\\3\\{\fontsize{6}{6.8}\selectfont (unknown)}}} & {\fontsize{6.4}{7.2}\selectfont \shortstack{LingBot\\World v2\\(4-step)}} & {\fontsize{6.4}{7.2}\selectfont \shortstack{HY\\WorldPlay\\(4-step)}} & {\fontsize{6.4}{7.2}\selectfont \shortstack{SANA\\WM\\(4+3-step)}} & {\fontsize{6.4}{7.2}\selectfont \shortstack{Happy\\Oyster\\{\fontsize{6}{6.8}\selectfont (unknown)}}} & {\fontsize{6.4}{7.2}\selectfont \shortstack{\resizebox{32pt}{\height}{\solarbaseline}\\(4-step)}} & {\fontsize{6.4}{7.2}\selectfont \shortstack{\textbf{SolarWM-}\\\textbf{H3-Lite}\\(4-step)}} \\
\midrule[.5pt]
\textbf{Overall} & \underline{80.50} & 74.77 & 72.70 & 72.24 & 68.07 & 67.75 & 67.01 & 66.72 & 65.98 & 65.50 & 65.08 & 64.34 & 76.32 & \textbf{81.41} \\
\hspace{.6em}Control & \underline{85.79} & 81.64 & 66.47 & 70.74 & 64.18 & 58.23 & 61.68 & 55.26 & 58.48 & 45.26 & 59.39 & 60.49 & 79.93 & \textbf{88.81} \\
\hspace{.6em}Visual quality & 73.26 & 71.37 & \underline{76.48} & 75.02 & 74.03 & \textbf{77.41} & 71.04 & 74.43 & 75.34 & 72.06 & 73.22 & 68.78 & 74.76 & 75.72 \\
\hspace{.6em}Input preservation & \textbf{78.21} & 68.79 & 68.81 & 65.91 & 66.93 & 62.05 & 70.17 & 61.01 & 61.54 & 66.84 & 63.19 & 58.23 & 69.26 & \underline{74.02} \\
\hspace{.6em}Persistence & \textbf{84.77} & 70.25 & 66.43 & 61.42 & 60.82 & 57.32 & 56.62 & 54.41 & 52.00 & 69.84 & 51.95 & 46.31 & 70.28 & \underline{79.89} \\
\hspace{.6em}3D consistency & \underline{70.72} & 61.51 & 68.02 & 65.26 & 54.61 & 62.33 & 58.92 & 61.25 & 57.11 & 70.34 & 54.10 & 59.17 & 68.84 & \textbf{71.70} \\
\hspace{.6em}Temporal stability & \underline{86.85} & 82.31 & 83.18 & 82.69 & 76.41 & 78.35 & 76.31 & 83.15 & 77.28 & 77.32 & 75.03 & 78.25 & 84.05 & \textbf{88.60} \\
\bottomrule[.8pt]
\end{NiceTabular}
\endgroup
\end{table*}

\subsection{Less Data, Fewer Steps}
\label{sec:exp_bid}
Bidirectional camera-control adaptation (Stage~0.5) is the longest training stage, while causal initialization and few-step distillation require much shorter runs.
Using less than 5\% of the original corpus, we shorten Stage~0.5 from 20k to 4k steps, an 80\% reduction.
Stage~1 and Stage~2 require only 2k and 1k steps, respectively.

Compared with \solarbaseline~\citep{huang2026solarwmopendatascalable}, \solarmodel reduces FVD from 214.87 to 164.55 (23\%) for bidirectional generation on the same held-out test set.
On WBench's nav\-igation split (\cref{tab:wbench}), its overall score rises from 74.8 to 82.7, ranking first among the compared models.
All five dimensions improve over \solarbaseline, including video quality from 77.4 to 84.7 and setting from 72.3 to 88.2.
These gains are achieved with 80\% fewer adaptation steps and less than 5\% of the original training data.

\begin{figure*}[t]
\centering
\includegraphics[width=\linewidth,trim={0 0 0 0pt},clip]{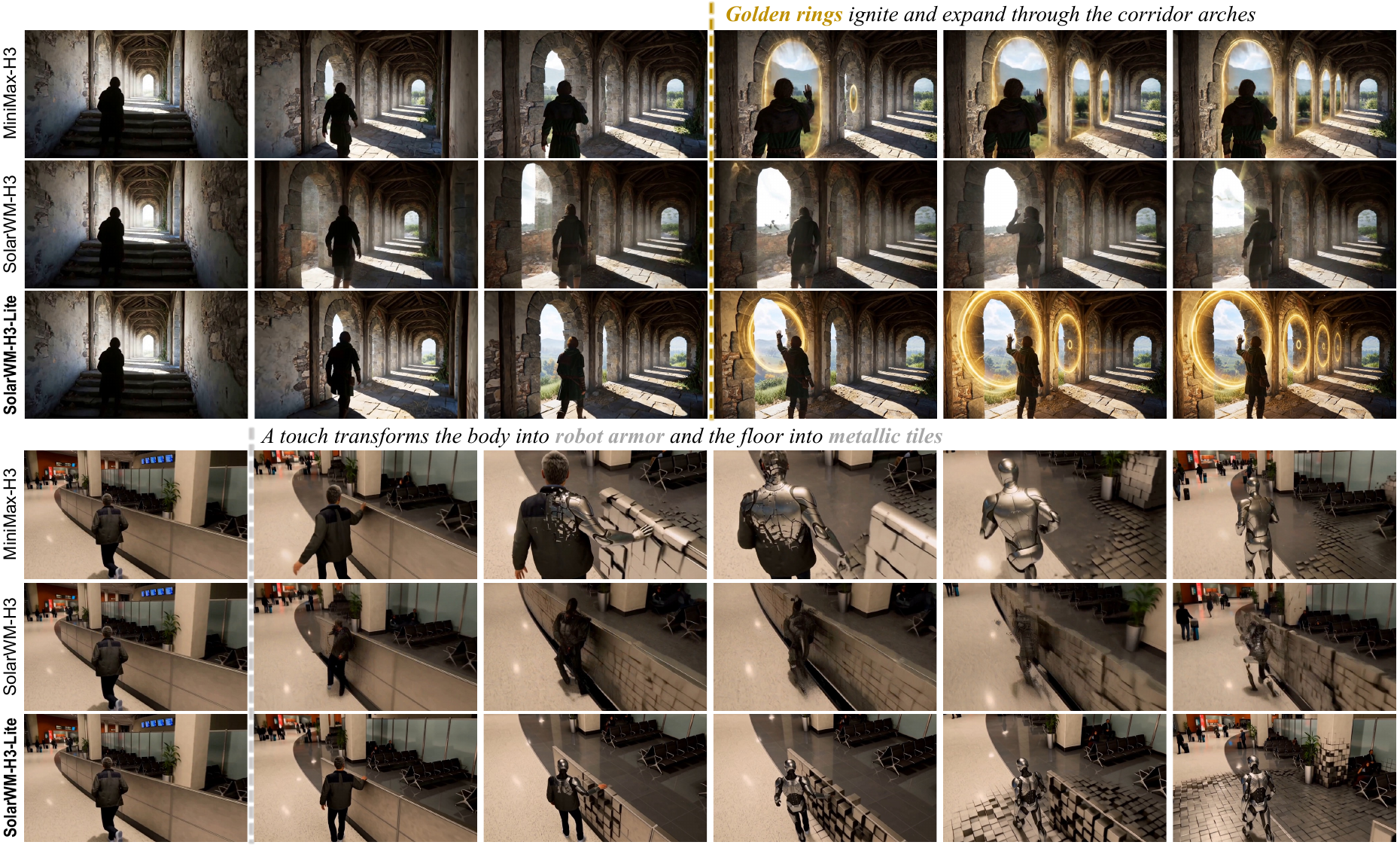}
\caption{\textbf{Bidirectional teachers on text-prompted events.}
Rows compare the Stage~0.5 teachers of \solarbaseline and \solarmodel with the MiniMax-H3 backbone; the dashed line marks the onset of the event prompt.
\solarbaseline produces no rings and blurs the airport transformation.
\solarmodel preserves the backbone's visual quality, generating glowing rings, silver armor, and metallic tiles.}
\label{fig:qual_bid}
\end{figure*}

\cref{fig:qual_bid} compares the two bidirectional models adapted for camera control with the MiniMax-H3 backbone to assess the preservation of text-prompted event generation.
\solarbaseline fails to form the corridor rings and produces blurred, unrecognizable transformations in the airport.
In contrast, \solarmodel renders glowing rings, silver armor, and spreading metallic tiles at visual quality comparable to the backbone.
It also retains joint audio-video generation.
Together, these results suggest that adaptation on a small curated set improves camera-conditioned generation while better preserving the backbone's native capabilities.

\subsection{Causal Generation and Plug-in Capabilities}
\label{sec:exp_qual}

\begin{figure*}[t]
\centering
\includegraphics[width=\linewidth]{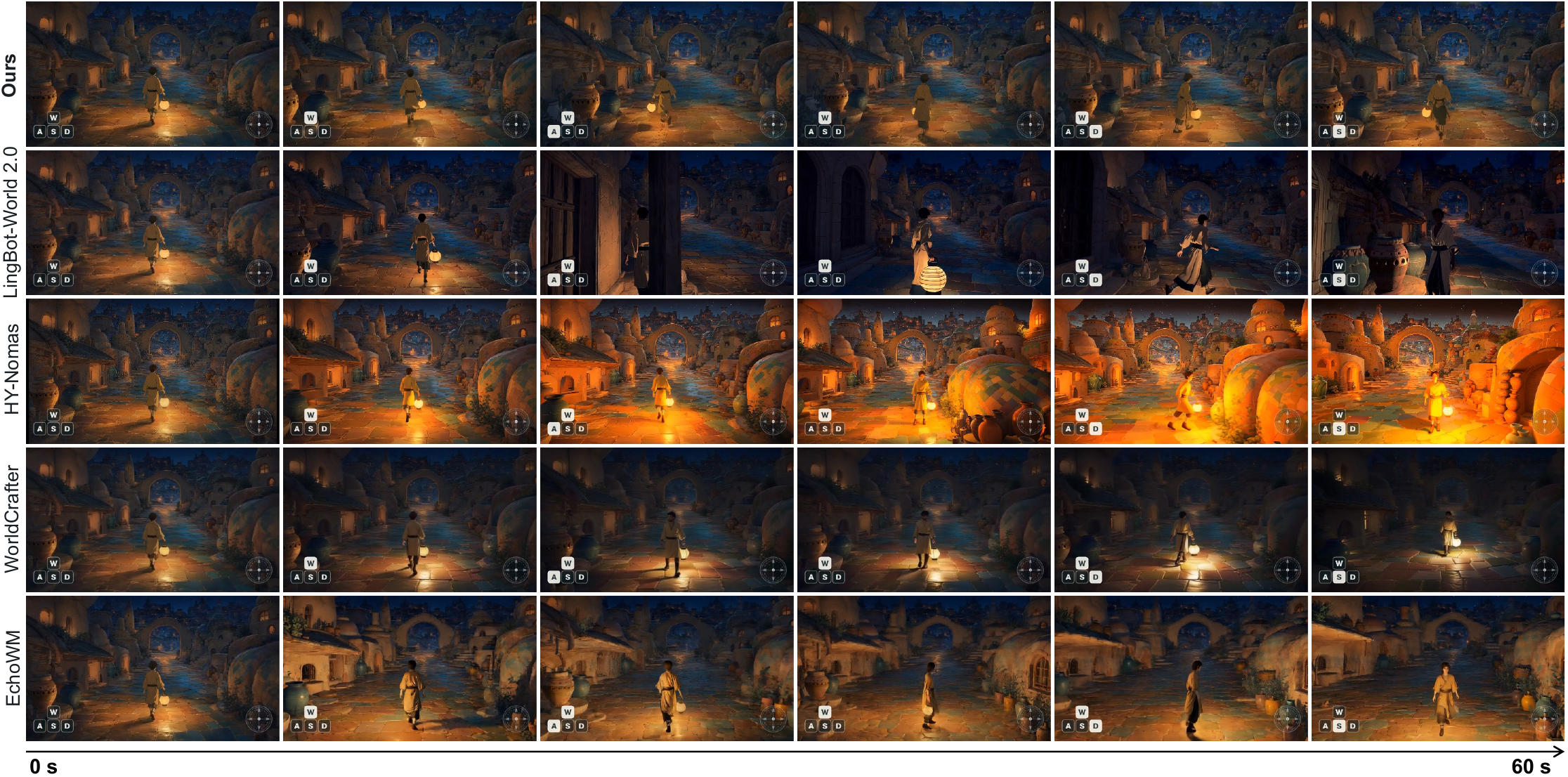}
\caption{\textbf{Qualitative comparison on a cartoon-style third-person scene.}
All methods start from the same frame and follow the same keyboard actions over a 60\,s rollout.
\solarmodel maintains the character's appearance, scene layout, and lighting throughout the rollout.
LingBot-World~2.0 and WorldCrafter become progressively darker, HY-Nomas develops a yellow-orange tint, and EchoWM intermittently loses the lantern in the character's hand.}
\label{fig:qual_stylized}
\end{figure*}

\paragraph{Autoregressive generation.}
On Orbia (\cref{tab:orbia}), four-step \solarmodel with Memory LoRA ranks first among the compared models (81.41 overall).
\cref{fig:qual_stylized} compares minute-long rollouts in a cartoon-style third-person scene under identical initial frames and keyboard actions.
\solarmodel preserves the character's appearance, scene layout, and lighting throughout the rollout.
LingBot-World~2.0~\citep{gao2026lingbot2} and WorldCrafter~\citep{yu2026worldcrafterconsistentvideoworld} become progressively darker, HY-Nomas~\citep{chen2026hynomasfreeforminteractiveworld} develops a yellow-orange tint, and EchoWM~\citep{zhang2026echowmopenenterableomnimodal} intermittently loses the character's lantern.

\begin{figure}[t]
\centering
\includegraphics[width=\linewidth]{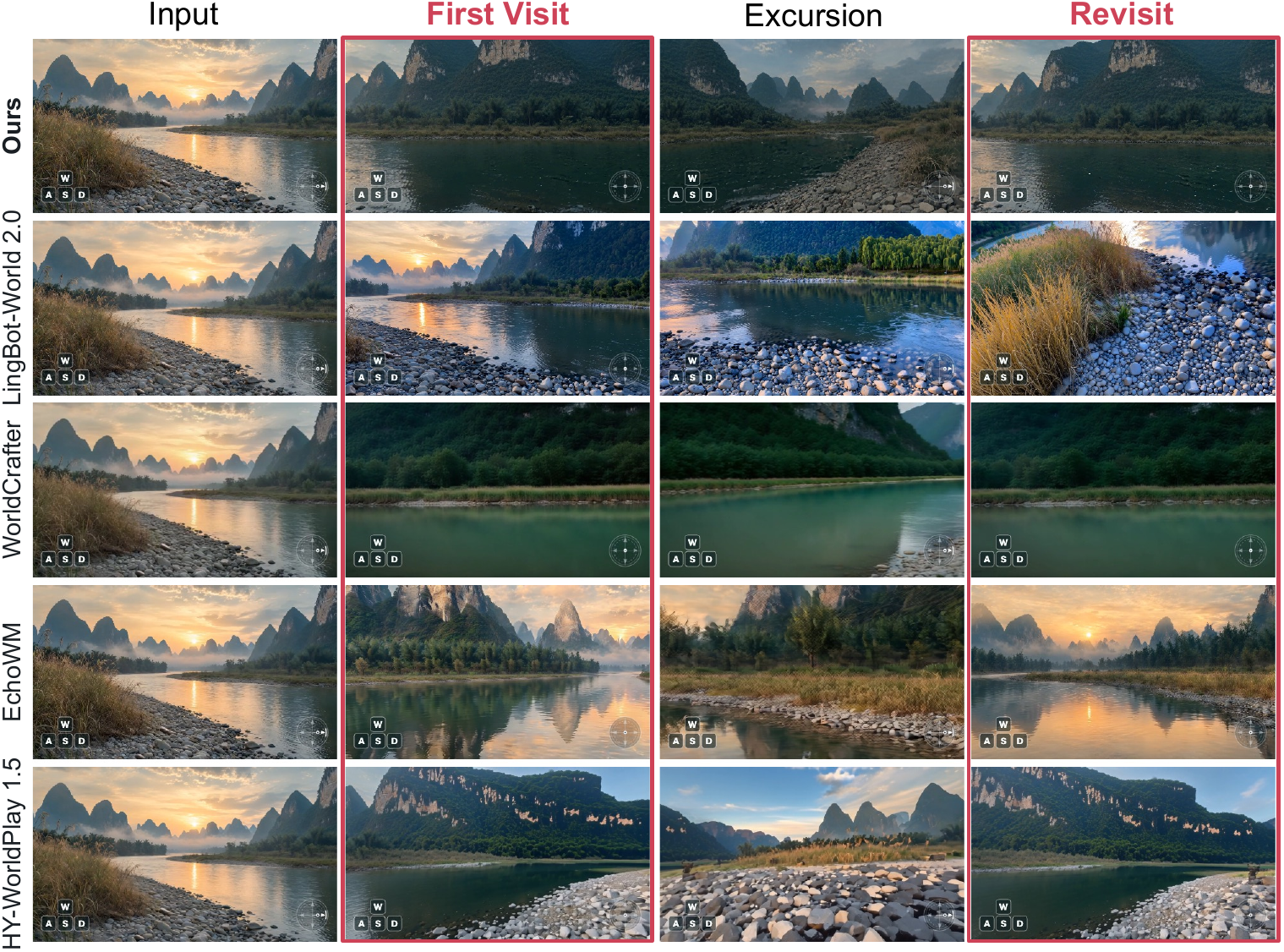}
\caption{\textbf{Qualitative comparison of scene memory on revisit.}
All methods start from the same input frame.
The camera reaches a location (\emph{First Visit}), moves away (\emph{Excursion}), and returns (\emph{Revisit}).
With Memory LoRA, \solarmodel recovers the same cliffs, river bank, and water on return.}
\label{fig:qual_memory}
\end{figure}

\paragraph{Plug-in memory.}
The four-step student uses a single Memory LoRA trained on the frozen Stage~1 initializer, without a memory-equipped teacher or further distillation.
On Orbia (\cref{tab:orbia}), persistence improves from 70.28 for \solarbaseline (4-step) without memory to 79.89 for our memory-equipped student.
\cref{fig:qual_memory} tests scene recall when the camera leaves a location and later returns.
On return, \solarmodel recovers the cliffs, river bank, and water from the first visit.
LingBot-World~2.0~\citep{gao2026lingbot2} and EchoWM~\citep{zhang2026echowmopenenterableomnimodal} instead return to a different view, a close-up of grass and pebbles and a different mountain skyline, respectively.
These results support transferring teacher-forced memory learning to the student's generated history.

\begin{figure}[t]
\centering
\includegraphics[width=\linewidth]{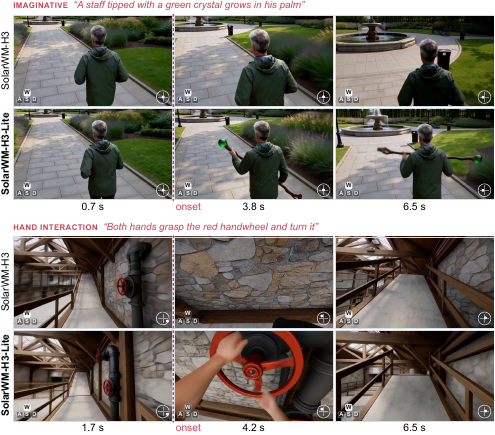}
\caption{\textbf{Qualitative comparison of student event control.}
Rows compare the four-step \solarbaseline student and the \solarmodel student equipped with Event LoRA.
Columns are before the onset chunk, after it, and the end of the rollout.}
\label{fig:qual_event}
\end{figure}

\paragraph{Plug-in events.}
Event LoRA adds interactive event control to the fixed four-step student.
Using the same initial frame, camera path, and event text for each example, \solarmodel generates a green-crystal staff and a two-handed grasp of the red handwheel after onset, whereas neither response appears in the corresponding \solarbaseline outputs (\cref{fig:qual_event}).
In a pilot comparison on eight multi-event cases, we observed repeated actions and conflicting changes to the same object when retaining all prior event tokens. Replacing the active event avoided these behaviors in the pilot.
In \cref{fig:multievent}, snow remains after the lighting event replaces the snow event, and the tram arrives with both earlier changes retained.

\subsection{Inference Throughput and Latency}
\label{sec:runtime_results}

Each chunk includes four denoising passes and one KV-cache refresh, producing 17 retained frames (5 latents).
The optimizations in \cref{sec:Realtime} reduce full DiT chunk time from 2,396.5\,ms to 539.9\,ms, raising equivalent throughput from 7.1 to 31.5\,FPS.
With streaming VAE decoding, the serial DiT--VAE pipeline reaches 24.4\,FPS in steady state.
Without waiting for future-chunk latents, it reduces backend action-to-first-frame latency from 6.90\,s to 0.58\,s.

\section{Conclusion}
\label{sec:conclusion}

\project reduces the cost of training and extending interactive world models through curated data and transferable capability LoRAs.
Using 67k clips, under 5\% of~\mbox{SolarWM's} corpus, \solarmodel cuts FVD by 23\% with one-fifth the bidirectional adaptation steps while preserving the backbone's audio-visual generation capabilities.
Event and memory LoRAs trained on the frozen Stage~1 initializer transfer to the fixed four-step Stage~2 student without new teachers or distillation.
Together with real-time inference, these results offer a practical path to world models that are cheaper to train and easier to extend.

\clearpage

\definecolor{memoryteal}{HTML}{206B69}
\definecolor{memoryochre}{HTML}{A34D24}
\definecolor{memoryink}{HTML}{263746}
\definecolor{memoryline}{HTML}{C5CED1}
\definecolor{rtpanel}{HTML}{F6F5F0}
\definecolor{rttrack}{HTML}{E7E4DB}
\definecolor{rtborder}{HTML}{DCD9CE}
\definecolor{rtink}{HTML}{1E211F}
\definecolor{rtmuted}{HTML}{5E5D59}
\definecolor{rtdit}{HTML}{347565}
\definecolor{rtprev}{HTML}{8D8999}
\definecolor{rtwait}{HTML}{C18D42}
\definecolor{rtwaitink}{HTML}{8F5E1B}
\definecolor{rtvae}{HTML}{D97757}
\definecolor{evclay}{HTML}{C06C47}
\definecolor{evclayink}{HTML}{8F4729}
\definecolor{evgold}{HTML}{8B6B3F}
\definecolor{evgolddeep}{HTML}{70522D}
\definecolor{evgoldmid}{HTML}{A1875D}
\definecolor{evgoldlt}{HTML}{B5A081}
\definecolor{evgoldpale}{HTML}{C8BA9F}
\definecolor{evstone}{HTML}{C9C5BB}
\newcommand{\smallhead}[1]{\par\smallskip\noindent\textbf{#1.}\enspace}
\newcommand{\memoryTableStyle}{%
  \definecolor{scoreblue}{RGB}{232,240,249}%
  \setlength{\tabcolsep}{3pt}%
  \setlength{\aboverulesep}{1pt}\setlength{\belowrulesep}{1pt}%
  \renewcommand{\arraystretch}{1.14}\scriptsize}

\newcommand{\suppvideonote}{%
  \par\vspace{.35em}\noindent
  \begingroup
  \setlength{\fboxsep}{6pt}%
  \fcolorbox{memoryteal!65}{memoryteal!6}{%
    \parbox{\dimexpr\textwidth-2\fboxsep-2\fboxrule\relax}{%
      \centering\normalfont\normalsize
      {\large\bfseries\color{memoryteal}Video results}\enspace
      Watch the generated videos with sound on the \href{\projectwebsite}{project website}.}}%
  \endgroup\par}
\patchcmd{\maketitlesupplementary}{\vspace{1.0em}}{\suppvideonote\vspace{1.0em}}%
  {}{\PackageError{supplement}{Could not insert the video results note}{}}
\maketitlesupplementary

\section{More Details: Data Engine and Curation}
\label{app:data-engine}
\subsection{Unified multi-source data engine}
\label{supp:data-engine}
\project builds directly on the reconfigurable multi-source data engine of SolarWM~\citep{huang2026solarwmopendatascalable}.
Rather than discarding clips during ingestion, the engine processes and annotates each canonical clip before applying training-time selection rules.
Rejected clips remain archived alongside their annotations, quality metrics, and failure codes so new recipes can adjust thresholds or source ratios without rerunning camera estimation, captioning, or quality scoring.

\smallhead{Canonical corpus and sample schema}
The canonical pool comprises 1,425,694 clips ($\sim$25.85\,TB) drawn from 10 source datasets: ABOT-World~\citep{jiang2026abotworld}, DL3DV~\citep{ling2023dl3dv}, MiraData~\citep{ju2024miradata}, RealCam~\citep{zheng2025realcam}, SpatialVID~\citep{wang2025spatialvid}, Sekai-Game and Sekai-Walking~\citep{li2025sekai}, MIND~\citep{ye2026mind}, MultiCamVideo~\citep{bai2025recammaster}, and OmniWorld~\citep{zhou2025omniworld}.
Splitting DL3DV into 10\,s and 60\,s views and adding three Clean Plate derivatives yields 14 independently addressable dataset owners.
Each canonical clip obeys one unified frame-aligned sample contract:
\begin{equation}
  \mathcal{S}_i = (V_i,\, P_i,\, K_i,\, C_i,\, m_i,\, q_i,\, \pi_i),
  \label{eq:data_schema}
\end{equation}
where $V_i$ is the video clip, $P_i \in \mathbb{R}^{N\times 4\times 4}$ holds metric camera-to-world transforms, $K_i \in \mathbb{R}^{N\times 4}$ stores per-frame pixel intrinsics $(f_x, f_y, c_x, c_y)$, $C_i$ is the dense caption, $m_i$ contains source metadata, $q_i$ collects quality and motion metrics, and $\pi_i$ records provenance.
Three logical layers remain decoupled: the physical corpus holds canonical samples, logical recipes define splits and source weights via indices, and model views store backbone-specific latents.

\subsection{Annotation, clean plates, and filtering}
\label{supp:data-pipeline}

\smallhead{Metric-scale camera annotation}
Following the multi-route camera annotation design of SANA-WM~\citep{zhu2026sanawm}, the engine selects its geometry route per source.
For video-only sources, Pi3X predicts temporally consistent scene structure while MoGe-2 supplies per-frame metric depth anchors.
Their aligned depths feed a modified ViPE SLAM backend that estimates 6-DoF camera trajectories and runs bundle adjustment with per-frame intrinsics $(f_x, f_y, c_x, c_y)$ initialized by GeoCalib, handling zoom and focal drift across clips.
When a source supplies ground-truth or COLMAP poses, the engine preserves that trajectory and estimates metric scale through a robust Umeyama $\mathrm{Sim}(3)$ fit re-estimated on the lowest-residual 80\% of frames.
Each sample must pass checks for finite geometry, valid field of view, focal consistency $|f_x - f_y| / (\tfrac{1}{2}(f_x + f_y) + \epsilon)$, and scale stability $\mathrm{std}(s)/\mathrm{mean}(s)$; missing data fail closed.

\smallhead{Clean plate processing}
Uncontrolled people and vehicles introduce visual motion that camera trajectories cannot explain.
To provide cleaner navigation supervision, the engine produces three derivative owners (SpatialVID-Clean, MiraData-Clean, and Sekai-Walking-Clean; 543k clips total) using the LTX-2.3 Clean Plate pipeline, which removes dynamic entities while preserving scene layout and source camera motion.
Because removal can introduce texture artifacts or discontinuities, each clean clip undergoes fresh captioning, quality scoring, and metric scale verification from exact source-frame correspondences.

\smallhead{Multi-axis quality annotation and tiering}
No single score captures suitability for interactive rollout.
Accordingly, the engine records five complementary metric groups per clip: camera integrity, visual quality (saturation and mean DOVER score), motion magnitude (VMAF Motion and UniMatch/GMFlow), cut counts (PySceneDetect and VLM scene transitions), and semantic screening (quality rating, entity density, scene type, and explicit indicators including \texttt{blurry}, \texttt{ui\_overlay}, \texttt{watermark}, and \texttt{near\_static}).
Dense captions describe only persistent scene structure and lighting while excluding actions and camera terminology so text conditions do not leak camera motion.
Frozen per-owner selection policies partition all 1,425,694 clips into three disjoint tiers: 404,795 \texttt{xhigh}, 471,798 \texttt{high}, and 549,101 \texttt{rejected} clips (\cref{supp:tab:data-engine}).

\begin{table}[!ht]
\caption{\textbf{Canonical multi-source engine inventory and \project curated mixtures.} Top: full 1.43M-clip canonical pool~\citep{huang2026solarwmopendatascalable} across 14 dataset owners. Bottom: compact 67k curated base set and adapter training mixtures used in \project.}
\label{supp:tab:data-engine}
\centering\memoryTableStyle
\begin{NiceTabular}{@{}>{\raggedright\arraybackslash}p{.50\columnwidth}>{\raggedleft\arraybackslash}p{.20\columnwidth}>{\raggedleft\arraybackslash}p{\dimexpr.30\columnwidth-4\tabcolsep\relax}@{}}
\CodeBefore \rowcolor{scoreblue}{5,11}
\Body
\toprule[.8pt]
\textbf{Partition / training subset} & \textbf{Clips / seqs.} & \textbf{Share / note}\\\midrule[.5pt]
Canonical \texttt{xhigh} tier (14 owners) & 404,795 & 28.4\% of 1.43M\\
Canonical \texttt{high} tier (14 owners) & 471,798 & 33.1\% of 1.43M\\
Canonical \texttt{rejected} archive & 549,101 & 38.5\% archived\\\midrule[.3pt]
\textbf{Canonical pool total ($\sim$25.85\,TB)} & \textbf{1,425,694} & \textbf{10 sources}\\\midrule[.5pt]
Real-world walking navigation & 21,512 & 32.1\% of base\\
Audio-visual exploration & 15,868 & 23.7\% of base\\
Synthesized H3 events & 14,978 & 22.3\% of base\\
Real-anchor event clips & 11,454 & 17.1\% of base\\
Game navigation & 3,262 & 4.9\% of base\\\midrule[.3pt]
\textbf{\project curated base (train)} & \textbf{67,074} & \textbf{4.7\% of 1.43M}\\
Event LoRA mixture (train) & 79,517 & 48.0\% event\\
Memory LoRA revisit set (train) & 3,282 & 1:1 w/ base\\\bottomrule[.8pt]
\end{NiceTabular}
\vspace{-3pt}
\end{table}

\subsection{Curating the 67k \project mixture}
\label{supp:data-curation}
Building on this canonical pool, \project selects a compact base mixture of 67,074 training clips (plus 2,221 held-out test clips), representing 4.7\% of the 1.43M-clip corpus (\cref{fig:data-curation,supp:tab:data-engine}).
Each clip is standardized to 158 frames (47 VAE latents, 24\,fps, $768\times 1344$) with metric 6-DoF cameras and aligned audio.
Offline curation assigns distinct tools to each modality: Kimi-K3~\citep{kimiteam2026kimik3openfrontier} handles prompt generation and visual quality screening, Qwen3-Omni~\citep{xu2025qwen3omnitechnicalreport} generates aligned audio descriptions, and ViPE estimates metric camera trajectories.
Within the 67,074-clip base mixture, event clips keep event descriptions inside the scene caption so base stages retain MiniMax-H3's native audio-video and prompt-following behavior.
Adapter training then branches cleanly via logical recipes: Event LoRA adds 12,444 hand and imaginative event clips (yielding 79,517 training clips after excluding one late-onset sample), while Memory LoRA pairs 3,282 revisit sequences with base clips in a $1{:}1$ ratio (\cref{app:scene-memory,app:event-control}).

\section{More Details: Memory}
\label{app:scene-memory}
\newcommand{\fimage}[2]{\includegraphics[width=#1]{fig/memory_supp/#2.jpg}}
\newcommand{\tile}[3]{\begin{minipage}[t]{#1}\centering\fimage{\linewidth}{#2}\\[-1pt]{\sffamily\footnotesize #3}\end{minipage}}
\newcommand{\curvepanel}[6]{%
\begin{tikzpicture}
\begin{axis}[width=.83\linewidth,height=.88cm,scale only axis,enlarge x limits=false,
 xmin=0,xmax=60,ymin=0,ymax=180,xtick={0,10,20,30,40,50,60},
 xticklabels={0 s,10,20,30,40,50,60 s},ytick={0,90,180},yticklabels={$0^\circ$,$90^\circ$,$180^\circ$},
 tick label style={font=\sffamily\scriptsize},axis line style={memoryline},
 tick style={memoryline},tick align=outside,axis lines*=left,
 ymajorgrids=true,grid style={memoryline!48},tick label style={font=\sffamily\scriptsize},
 clip=false]
 \addplot[draw=memoryteal,line width=.85pt] table[x=seconds,y=degrees]{fig/memory_supp/#1-trace.dat};
 \addplot[only marks,mark=*,mark size=1.9pt,color=memoryochre] coordinates {(#2,0)(#3,#4)};
 \addplot[only marks,mark=triangle*,mark size=2.15pt,color=memoryink] coordinates {(#5,#6)};
\end{axis}\end{tikzpicture}}
\newcommand{\scene}[7]{%
{\sffamily\small\bfseries #1}\par\vspace{1pt}
\noindent\tile{.327\linewidth}{#2-first}{First visit\\#3 s}\hfill
\tile{.327\linewidth}{#2-away}{Excursion\\#4 s}\hfill
\tile{.327\linewidth}{#2-revisit}{Return\\#5 s}\par
\noindent\curvepanel{#2}{#3}{#5}{#6}{#4}{#7}\par}
\newcommand{\match}[4]{\begin{minipage}[t]{.155\linewidth}\centering\fimage{\linewidth}{retrieval-#1}\\[-1pt]{\sffamily\scriptsize\bfseries #2}\\[-2pt]{\sffamily\scriptsize #3}\\[-2pt]{\sffamily\scriptsize #4}\end{minipage}}
\subsection{Constructing revisit supervision}
\label{supp:mem-data}
Learning to use memory requires repeated visits in which the model requires an earlier observation to restore a scene detail. Therefore, we keep revisit pairs in which that detail leaves the field of view long enough for its last observation to fall outside the recent context window. On return, retrieved history supplies details such as a sign's shape or a storefront's layout across long camera excursions.

\begin{figure}[hb]
\centering
\scene{(a) Seaside at night\enspace /\enspace Static panorama}{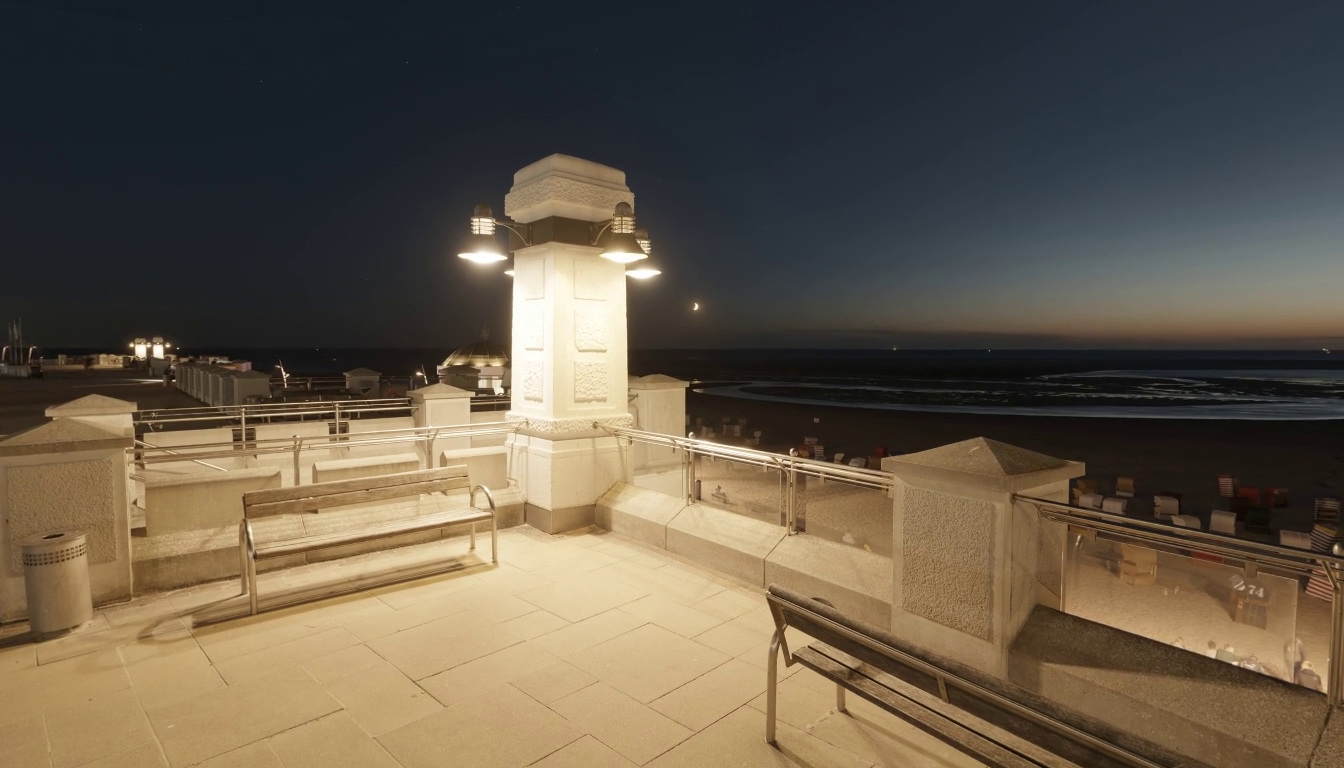}{11.17}{27.75}{39.17}{1}{175.14}
\scene{(b) Exhibition hall\enspace /\enspace Moving panorama}{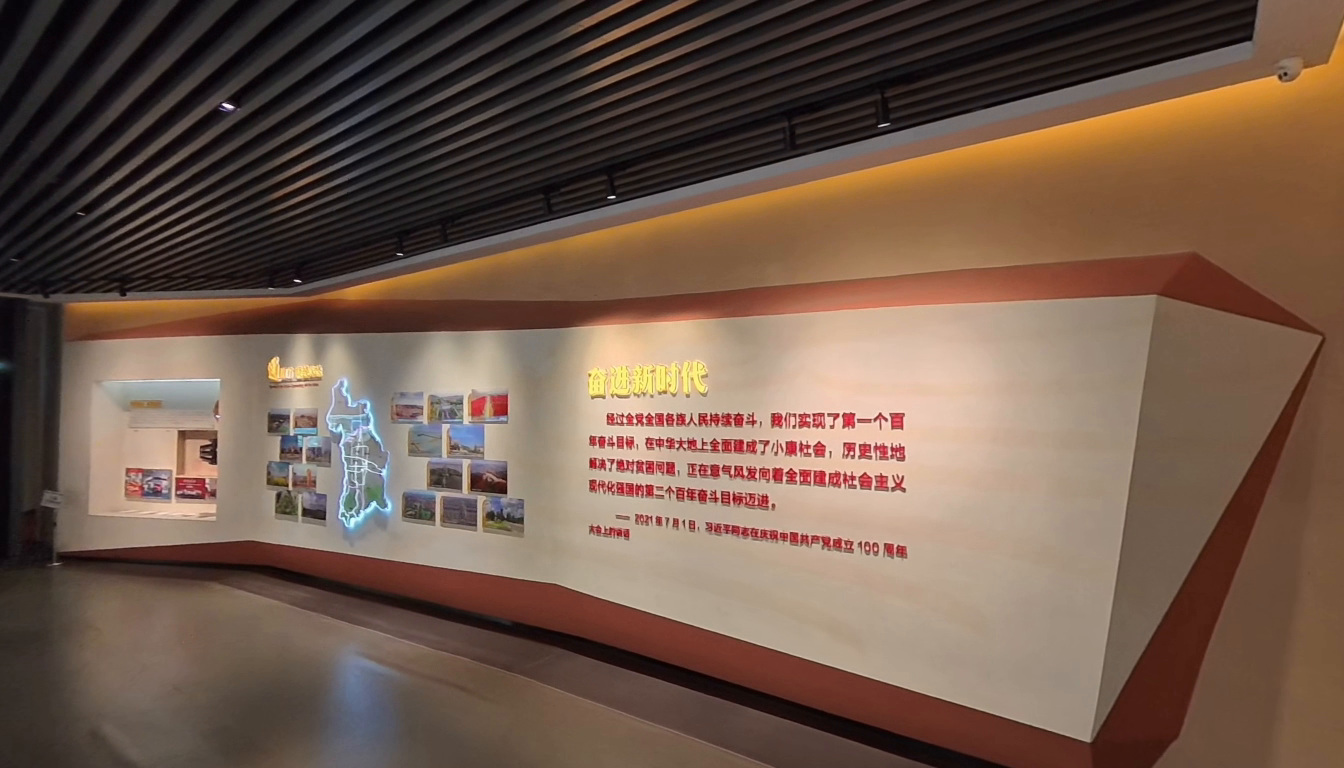}{6.96}{15.75}{31.25}{30}{164.34}
\caption{\textbf{Two departures and returns in the training data.} Each curve plots the angle from the first observation's viewing direction over a 60-second clip. Circles mark the first observation and return, and the triangle marks the intervening excursion frame. At the seaside the camera returns within about $1^\circ$ of its earlier direction after 28.0\,s. In the hall it returns within about $30^\circ$ after 24.3\,s, from a position about 3.0\,m away.}
\label{supp:fig:paths}
\end{figure}

Collecting such pairs with a conventional camera requires planning both visits at capture time. In contrast, a $360^\circ$ panorama lets us choose the viewing direction after capture and render multiple departure and return paths from one source. From a static panorama, we rotate the camera about a fixed center; from a moving panoramic video, we retain recorded translation and steer the camera back toward the scene to produce returns with parallax (\cref{supp:fig:paths}).

\smallhead{Rendering and quality review}
We render 60-second perspective views at 24\,fps and $768\!\times\!1344$ with per-frame camera poses and intrinsics. For static scenes we reuse six camera paths. Moving scenes retain the recorded translations, scaled to metric units. We manually review each candidate pair to check that the scene detail has left the recent window and can be identified again on return. We retain only pairs that pass this review for training. We assign all trajectories from the same source group to one split. The training set contains 3,282 sequences (3,014 from static panoramas and 268 from moving panoramas), and the validation set contains 16 (eight per source). During training, we sample static and moving panorama sequences at a $3{:}1$ ratio.

\subsection{Retrieving and using historical latents}
\label{supp:mem-retrieval}
The recent KV cache supplies continuity between adjacent chunks. To recover an older view, we index each completed chunk's five latent frames by camera pose and intrinsics. For each new chunk, we retrieve up to five older views using only the prescribed camera trajectory and intrinsics.

\begin{figure*}[!t]
\centering
\begin{tikzpicture}[x=1cm,y=1cm,font=\sffamily\footnotesize]
\fill[memoryteal!12] (0,0) rectangle (7.2,.65);
\fill[memoryink!12] (7.28,0) rectangle (13,.65);
\fill[memoryochre!14] (13.08,0) rectangle (16.2,.65);
\node[text=memoryteal] at (3.6,.33) {Eligible bank $\;\cdots\  j-7,\ j-6$};
\node at (10.14,.33) {Recent cache $\;j-5,\ldots,j-1$};
\node[text=memoryochre] at (14.64,.33) {Query $j$};
\draw[->,thick,memoryteal] (3.6,0) -- (3.6,-.33) -- (14.64,-.33) -- (14.64,-.04);
\node[fill=white,text=memoryteal,inner sep=2pt] at (8.6,-.33) {up to five historical latent frames};
\end{tikzpicture}\par\medskip
\match{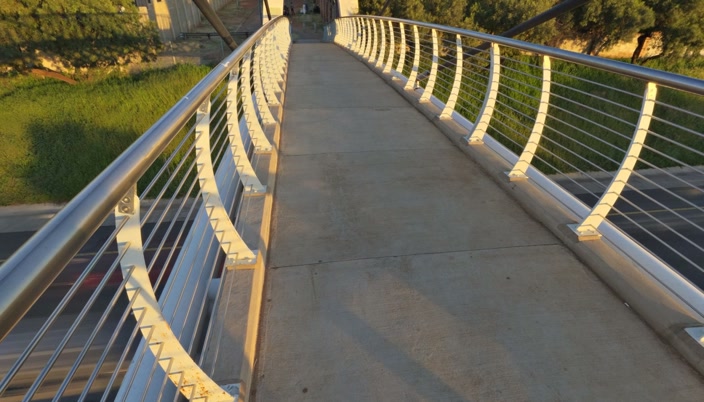}{Query}{48.71 s}{frame 1169}\hfill
\match{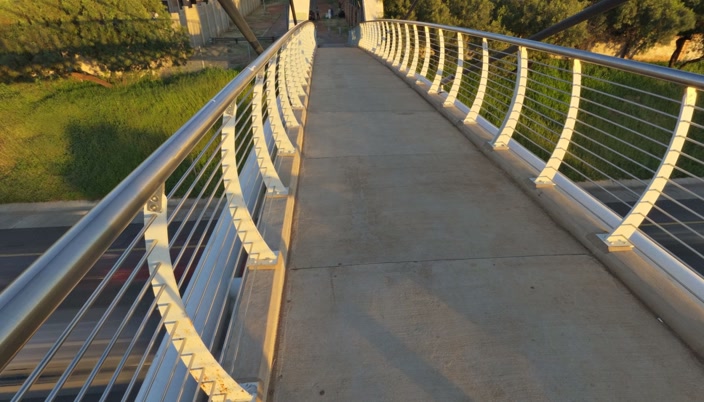}{Rank 1}{9.58 s}{0.952}\hfill
\match{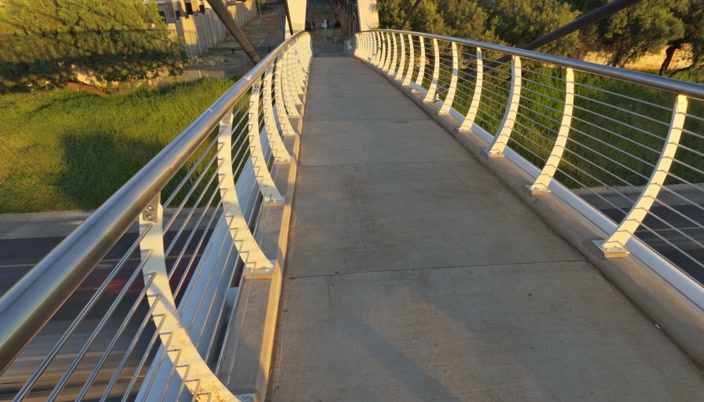}{Rank 2}{9.42 s}{0.937}\hfill
\match{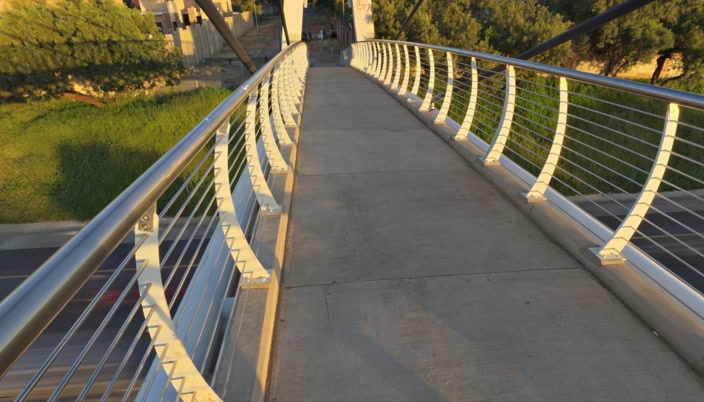}{Rank 3}{9.25 s}{0.882}\hfill
\match{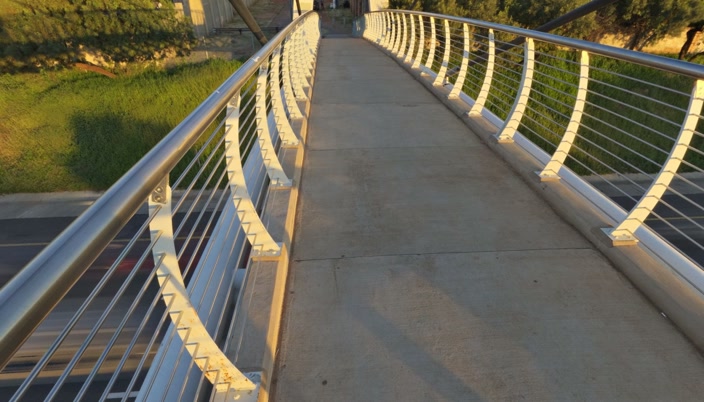}{Rank 4}{9.75 s}{0.866}\hfill
\match{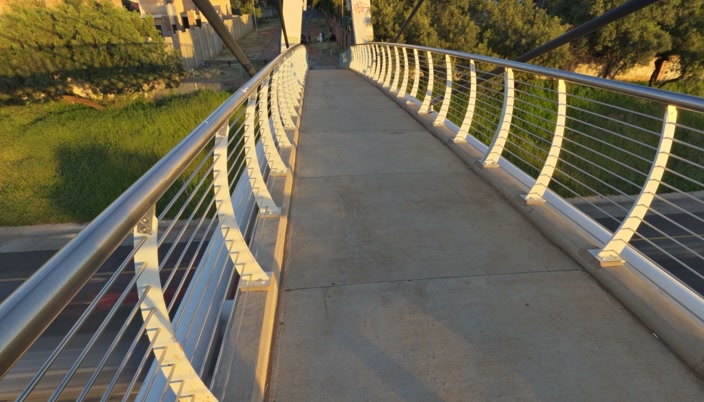}{Rank 5}{9.21 s}{0.863}
\caption{\textbf{A retrieval replay on a rendered camera path.} For chunk 68, the 315 candidate latents come from chunks 0--62. The five highest-scoring poses all fall on an earlier pass across the bridge. Each rank lists the RGB timestamp and geometric score. In the model, the corresponding latent slots are retrieved.}
\label{supp:fig:replay}
\end{figure*}

\begin{figure*}[!t]
\centering
\scriptsize
\setlength{\tabcolsep}{1.5pt}
\newcommand{\visitframe}[1]{\raisebox{-.5\height}{\fimage{.216\linewidth}{#1}}}
\newcommand{\modelrow}[2]{%
  \raisebox{-.5\height}{\rotatebox{90}{\textsf{#1}}} &
  \visitframe{case_0160-first-#2} & \visitframe{case_0160-revisit-#2} &
  \visitframe{case_0170-first-#2} & \visitframe{case_0170-revisit-#2}}
\begin{tabular}{@{}ccccc@{}}
& \multicolumn{2}{c}{\textbf{Street market}} & \multicolumn{2}{c}{\textbf{Stone passage}}\\
& First visit, 11.25 s & Revisit, 49.25 s & First visit, 9.12 s & Revisit, 50.88 s\\[2pt]
\modelrow{w/o memory}{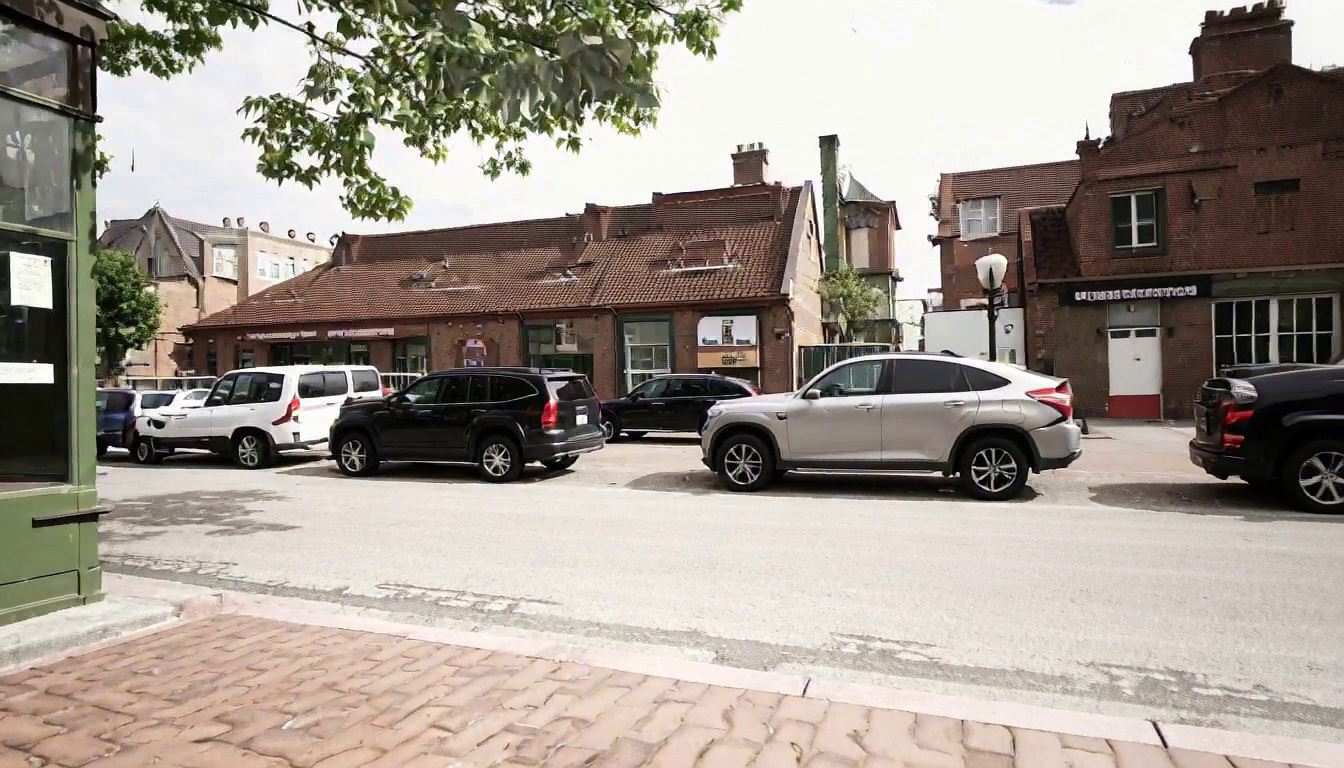}\\[2pt]
\modelrow{w/ memory}{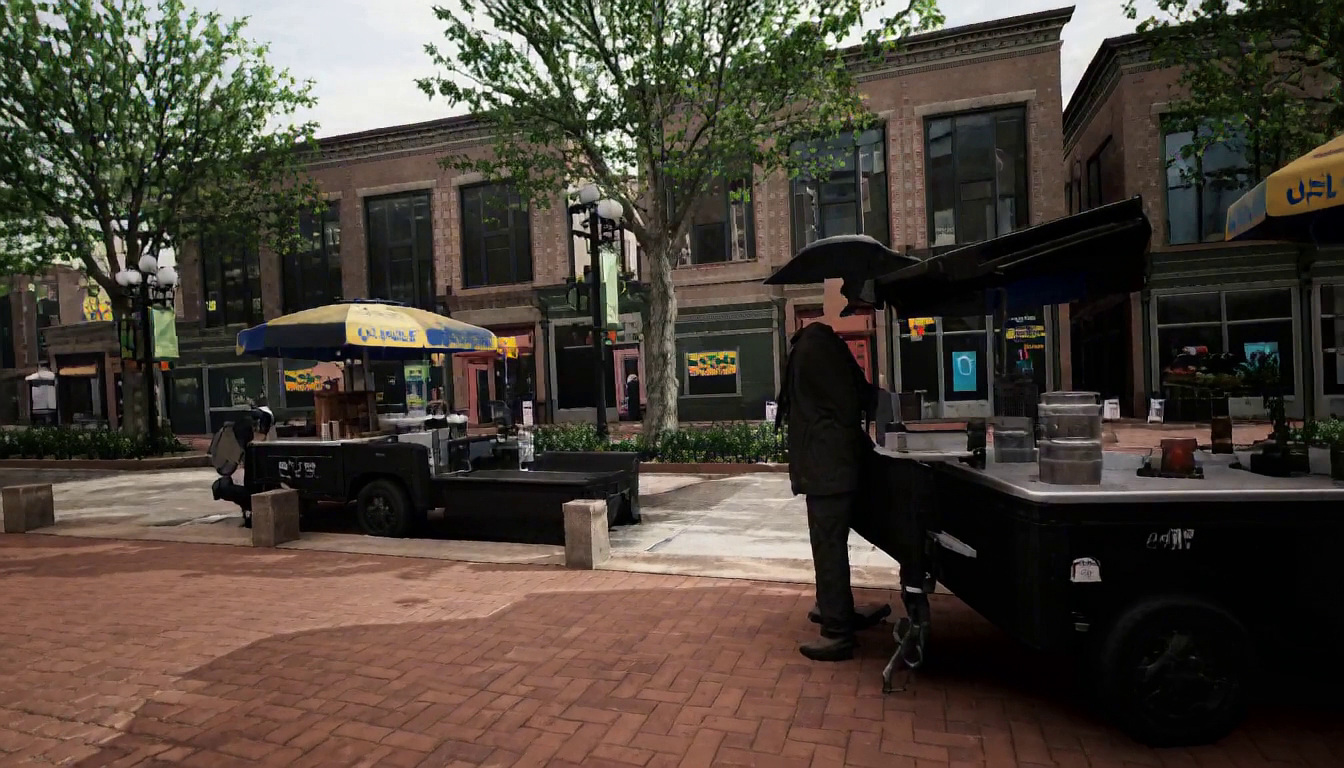}\\
\end{tabular}
\caption{\textbf{Paired Orbia revisits.} In the street market (case 0160), the cart and umbrella remain in front of the storefronts with Memory. \solarbaseline returns to a street with parked cars. In the passage (case 0170), compare the iron gate beside the stone pier and the opening beyond it. The accompanying video shows both excursions and a continuous 180-second \solarbaseline{} + Memory rollout.}
\label{supp:fig:paired}
\end{figure*}

\smallhead{Candidate history}
We index chunks from zero. For query chunk $j$, the five most recent completed chunks remain in the KV window, while chunks with indices $b<j-5$ are eligible for retrieval. We use the query camera at its fifth latent slot, corresponding to RGB offset 13 in the 17-frame block. Because this pose comes from the input path, the first six queries start with an empty bank.

\smallhead{Geometric score}
Following HY-World~1.5 (WorldPlay)\footnote{Sun et al., \href{https://arxiv.org/abs/2512.14614}{arXiv:2512.14614}, 2025.} and Memorizon\footnote{Liao et al., \href{https://arxiv.org/abs/2610.00544}{arXiv:2610.00544}, 2026.}, we retrieve historical frames by camera field of view. For a query camera $q$, we sample an $8\!\times\!8$ image grid at the centers of four logarithmically spaced depth bins between 2 and 60 in original camera units. Let $n_i$ count how many of these 256 points fall inside the image and depth bounds of candidate camera $i$. The fraction $n_i/256$ estimates how much of the query frustum candidate $i$ covers, though occlusion can reduce overlap.

We rank candidates by this frustum coverage, adding penalties for camera displacement and angular rotation:
\begin{equation}
s_i = \frac{n_i}{256} - 0.05\,d_i - 0.8\,\theta_i ,
\end{equation}
where $d_i$ is the Euclidean distance between the two camera centers in original units, and $\theta_i$ is the angle in radians between their optical axes. We keep up to five top-scoring candidates, breaking ties by bank order; \cref{supp:fig:replay} shows the five views retrieved on a return across a bridge.

\smallhead{Training examples}
We encode each historical 17-frame block with the video VAE, then gather the selected slots. Their camera poses correspond to RGB offsets $(0,1,5,9,13)$. Encoding the full block preserves the temporal context used by the VAE. A 158-frame query window yields 47 encoded latents. The first 45 form nine query chunks, each paired with five memory slots. Two chunks may retrieve the same latent. The loss supervises the full query, including regions outside the retrieved views.

\begin{table}[!h]
\caption{\textbf{Memory training configuration for \solarbaseline.} The four-step student reuses this adapter at inference.}
\centering\memoryTableStyle
\begin{NiceTabular}{@{}>{\raggedright\arraybackslash}p{.26\columnwidth}>{\raggedright\arraybackslash}p{\dimexpr.74\columnwidth-2\tabcolsep\relax}@{}}
\CodeBefore \columncolor{scoreblue}{2}
\Body
\toprule[.8pt]
\textbf{Training setting} & \textbf{Memory adapter recipe}\\\midrule[.5pt]
Trainable parameters & Additive LoRA with $r=\alpha=384$. The backbone and Stage~1 adapter are frozen.\\
Optimizer & AdamW, learning rate $3\times10^{-5}$, 100 warm-up steps, $\beta=(0.9,0.95)$, weight decay 0.01.\\\bottomrule[.8pt]
\end{NiceTabular}
\end{table}

\smallhead{Conditioning and transfer}
Memory slots retain spatial position, share temporal RoPE index $-1$, and encode their own camera with PRoPE. We train the Memory LoRA on the frozen Stage~1 model by teacher forcing. Revisit and high-quality H3 batches are sampled in a $1{:}1$ ratio. H3 batches have an empty memory bank. At inference the same adapter is added to the four-step Stage~2 parent. Each completed chunk contributes generated latents to the bank and refreshed keys and values to the recent cache.

\smallhead{Causal access}
Each query reads its own memory group and recent history. A memory group reads the shared conditioning, its own five slots, and the preceding clean history window, while the current clean target and later queries remain hidden. Moreover, shared text and anchor tokens remain bank-free, preventing a later query's retrieval from leaking to earlier chunks. Storage increases with rollout length, while the number of retrieved slots and cached chunks read per step remains strictly bounded over time.

\subsection{Scene recall in four-step rollouts}
\label{supp:mem-results}
A revisit tests whether a model preserves what it generated on its first pass. Specifically, the two paired examples in \cref{supp:fig:paired} compare the published four-step \solarbaseline model with and without its Memory adapter. Within each pair, initial frame, camera path, prompt, and seed (42) match across both runs, enabling direct comparison between first visit and return.

\smallhead{Orbia evaluation}
On 720 cases, adding Memory to \solarbaseline increases persistence by 5.22 points (\cref{supp:tab:orbia}). In addition, \cref{tab:orbia} reports the full \solarmodel system, reflecting both the updated student backbone and its attached plug-in Memory LoRA adapter.

\begin{table}[htbp]
\caption{\textbf{Orbia scores by model version.} The Orbia leaderboard provides the \solarbaseline scores.}
\label{supp:tab:orbia}
\centering\memoryTableStyle
\begin{NiceTabular}{@{}p{\dimexpr\columnwidth-94pt-4\tabcolsep\relax}*{2}{>{\centering\arraybackslash}p{47pt}}@{}}
\CodeBefore \rowcolor{scoreblue}{4}
\Body
\toprule[.8pt]
\textbf{Four-step model} & \textbf{Overall} & \textbf{Persistence}\\\midrule[.5pt]
\solarbaseline & 76.32 & 70.28\\
\solarbaseline{} + Memory & 77.46 & 75.50\\\midrule[.5pt]
\textbf{\solarmodel{} + Memory} & \textbf{81.41} & \textbf{79.89}\\\bottomrule[.8pt]
\end{NiceTabular}
\end{table}

\begin{figure*}[p]
\centering
\includegraphics[width=0.85\textwidth]{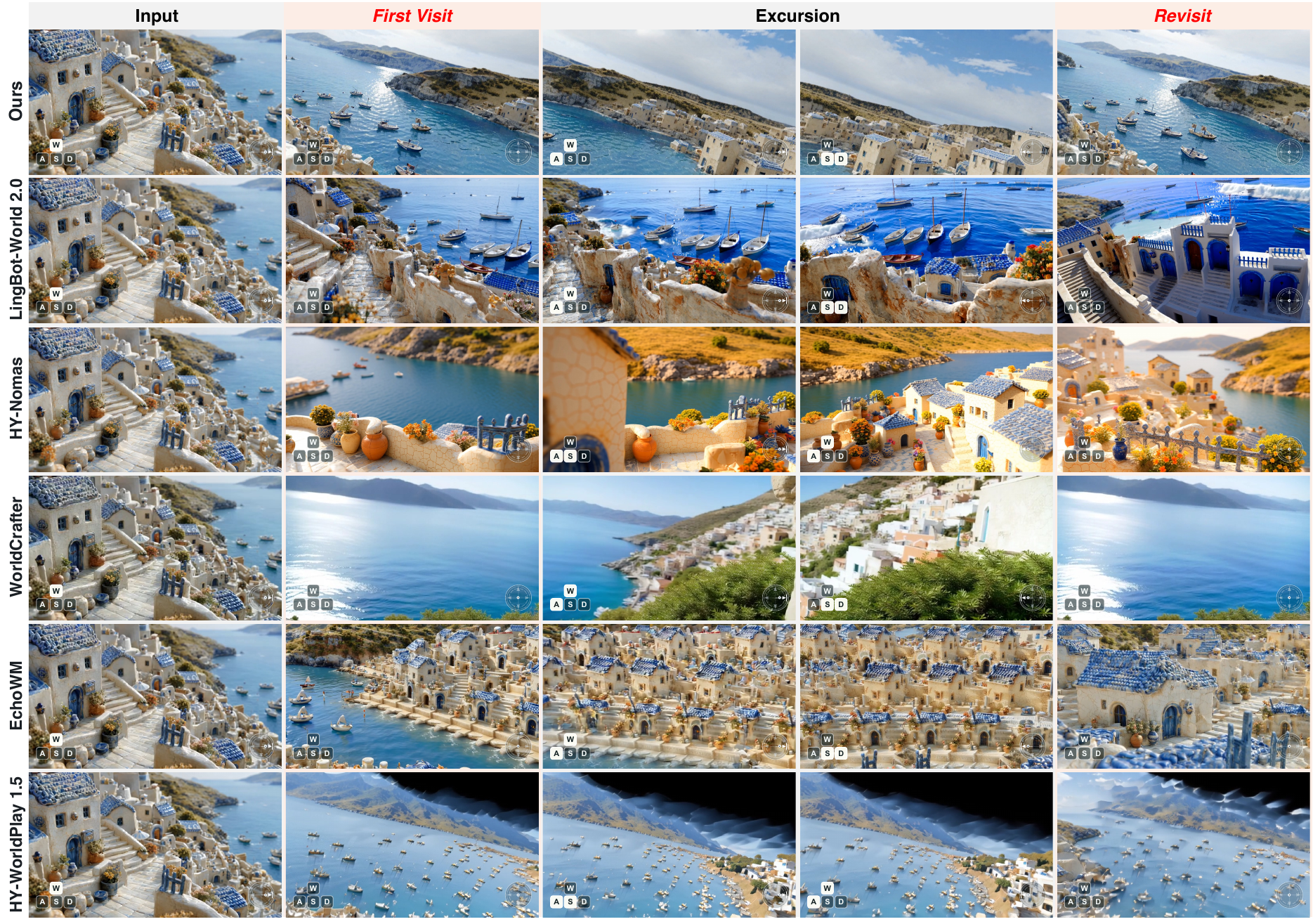}
\vspace{-3mm}
\caption{\textbf{Revisit Comparison.} Compare the first visit (column 2) with the return (column 5).}
\label{supp:fig:revisit-1}
\end{figure*}

\begin{figure*}[p]
\centering
\includegraphics[width=0.85\textwidth]{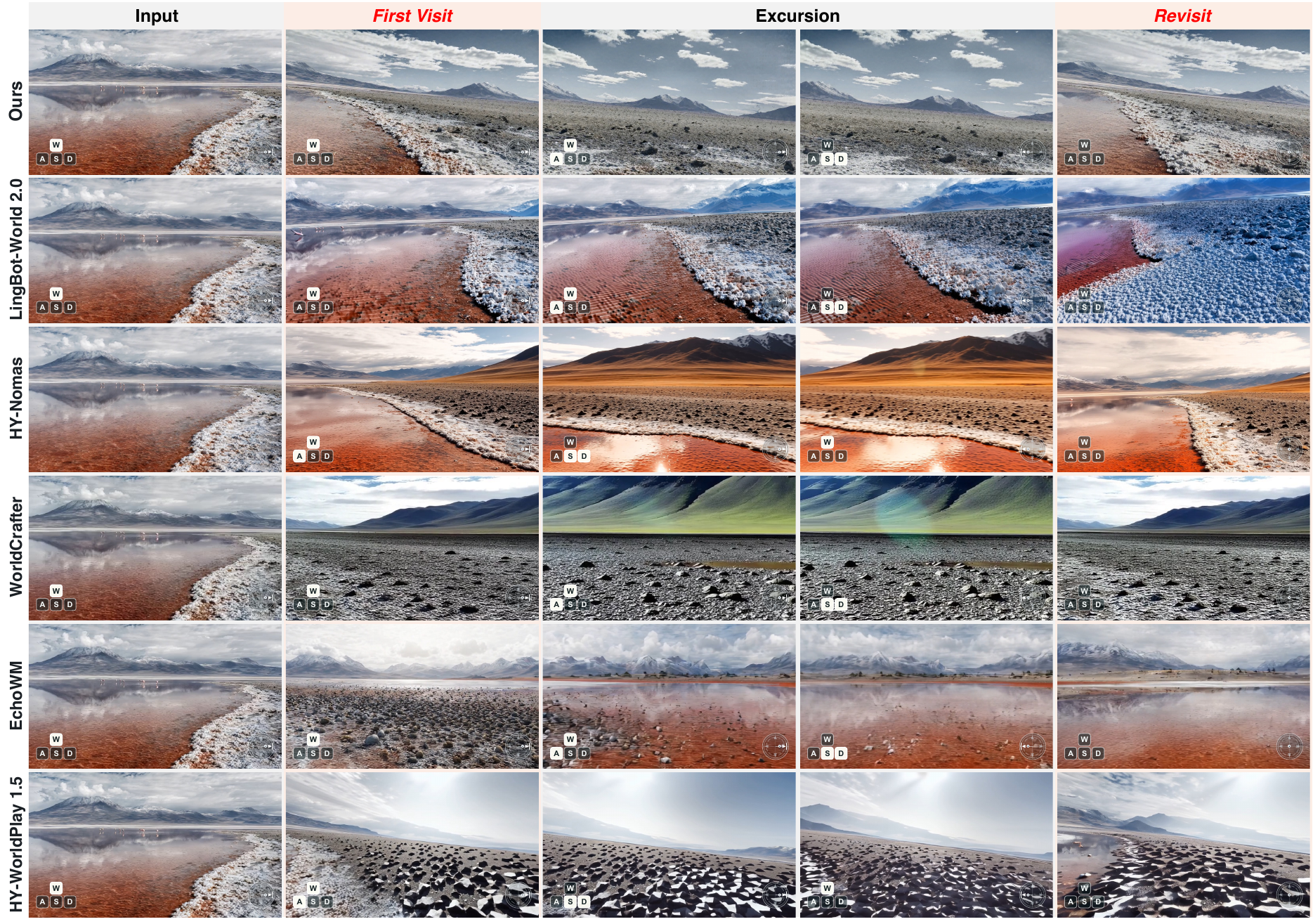}
\vspace{-3mm}
\caption{\textbf{Revisit Comparison.} Compare the first visit (column 2) with the return (column 5).}
\label{supp:fig:revisit-2}
\end{figure*}

\begin{figure*}[p]
\centering
\includegraphics[width=0.85\textwidth]{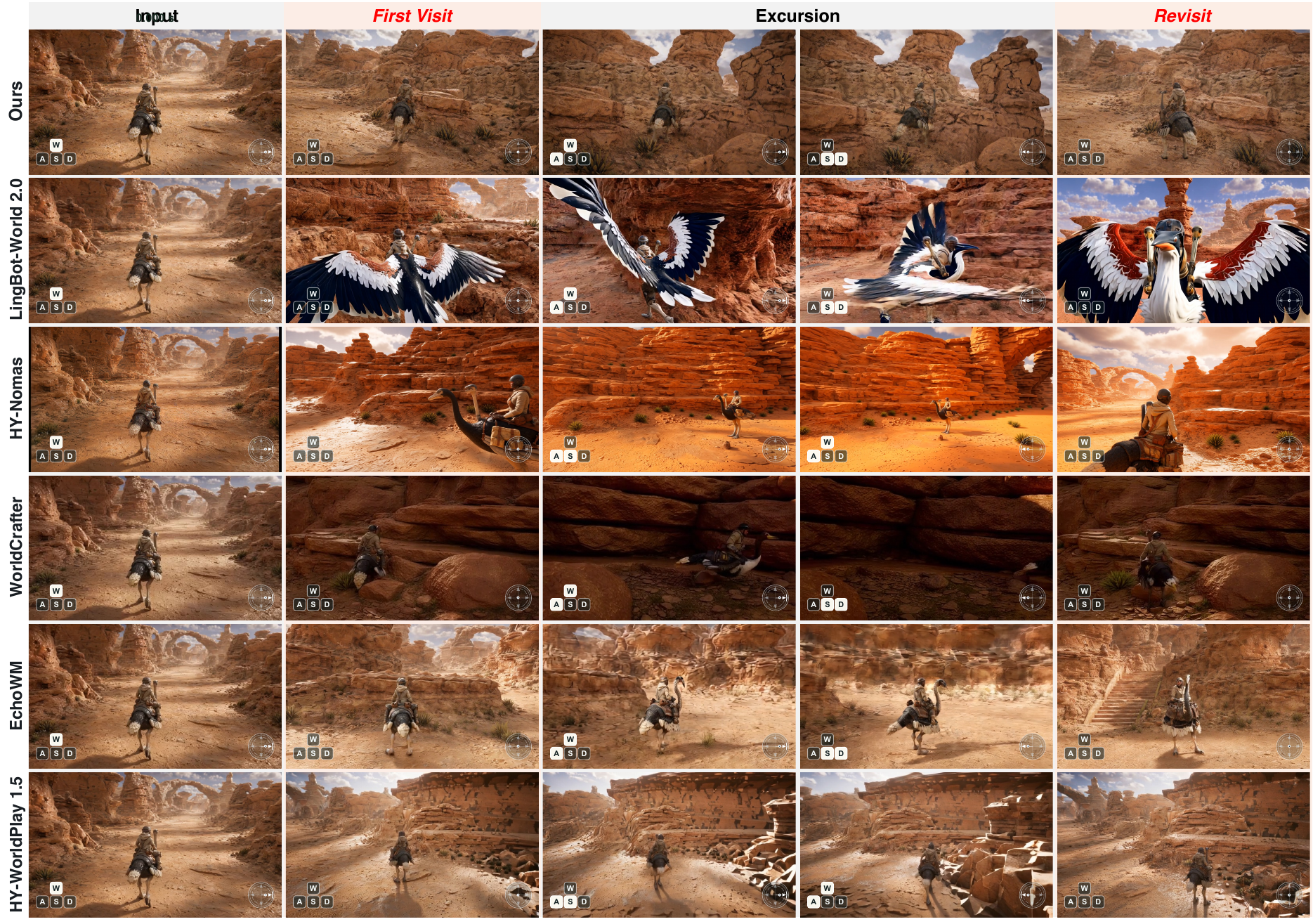}
\vspace{-3mm}
\caption{\textbf{Revisit Comparison.} Compare the first visit (column 2) with the return (column 5).}
\label{supp:fig:revisit-3}
\end{figure*}

\begin{figure*}[p]
\centering
\includegraphics[width=0.85\textwidth]{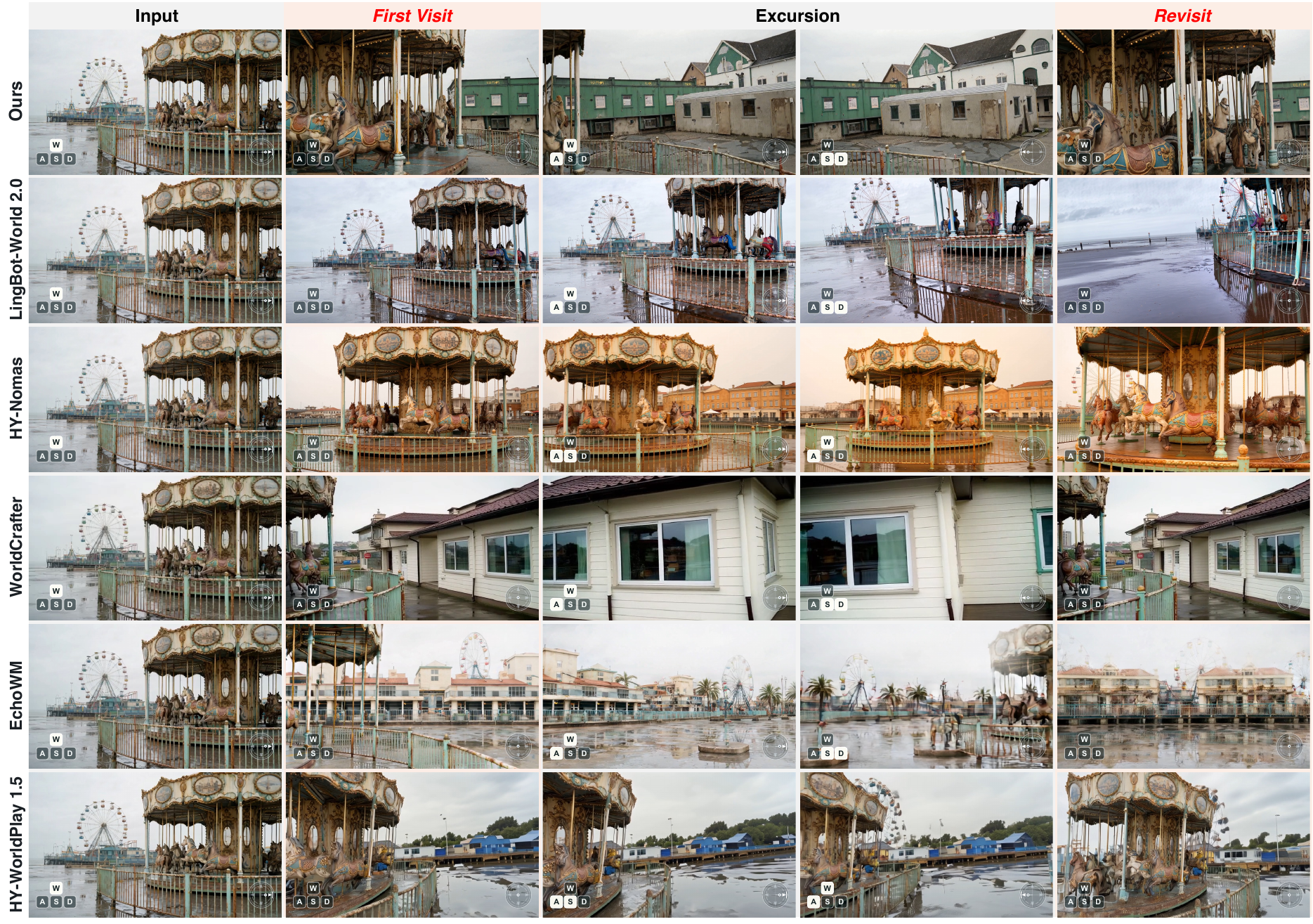}
\vspace{-3mm}
\caption{\textbf{Revisit Comparison.} Compare the first visit (column 2) with the return (column 5).}
\label{supp:fig:revisit-4}
\end{figure*}

\smallhead{Qualitative comparisons}
Finally, we extend the comparison in \cref{fig:qual_memory} to four additional scenes (\crefrange{supp:fig:revisit-1}{supp:fig:revisit-4}), where \solarmodel with Memory and five competing world models start from the exact same initial frame.

\section{More Details: Event Control}
\label{app:event-control}
\newcommand{\evimg}[2]{\includegraphics[width=#1]{fig/event_supp/#2.jpg}}
\newcommand{\evtile}[3]{\begin{minipage}[t]{#1}\centering\evimg{\linewidth}{#2}\\[-1pt]{\sffamily\footnotesize #3}\end{minipage}}

\subsection{Design diagnostic and onset mask}
\label{supp:ev-design}
An interactive event prompt specifies two separate requirements: what should change in the scene and when that change begins.
Before training, we probe \solarbaseline checkpoints under text-only prompts to decide where semantic control belongs and how to set timing.

\smallhead{Pre-training text-prompting diagnostic}
Specifically, on unmodified \solarbaseline weights we run 80 fixed-seed Stage~2 rollouts (10 scenes $\times$ 7 prompt schemes plus a no-event control; 12 event probes) and 16 Stage~0.5 rollouts (8 scenes), scored by a VLM judge and manual review.
In the 30-step bidirectional Stage~0.5 model, semantic content partially survives (3 of 8 scenes generate the requested doves, cat, or sparse snow), whereas in the distilled 4-step Stage~2 student it weakens sharply (2 small character actions of 12 probes, and 0.00 VLM snow probability across all 10 scenes under full-caption snow overrides).
Moreover, text-based temporal binding fails in both checkpoints: 0 of 8 bidirectional scenes and 0 of 12 student probes trigger at the requested chunk even under native timestamp formats.
Therefore, these diagnostics establish two architectural decisions: we train Event LoRA on the frozen Stage~1 causal parent before distillation, and replace text-based timing with a structural attention mask (\cref{eq:event_mask}) verified by pre-onset checksums.

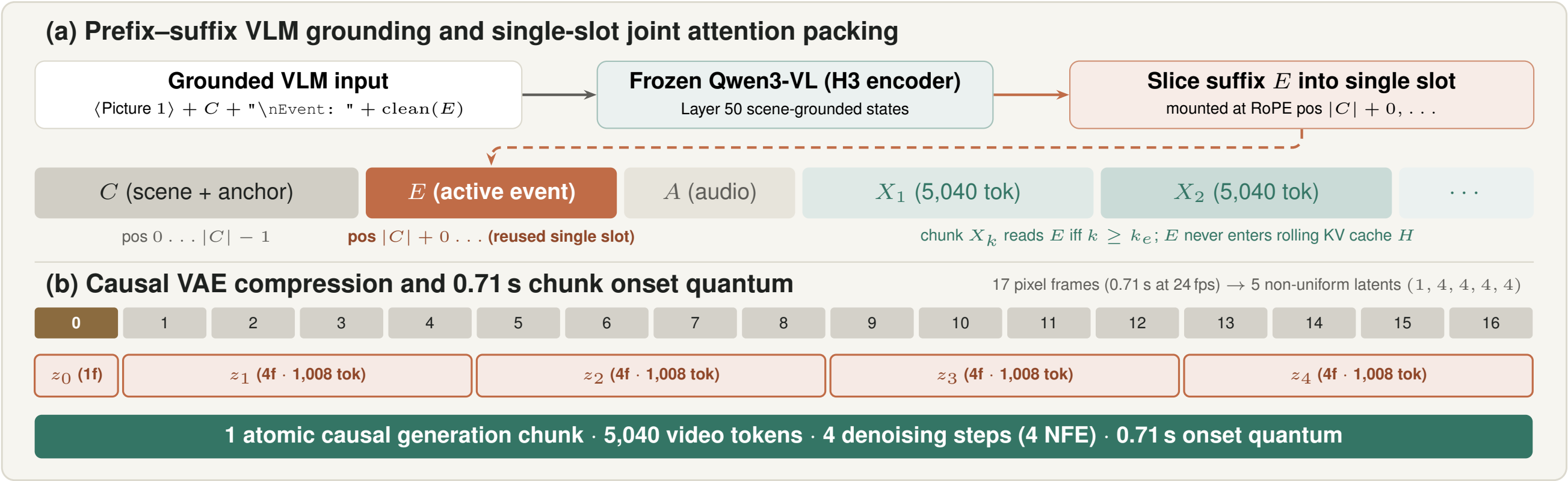
\begin{figure*}[!t]
\centering
\begin{tikzpicture}[x=1cm,y=1cm,font=\sffamily\scriptsize]
\fill[rtpanel,rounded corners=4pt] (0,0) rectangle (17.20,5.26);
\draw[rtborder,line width=0.55pt,rounded corners=4pt] (0,0) rectangle (17.20,5.26);

\node[anchor=west,font=\sffamily\footnotesize\bfseries,text=rtink] at (0.36,4.92) {(a) Prefix--suffix VLM grounding and single-slot joint attention packing};
\node[draw=rtborder,fill=white,rounded corners=3pt,minimum width=5.35cm,minimum height=.72cm,align=center] (inp) at (3.04,4.24) {\textbf{Grounded VLM input}\\{\tiny $\langle\text{Picture }1\rangle + C + \texttt{"\textbackslash nEvent:\ "} + \mathrm{clean}(E)$}};
\node[draw=rtdit!45,fill=rtdit!10,rounded corners=3pt,minimum width=4.35cm,minimum height=.72cm,align=center] (vlm) at (8.72,4.24) {\textbf{Frozen Qwen3-VL (H3 encoder)}\\{\tiny Layer 50 scene-grounded states}};
\node[draw=evclay!75,fill=evclay!13,rounded corners=3pt,minimum width=5.10cm,minimum height=.72cm,align=center] (slc) at (14.29,4.24) {\textbf{Slice suffix $E$ into single slot}\\{\tiny mounted at RoPE pos $|C|+0,\ldots$}};
\draw[-{Stealth[length=4pt]},thick,rtmuted] (inp.east) -- (vlm.west);
\draw[-{Stealth[length=4pt]},thick,evclay] (vlm.east) -- (slc.west);

\fill[evstone!85,rounded corners=2pt] (0.36,2.88) rectangle (3.92,3.44);
\fill[evclay,rounded corners=2pt] (4.00,2.88) rectangle (6.76,3.44);
\fill[rttrack,rounded corners=2pt] (6.84,2.88) rectangle (8.72,3.44);
\fill[rtdit!16,rounded corners=2pt] (8.80,2.88) rectangle (12.00,3.44);
\fill[rtdit!26,rounded corners=2pt] (12.08,2.88) rectangle (15.28,3.44);
\fill[rtdit!10,rounded corners=2pt] (15.36,2.88) rectangle (16.84,3.44);
\node[text=rtink] at (2.14,3.16) {$C$ (scene + anchor)};
\node[text=white,font=\sffamily\scriptsize\bfseries] at (5.38,3.16) {$E$ (active event)};
\node[text=rtmuted] at (7.78,3.16) {$A$ (audio)};
\node[text=rtdit] at (10.40,3.16) {$X_1$ (5,040 tok)};
\node[text=rtdit] at (13.68,3.16) {$X_2$ (5,040 tok)};
\node[text=rtdit] at (16.10,3.16) {$\cdots$};
\node[text=rtmuted,font=\sffamily\tiny] at (2.14,2.67) {pos $0 \ldots |C|-1$};
\node[text=evclayink,font=\sffamily\tiny\bfseries] at (5.38,2.67) {pos $|C|+0\ldots$ (reused single slot)};
\node[text=rtdit,font=\sffamily\tiny] at (12.82,2.67) {chunk $X_k$ reads $E$ iff $k \ge k_e$; $E$ never enters rolling KV cache $H$};
\draw[-{Stealth[length=4pt]},thick,evclay,densely dashed,rounded corners=3pt] (slc.south) -- (14.29,3.66) -- (5.38,3.66) -- (5.38,3.46);

\draw[rtborder,line width=0.45pt] (0.36,2.40) -- (16.84,2.40);

\node[anchor=west,font=\sffamily\footnotesize\bfseries,text=rtink] at (0.36,2.14) {(b) Causal VAE compression and 0.71\,s chunk onset quantum};
\node[anchor=east,font=\sffamily\tiny,text=rtmuted] at (16.84,2.14) {17 pixel frames (0.71\,s at 24\,fps) $\to$ 5 non-uniform latents $(1,4,4,4,4)$};

\foreach \i in {0,...,16} {
  \pgfmathsetmacro{\xstart}{0.36 + \i * 0.972}
  \pgfmathsetmacro{\xend}{\xstart + 0.916}
  \ifnum\i=0
    \fill[evgold,rounded corners=1.2pt] (\xstart,1.56) rectangle (\xend,1.90);
    \node[font=\sffamily\tiny\bfseries,text=white] at (\xstart+0.458,1.73) {\i};
  \else
    \fill[evstone!80,rounded corners=1.2pt] (\xstart,1.56) rectangle (\xend,1.90);
    \node[font=\sffamily\tiny,text=rtink] at (\xstart+0.458,1.73) {\i};
  \fi
}

\fill[evclay!14,draw=evclay,line width=0.6pt,rounded corners=1.8pt] (0.36,0.92) rectangle (1.276,1.38);
\node[font=\sffamily\tiny\bfseries,text=evclayink] at (0.818,1.15) {$z_0$ (1f)};
\fill[evclay!14,draw=evclay,line width=0.6pt,rounded corners=1.8pt] (1.332,0.92) rectangle (5.164,1.38);
\node[font=\sffamily\tiny\bfseries,text=evclayink] at (3.248,1.15) {$z_1$ (4f $\cdot$ 1,008 tok)};
\fill[evclay!14,draw=evclay,line width=0.6pt,rounded corners=1.8pt] (5.220,0.92) rectangle (9.052,1.38);
\node[font=\sffamily\tiny\bfseries,text=evclayink] at (7.136,1.15) {$z_2$ (4f $\cdot$ 1,008 tok)};
\fill[evclay!14,draw=evclay,line width=0.6pt,rounded corners=1.8pt] (9.108,0.92) rectangle (12.940,1.38);
\node[font=\sffamily\tiny\bfseries,text=evclayink] at (11.024,1.15) {$z_3$ (4f $\cdot$ 1,008 tok)};
\fill[evclay!14,draw=evclay,line width=0.6pt,rounded corners=1.8pt] (12.996,0.92) rectangle (16.828,1.38);
\node[font=\sffamily\tiny\bfseries,text=evclayink] at (14.912,1.15) {$z_4$ (4f $\cdot$ 1,008 tok)};

\fill[rtdit,rounded corners=2.2pt] (0.36,0.24) rectangle (16.828,0.72);
\node[font=\sffamily\scriptsize\bfseries,text=white] at (8.594,0.48) {1 atomic causal generation chunk $\cdot$ 5,040 video tokens $\cdot$ 4 denoising steps (4 NFE) $\cdot$ 0.71\,s onset quantum};
\end{tikzpicture}
\vspace{-3pt}
\caption{\textbf{Event token encoding and chunk onset granularity.}
(a) Event text is grounded with the initial frame and scene caption $C$ in MiniMax-H3's frozen Qwen3-VL encoder, sliced as suffix $E$, and mounted at RoPE offset $|C|+0\dots$ into one reused slot.
(b) The 3D causal VAE maps each 17-frame block to 5 temporal latents generated atomically in 4 steps, setting a 0.71\,s onset quantum at 24\,fps.}
\label{supp:fig:ev-arch}
\end{figure*}

\smallhead{Token encoding and sequence layout}
MiniMax-H3~\citep{minimax2026h3} processes text, audio, and video in one joint self-attention sequence without a separate cross-attention branch.
To ground pronouns and objects in the scene, we feed $\langle\text{Picture }1\rangle + C + \mbox{\texttt{"\textbackslash nEvent:\ "}} + \mathrm{clean}(E)$ into MiniMax-H3's frozen internal Qwen3-VL encoder (Layer~50) rather than encoding event text alone (\cref{supp:fig:ev-arch}a).
We then slice only the suffix tokens as $E$ and place them into a single active slot starting at RoPE position $|C|+0$.
Because each sequential event $E_m$ lands in the exact same $|C|+0\dots$ slot, multi-event rollouts match the exact positional layout used during single-event training.

\smallhead{Temporal granularity and exact invariance before onset}
The 3D causal VAE compresses each 17-frame block into 5 temporal latents with \texttt{rope\_frames\_per\_latent} $= (1, 4, 4, 4, 4)$.
Each latent spans 1,008 spatial tokens, yielding 5,040 video tokens per chunk (\cref{supp:fig:ev-arch}b).
Because the causal DiT generates all 5 latents atomically in four steps, event onset aligns with 17-frame chunk boundaries (0.71\,s at 24\,fps) without modifying the sampler.
Following \cref{fig:plugin_lora,fig:multievent} in the main paper, this section indexes chunks starting from 1 (as opposed to the 0-based bank indices in \cref{app:scene-memory}).
In attention, visibility follows $\mathcal{V}(E)=C\cup E$ and $E\cap\mathcal{V}(C)=\emptyset$, while $\mathcal{V}(X_k)=\mathcal{V}_0(X_k)$ for $k<k_e$ and $\mathcal{V}_0(X_k)\cup E$ for $k\ge k_e$ (\cref{eq:event_mask}).
Therefore, each chunk $k < k_e$ runs the exact same floating-point graph as an $E=\emptyset$ control, and latent checksums match identically through chunk $k_e - 1$.
As a result, users can type events live or branch at any chunk edge with no prior schedule.

\subsection{Event corpus curation and adapter training}
\label{supp:ev-data}
Natural videos rarely pair steady 6-DoF camera motion with one cleanly localized scene change.
Moreover, naive synthetic clips often end right after an action finishes, teaching the student to stall camera motion after events.

\begin{figure}[!t]
\centering
\begin{tikzpicture}[x=1cm,y=1cm,font=\sffamily\scriptsize]
\fill[rtpanel,rounded corners=3.5pt] (0,-0.12) rectangle (8.16,3.92);
\draw[rtborder,line width=0.5pt,rounded corners=3.5pt] (0,-0.12) rectangle (8.16,3.92);

\node[anchor=west,font=\sffamily\scriptsize\bfseries,text=rtink] at (0.22,3.62) {(a) Curated event corpus (38,169 clips) \& 79,517-clip mixture};
\fill[rtdit,rounded corners=1.2pt] (0.22,3.04) rectangle (3.08,3.38);
\fill[rtprev,rounded corners=1.2pt] (3.11,3.04) rectangle (4.90,3.38);
\fill[evclay,rounded corners=1.2pt] (4.93,3.04) rectangle (6.58,3.38);
\fill[rtwait,rounded corners=1.2pt] (6.61,3.04) rectangle (7.94,3.38);
\node[text=white,font=\sffamily\tiny\bfseries] at (1.65,3.21) {Phys./hand 37.3\%};
\node[text=white,font=\sffamily\tiny\bfseries] at (4.00,3.21) {Env.\ 23.4\%};
\node[text=white,font=\sffamily\tiny\bfseries] at (5.75,3.21) {Obj.\ 21.6\%};
\node[text=white,font=\sffamily\tiny\bfseries] at (7.27,3.21) {Imag.\ 17.7\%};

\fill[rtdit!18,draw=rtdit!55,line width=0.45pt,rounded corners=1.2pt] (0.22,2.50) rectangle (3.90,2.82);
\fill[rttrack,draw=rtborder,line width=0.45pt,rounded corners=1.2pt] (3.95,2.50) rectangle (7.94,2.82);
\node[text=rtdit,font=\sffamily\tiny\bfseries] at (2.06,2.66) {38,169 events (48.0\%)};
\node[text=rtink,font=\sffamily\tiny\bfseries] at (5.94,2.66) {41,348 controls $E=\emptyset$ (52.0\%)};
\node[anchor=west,font=\sffamily\tiny,text=rtmuted] at (0.22,2.27) {25,726 base events + 12,443 added hand/imag.\ = 38,169 event clips};

\draw[rtborder,line width=0.4pt] (0.22,2.06) -- (7.94,2.06);

\node[anchor=west,font=\sffamily\scriptsize\bfseries,text=rtink] at (0.22,1.80) {(b) Shard packing: 158 frames $\to$ 9 chunks, single onset $k_e$};
\fill[rttrack,rounded corners=1.2pt] (0.22,1.24) rectangle (2.78,1.56);
\fill[evclay!18,draw=evclay!75,line width=0.5pt,rounded corners=1.2pt] (2.80,1.24) rectangle (5.36,1.56);
\fill[evgold!15,draw=evgold!65,densely dashed,line width=0.5pt,rounded corners=1.2pt] (5.39,1.24) rectangle (7.94,1.56);
\node[font=\sffamily\tiny,text=rtmuted] at (1.50,1.40) {pre-onset (f.\,1--51)};
\node[font=\sffamily\tiny\bfseries,text=evclayink] at (4.08,1.40) {change (f.\,52--102)};
\node[font=\sffamily\tiny,text=evgolddeep] at (6.66,1.40) {nav.\ recovery ($\ge$46f)};

\foreach \k in {1,...,9} {
  \pgfmathsetmacro{\xstart}{0.22 + (\k - 1) * 0.862}
  \pgfmathsetmacro{\xend}{\xstart + 0.820}
  \ifnum\k<4
    \fill[evstone!82,rounded corners=1.5pt] (\xstart,0.52) rectangle (\xend,0.96);
    \node[font=\sffamily\tiny\bfseries,text=rtink] at (\xstart+0.410,0.74) {$C$};
    \node[font=\sffamily\tiny,text=rtmuted] at (\xstart+0.410,0.34) {\k};
  \else
    \fill[evclay,rounded corners=1.5pt] (\xstart,0.52) rectangle (\xend,0.96);
    \node[font=\sffamily\tiny\bfseries,text=white] at (\xstart+0.410,0.74) {$C\!+\!E$};
    \node[font=\sffamily\tiny,text=rtmuted] at (\xstart+0.410,0.34) {\k};
  \fi
}
\draw[densely dashed,thick,evclayink] (2.785,0.22) -- (2.785,1.62);
\node[anchor=west,font=\sffamily\tiny\bfseries,text=evclayink] at (2.86,0.14) {single integer passed to mask: onset chunk $k_e = 4$};
\end{tikzpicture}
\vspace{-3pt}
\caption{\textbf{Event corpus composition and shard packing.}
(a) Distribution of the 38,169 event clips across four families and reconciliation with the 79,517-clip Event LoRA mixture.
(b) Each 158-frame clip packs into 9 17-frame chunks supervised by one onset index $k_e$, with $\ge 46$ frames of resumed camera traversal.}
\label{supp:fig:ev-data}
\end{figure}
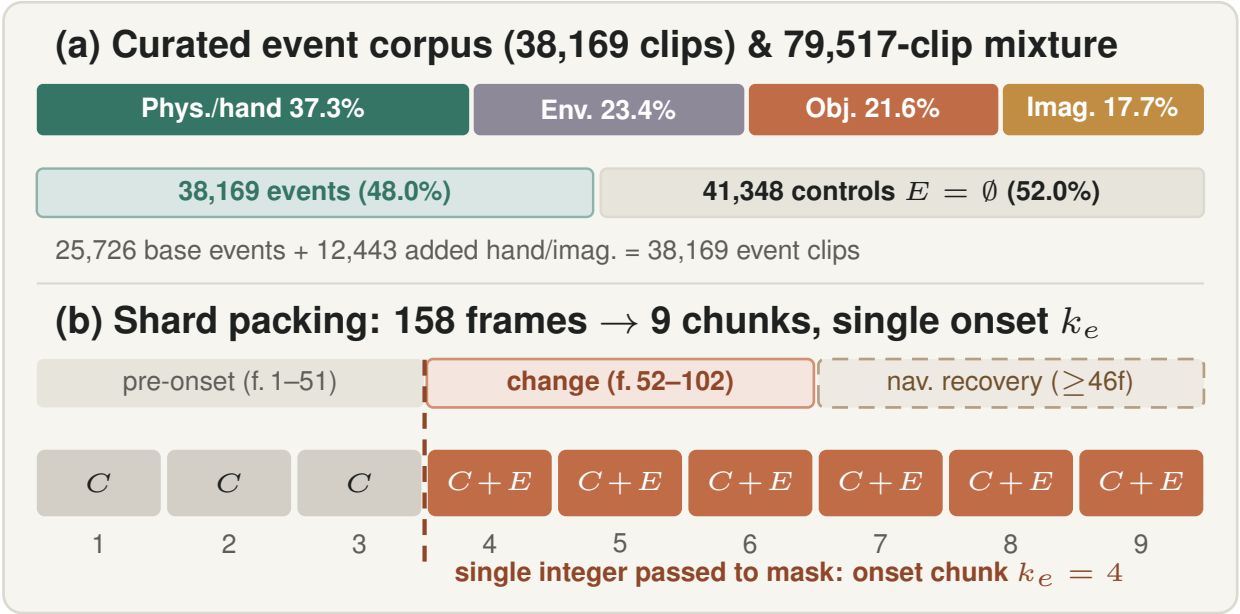

\smallhead{Corpus composition and mixture reconciliation}
The 67,074-clip base set (\cref{sec:exp_setup,app:data-engine}) includes 26,432 clips from the synthesized and real-anchor event subsets (\cref{supp:tab:data-engine}); assigning the 706 real-anchor counterfactual no-event controls to $E=\emptyset$ leaves 25,726 active event clips and 41,348 event-free controls ($E=\emptyset$).
These 25,726 clips use two text views across stages: base Stage~0.5/1 keeps event text inside the caption to retain native semantics (\cref{app:data-engine}), whereas Event LoRA on frozen Stage~1 switches to orthogonally recaptioned $C$ (spoiler-free) plus sliced suffix $E$ at onset chunk $k_e$.
Adding 12,444 (12.4k) hand and imaginative event clips (and excluding one late-onset sample) yields a 79,517-clip Event LoRA mixture containing 38,169 event clips (48.0\%) and 41,348 event-free controls (52.0\%).
Specifically, all curated event clips span 158 frames (6.6\,s at 24\,fps, $768\times 1344$) with aligned 6-DoF cameras and audio.
As illustrated in \cref{supp:fig:ev-data}a, these clips cover four families: 14,248 physical and hand interactions (37.3\%), 8,924 environment changes (23.4\%), 8,244 object edits (21.6\%), and 6,753 imaginative events (17.7\%).
Keeping 52\% event-free controls is necessary for stable exploration.
Without these controls, a rank-384 adapter learns to hallucinate unsolicited changes when no prompt is given, whereas balanced training keeps it silent when no event is active ($E=\emptyset$).

\smallhead{Six-stage curation pipeline}
We construct this event corpus through six automated filters.
First, a two-call LLM pipeline authors structured \texttt{scene}, \texttt{before}, \texttt{action}, and \texttt{after} slots from real anchor frames and counterfactual triads.
A regex gate then strips timestamps, frame numbers, camera verbs, and body leaks, because timing belongs to the mask and camera motion belongs to PRoPE~\citep{li2025cameras}.
Second, joint audio-visual I2VA synthesis generates 158-frame clips with diegetic sound while enforcing at least 46 frames ($\sim$1.9\,s) of resumed camera motion after completion, which prevents camera stalling.
Third, a blind 28-frame VLM pass inspects each video without authored prompts to verify one coherent change, discarding roughly one in eight clips for cuts, multiple events, or identity breaks.
Fourth, a dense frame pass brackets transition starts into two tiers: crisp events receive an exact \texttt{onset\_interval}, while gradual weather or lighting shifts use a \texttt{coarse\_window} widened by $\pm 1$ chunk in training and excluded from exact onset checks.
Fifth, the ViPE 6-DoF SLAM pipeline (\cref{app:data-engine}) estimates full camera poses and filters clips by field of view, reprojection error, and camera motion.
Finally, orthogonal recaptioning writes $C$ strictly from early frames to remove upcoming spoilers and isolates the change in $E$.
Each 158-frame clip packs into 9 whole 17-frame chunks indexed by one onset integer $k_e$ (\cref{supp:fig:ev-data}b), ignoring the five trailing frames because completed visual effects persist in pixels.

\begin{table}[htbp]
\caption{\textbf{Event LoRA training and plug-in transfer setup.} The adapter trains once on the frozen Stage~1 causal parent and transfers unchanged to the four-step Stage~2 student.}
\label{supp:tab:ev-train}
\centering\memoryTableStyle
\begin{NiceTabular}{@{}>{\raggedright\arraybackslash}p{.26\columnwidth}>{\raggedright\arraybackslash}p{\dimexpr.74\columnwidth-2\tabcolsep\relax}@{}}
\CodeBefore \columncolor{scoreblue}{2}
\Body
\toprule[.8pt]
\textbf{Setting} & \textbf{Event adapter recipe}\\\midrule[.5pt]
Frozen origin & Backbone + Stage~1 causal LoRA ($W_0 + \Delta_1$).\\
Trainable adapter & Separate LoRA ($\Delta_{\mathrm{event}}$, rank $r=384$) across DiT blocks.\\
Training schedule & 2,000 teacher-forced steps (EMA) under \cref{eq:tf}.\\
Data mixture & 79,517 clips: 38,169 event clips (48.0\%) and 41,348 event-free controls ($E=\emptyset$, 52.0\%).\\
Inference transfer & Composed as $W_0 + \Delta_2 + \Delta_{\mathrm{event}}$ (with $\Delta_2 = \Delta_1 + \delta_{\mathrm{DMD}}$), without double-counting $\Delta_1$ or rerunning Stage~2.\\\bottomrule[.8pt]
\end{NiceTabular}
\end{table}

\smallhead{Plug-in LoRA training in shared tangent space}
\Cref{supp:tab:ev-train} summarizes the training configuration for $\Delta_{\mathrm{event}}$.
Specifically, both the distilled Stage~2 student ($\Delta_2 = \Delta_1 + \delta_{\mathrm{DMD}}$) and the Event LoRA branch from the same frozen Stage~1 checkpoint $W_0 + \Delta_1$.
Therefore, adding $\Delta_{\mathrm{event}}$ to $W_0 + \Delta_2$ yields four-step stability and onset-controlled events without redistillation, as with Memory (\cref{app:scene-memory}).

\subsection{Multi-event streaming, qualitative analyses, and limitations}
\label{supp:ev-results}

\begin{table*}[!t]
\caption{\textbf{Controlled 8-case comparison of multi-event token schedules.} Each three-event case uses the same initial frame, camera path, and random seed across three schedules. Switch (ours) is best or tied in 6 of 8 cases, while Cumulative is best in 0 of 8 due to action replay and competing edits. After-state aids two independent cases but pins objects that a later event must transform.}
\label{supp:tab:ev-pilot}
\centering\memoryTableStyle
\begin{NiceTabular}{@{}>{\raggedright\arraybackslash}p{.24\textwidth}>{\raggedright\arraybackslash}p{.24\textwidth}>{\raggedright\arraybackslash}p{.25\textwidth}>{\raggedright\arraybackslash}p{\dimexpr.27\textwidth-6\tabcolsep\relax}@{}}
\CodeBefore \columncolor{scoreblue}{2}
\Body
\toprule[.8pt]
\textbf{Three-event test case} & \textbf{Switch (ours): 1 active slot} & \textbf{Cumulative: keep all started} & \textbf{After-state: keep result text}\\\midrule[.5pt]
Paint fountain $\to$ lift off canvas $\to$ add aurora & All three steps complete cleanly & First stroke replays 10+ chunks; later two never fire & Scene breaks down at the third event\\
Wooden basin $\to$ colored skateboard & Clean object transformation & Two instructions compete on one object & Retained basin state pins the object\\
Rain starts $\to$ stops $\to$ starts again & Comparable across all three & Comparable across all three & Comparable across all three\\
White gloves $\to$ red tailcoat & Gloves appear; coat weak & Both appear only at the very end & Both appear and persist\\
Wooden boat crystallizes in stages & Strongest progressive crystallization & Noticeably weaker & Delayed toward the end\\
Three successive global style shifts & Partial transition & Almost no visible change & Almost no visible change\\
Pick up watering can $\to$ water plants & Lifts can; watering incomplete & Never waters; stray plants spawn & Watering can flickers out\\
Split a log $\to$ frost it over & Clean split; light frost & Severe geometry distortion & Clean split and full frost\\\bottomrule[.8pt]
\end{NiceTabular}
\end{table*}

\smallhead{Multi-event schedule comparison}
Each training clip contains at most one event.
At inference, our Switch schedule (\cref{eq:multi_event}) unloads $E_m$ and mounts $E_{m+1}$ at positions $|C|+0\dots$ at chunk $k_{m+1}$, keeping chunk cost constant and aligned with single-event training.
To test whether unloading finished text erases prior changes, \cref{supp:tab:ev-pilot} reports the full 8-case comparison from \cref{sec:exp_qual}.
Specifically, we compare Switch with two baselines: Cumulative keeps all started event tokens visible, whereas After-state retains a short text summary of each finished result.
As shown in \cref{supp:tab:ev-pilot}, Switch wins or ties in 6 of 8 cases, while Cumulative wins in 0 of 8 because completed action verbs repeat as standing orders or clash on one object.
In contrast, After-state helps in two independent cases (gloves with tailcoat, and split log with frost) yet pins objects that a later prompt must transform.
Such results confirm that under Switch, finished changes persist through the 5-chunk rolling video KV cache $H$ without stale tokens.

\begin{figure*}[p]
\centering
{\sffamily\footnotesize\bfseries (a) Same Event LoRA plugged into two parents (held-out validation case 096, onset at 2.3\,s, frame at 4.50\,s)}\par\vspace{2pt}
\evtile{.325\textwidth}{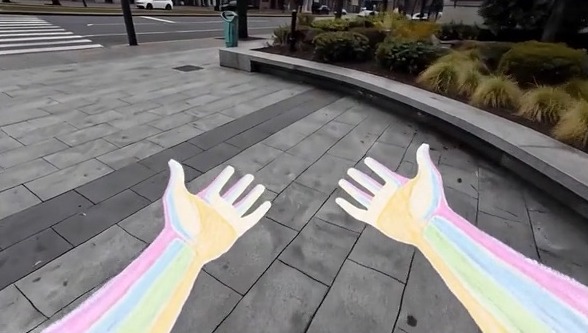}{Reference validation clip}\hfill
\evtile{.325\textwidth}{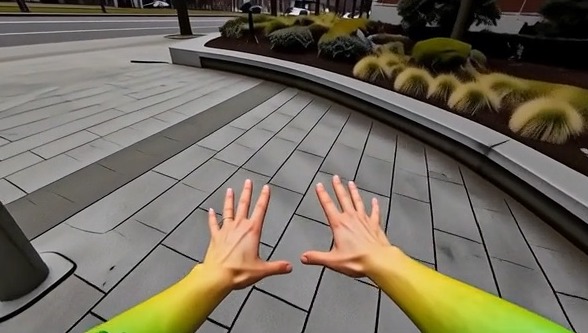}{Stage~1 parent (30 steps) + Event LoRA}\hfill
\evtile{.325\textwidth}{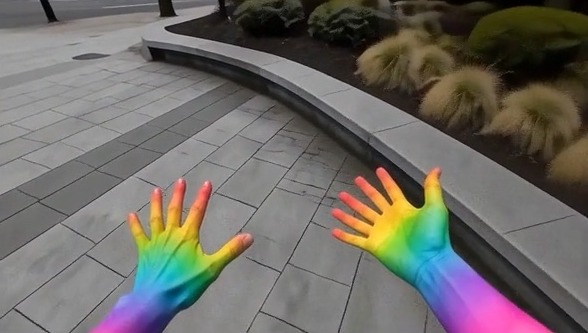}{Stage~2 student (4 steps) + same Event LoRA}\par\medskip
{\sffamily\footnotesize\bfseries (b) Counterfactual branching from identical causal history (rail yard, fork at 12.0\,s)}\par\vspace{2pt}
\evtile{.325\textwidth}{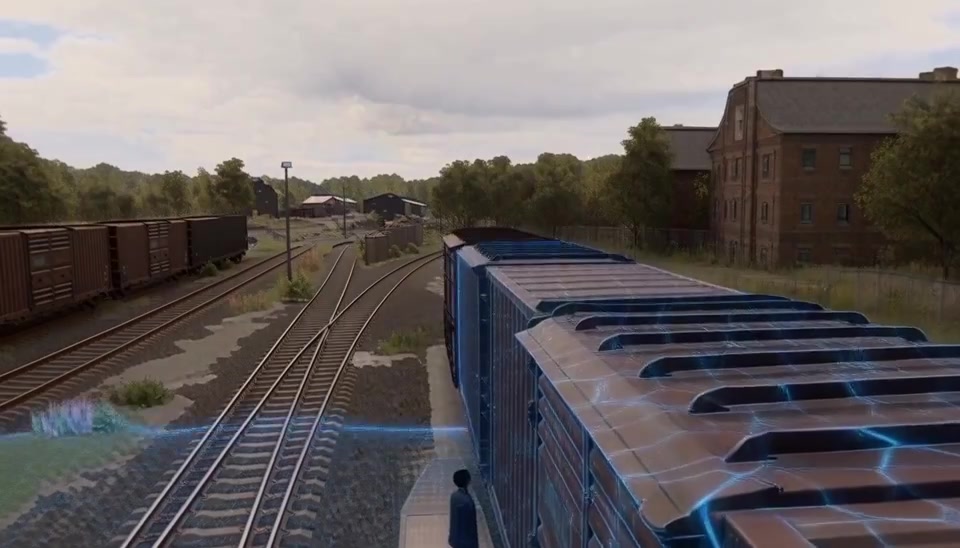}{Shared 3-event prefix (at 12.0\,s fork)}\hfill
\evtile{.325\textwidth}{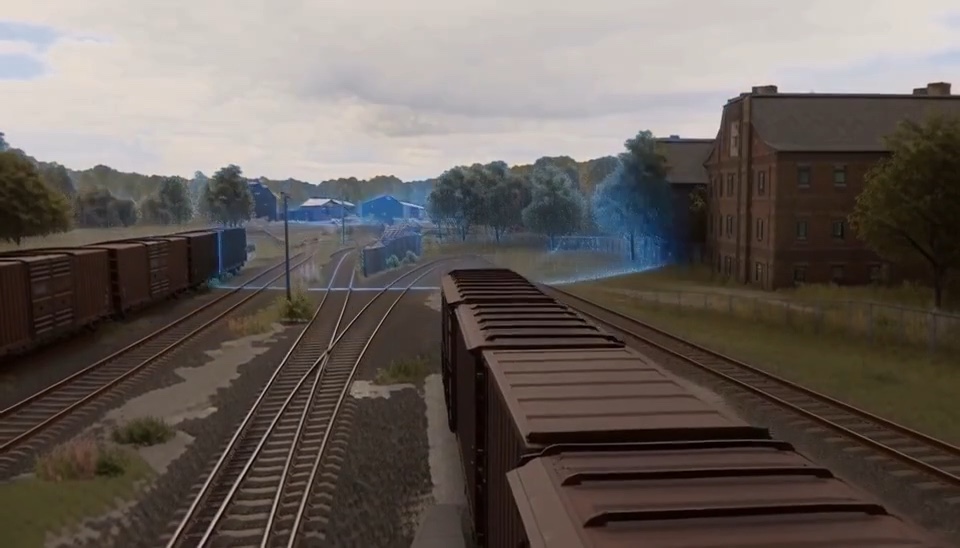}{Branch A: ``Lightning arcs'' (+2.5\,s)}\hfill
\evtile{.325\textwidth}{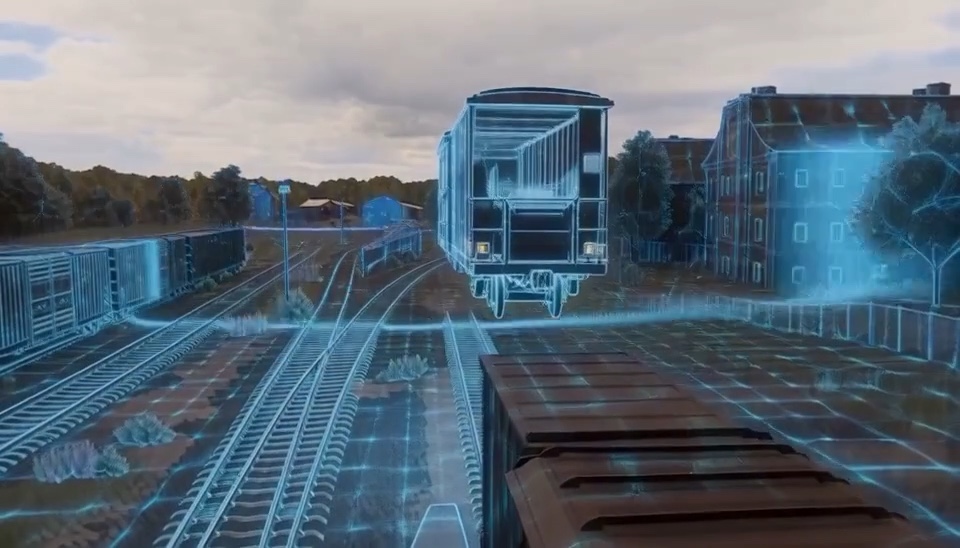}{Branch B: ``Hovering freight car'' (+2.5\,s)}
\caption{\textbf{Zero-shot plug-in transfer and counterfactual event branching.}
(a) On validation case 096 (``rainbow fingertips''), the Event LoRA from the 30-step Stage~1 parent transfers unchanged to the 4-step Stage~2 student without redistillation.
(b) Because event tokens remain masked before onset and never enter the KV cache, distinct fourth prompts typed at 12.0\,s diverge cleanly from an identical prefix.}
\label{supp:fig:ev-transfer-fork}
\end{figure*}

\begin{figure*}[p]
\centering
{\sffamily\footnotesize\bfseries (a) Five sequential events in a 25\,s streaming Stage~2 rollout (Bronze Lotus, 4 steps/chunk, Switch schedule)}\par\vspace{2pt}
\evtile{.194\textwidth}{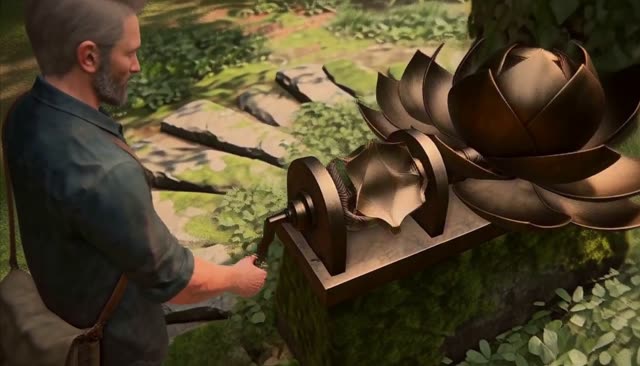}{1.\ Lotus unfurls\\1.6\,s}\hfill
\evtile{.194\textwidth}{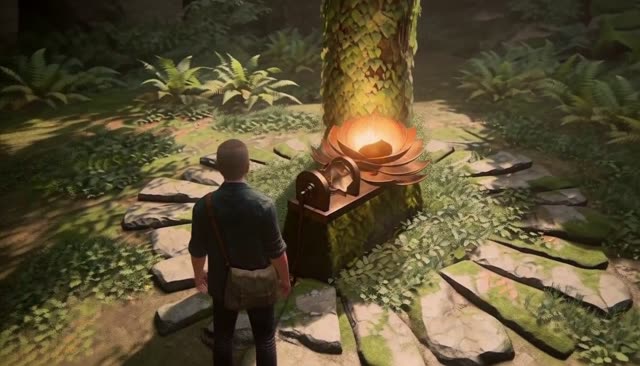}{2.\ Golden light\\6.7\,s}\hfill
\evtile{.194\textwidth}{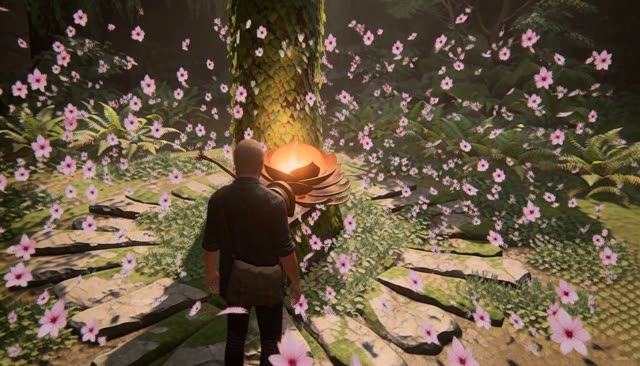}{3.\ Pink blossoms\\11.5\,s}\hfill
\evtile{.194\textwidth}{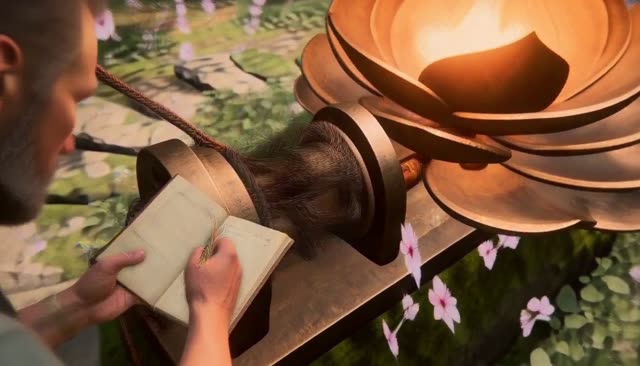}{4.\ Sketch the lotus\\16.5\,s}\hfill
\evtile{.194\textwidth}{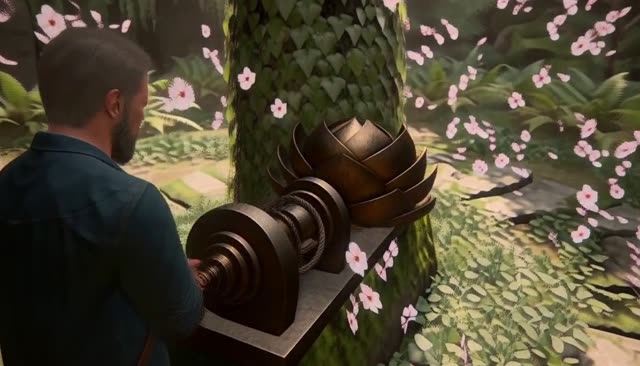}{5.\ Lotus folds closed\\21.4\,s}\par\medskip
{\sffamily\footnotesize\bfseries (b) Out-of-distribution fine hand manipulation (unseen dataset, estimated ViPE camera, onset 2.8\,s, frame at 4.50\,s)}\par\vspace{2pt}
\evtile{.325\textwidth}{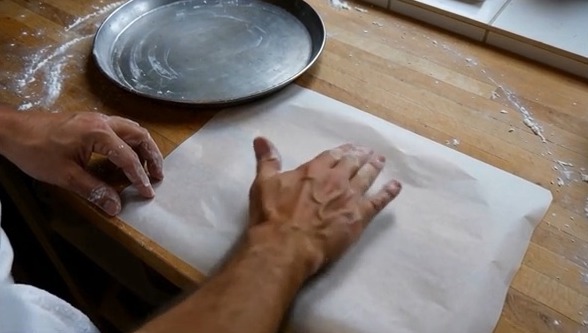}{Source clip (unseen dataset)}\hfill
\evtile{.325\textwidth}{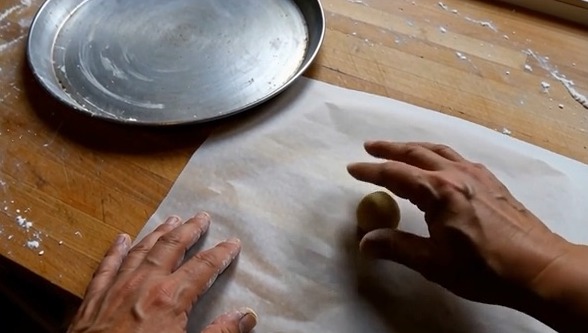}{Bidirectional model (30 steps)}\hfill
\evtile{.325\textwidth}{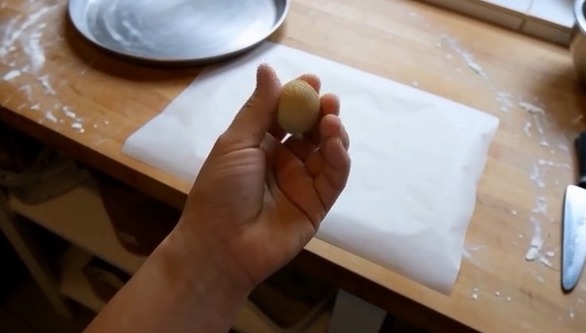}{Stage~2 student (4 steps) + Event LoRA}
\caption{\textbf{Long-horizon multi-event streaming and out-of-distribution hand manipulation.}
(a) Five sequential events over 25\,s under the Switch schedule: earlier petals and illumination persist after unloading while new actions appear on cue.
(b) On an unseen hand clip (``roll marzipan into a ball''), both models follow the estimated camera and instruction, though the 4-step student lifts the marzipan off the parchment instead of rolling it along the work surface, illustrating a fine contact boundary.}
\label{supp:fig:ev-lotus-ood}
\end{figure*}

\smallhead{Qualitative analyses}
Complementing \cref{fig:multievent,fig:qual_event} in the main paper, \cref{supp:fig:ev-transfer-fork}a examines zero-shot Stage~1 to Stage~2 transfer on validation case 096.
Under the same first frame, camera path, and onset chunk, the 4-step student reproduces the rainbow fingertips learned on the 30-step parent.
Additionally, \cref{supp:fig:ev-transfer-fork}b illustrates counterfactual branching after three shared events in a rail yard.
Typing two distinct fourth prompts at 12.0\,s produces separate futures from an identical causal prefix.
Finally, \cref{supp:fig:ev-lotus-ood}a displays five sequential events over a 25\,s streaming rollout, confirming that changes remain stable in the rolling KV cache far beyond the single-event clips seen during training.

\smallhead{Limitations}
This event interface still has five practical boundaries.
First, our single active slot serializes overlapping prompts at 0.71\,s chunk edges, whereas simultaneous edits on one object require compositional multi-event supervision.
Second, widening \texttt{coarse\_window} by $\pm 1$ chunk yields plausible end states for weather or lighting shifts without continuous intensity control.
Third, chunk-level masking limits response latency to one 17-frame chunk (0.71\,s), since finer timing inside a chunk would require per-latent routing.
Fourth, newly spawned objects can take about 0.5\,s to settle, and worst-case bidirectional lag reaches roughly one chunk (0.7\,s).
Moreover, on unseen fine hand manipulation, the 4-step student can break physical surface contact even while following semantic intent (\cref{supp:fig:ev-lotus-ood}b).
Finally, current evaluation combines our pre-training diagnostic, exact checksum checks, matched 4-step comparisons, the 8-case schedule study, and audited rollouts, as standardized multi-system benchmarks for interactive event control are not yet established across competing world models.

\section{More Details: Real-Time Inference}
\label{app:realtime-inference}
\newcommand{\rtimg}[2]{\includegraphics[width=#1]{fig/realtime_supp/#2.jpg}}

This section details the staged inference optimizations summarized in \cref{sec:Realtime,sec:runtime_results}.
Because four-step \solarmodel and \solarbaseline share the same 50-layer MiniMax-H3 DiT backbone~\citep{minimax2026h3}, 5-latent (17-frame) chunk layout, and four-step causal schedule, both execute the same inference graph with matching latency and throughput.

\subsection{Staged DiT inference acceleration}
\label{supp:rt-dit}
\begin{figure}[htbp]
\centering
\begin{tikzpicture}[x=1cm,y=1cm,font=\sffamily\scriptsize]
\fill[rtpanel,rounded corners=3.5pt] (0,-0.10) rectangle (8.15,3.52);
\draw[rtborder,line width=0.5pt,rounded corners=3.5pt] (0,-0.10) rectangle (8.15,3.52);

\node[anchor=west,font=\sffamily\footnotesize\bfseries,text=rtink] at (0.24,3.22) {DiT speedup: 7.09 $\to$ 31.49\,FPS};
\node[anchor=east,font=\sffamily\scriptsize\bfseries,text=rtdit,fill=rtdit!11,draw=rtdit!40,rounded corners=2pt,inner xsep=4pt,inner ysep=1.5pt] at (7.91,3.22) {4.44$\times$ throughput};
\draw[rtborder,line width=0.4pt] (0.24,2.94) -- (7.91,2.94);

\def\xzero{2.36}
\def\sfps{0.118} %

\foreach \f in {0,10,20,30} {
  \pgfmathsetmacro{\gx}{\xzero + \f * \sfps}
  \draw[rtborder,line width=0.4pt] (\gx,0.52) -- (\gx,2.78);
  \node[anchor=north,font=\sffamily\tiny,text=rtmuted] at (\gx,0.48) {\f};
}
\draw[rtmuted!65,line width=0.55pt] (\xzero,0.52) -- (\xzero,2.78);
\draw[rtborder,line width=0.5pt] (\xzero,0.52) -- (\xzero + 34.5*\sfps,0.52);
\node[anchor=north,font=\sffamily\tiny,text=rtmuted] at (\xzero + 17.2*\sfps,0.26) {Equivalent DiT throughput (FPS)};

\node[anchor=east,font=\sffamily\scriptsize,text=rtmuted] at (\xzero-0.10,2.58) {Native baseline};
\fill[rttrack,rounded corners=1.2pt] (\xzero,2.46) rectangle (\xzero + 34.5*\sfps,2.70);
\fill[evgoldpale,rounded corners=1.2pt] (\xzero,2.46) rectangle (\xzero + 7.09*\sfps,2.70);
\node[anchor=east,font=\sffamily\tiny,text=rtmuted] at (7.91,2.58) {\textbf{7.09} \,(2,396\,ms)};

\node[anchor=east,font=\sffamily\scriptsize,text=rtink] at (\xzero-0.10,2.13) {+ Full Compile};
\fill[rttrack,rounded corners=1.2pt] (\xzero,2.01) rectangle (\xzero + 34.5*\sfps,2.25);
\fill[evgoldlt,rounded corners=1.2pt] (\xzero,2.01) rectangle (\xzero + 16.40*\sfps,2.25);
\node[anchor=east,font=\sffamily\tiny,text=rtink] at (7.91,2.13) {\textbf{16.40} \,(1,037\,ms)};

\node[anchor=east,font=\sffamily\scriptsize,text=rtink] at (\xzero-0.10,1.68) {+ Attn.\ Backend};
\fill[rttrack,rounded corners=1.2pt] (\xzero,1.56) rectangle (\xzero + 34.5*\sfps,1.80);
\fill[evgoldmid,rounded corners=1.2pt] (\xzero,1.56) rectangle (\xzero + 22.16*\sfps,1.80);
\node[anchor=east,font=\sffamily\tiny,text=rtink] at (7.91,1.68) {\textbf{22.16} \,(767\,ms)};

\node[anchor=east,font=\sffamily\scriptsize,text=rtink] at (\xzero-0.10,1.23) {+ Hist.\ K/V Reuse};
\fill[rttrack,rounded corners=1.2pt] (\xzero,1.11) rectangle (\xzero + 34.5*\sfps,1.35);
\fill[evgold,rounded corners=1.2pt] (\xzero,1.11) rectangle (\xzero + 23.19*\sfps,1.35);
\node[anchor=east,font=\sffamily\tiny,text=rtink] at (7.91,1.23) {\textbf{23.19} \,(733\,ms)};

\node[anchor=east,font=\sffamily\scriptsize\bfseries,text=rtdit] at (\xzero-0.10,0.78) {+ CUDA Graphs};
\fill[rttrack,rounded corners=1.2pt] (\xzero,0.66) rectangle (\xzero + 34.5*\sfps,0.90);
\fill[rtdit,rounded corners=1.2pt] (\xzero,0.66) rectangle (\xzero + 31.49*\sfps,0.90);
\node[anchor=east,font=\sffamily\tiny\bfseries,text=rtdit] at (7.91,0.78) {31.49 \,(540\,ms)};
\end{tikzpicture}
\vspace{-4pt}
\caption{\textbf{Staged DiT speedup.} Chunk time (4 denoising passes + 1 KV refresh) drops from 2,396.49\,ms to 539.91\,ms while preserving model weights, steps, and context scope.}
\label{supp:fig:rt-dit-stages}
\end{figure}
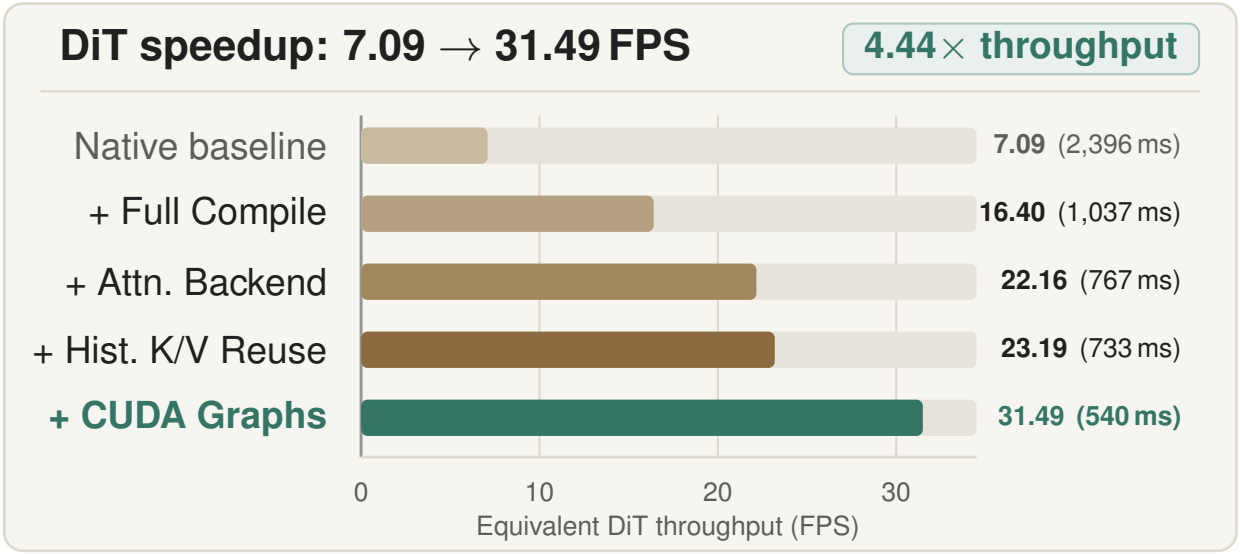

Each steady-state chunk generates 5 video latents (17 retained frames) through four denoising passes and one KV-cache refresh pass.
Because KV refresh builds clean context for later chunks, we include its runtime in $T_{\mathrm{DiT}}$ and define equivalent DiT throughput in frames per second as:
\begin{equation}
  \mathrm{FPS}_{\mathrm{DiT}} = \frac{17}{T_{\mathrm{DiT}} / 1000},
  \label{eq:dit_fps}
\end{equation}
where $T_{\mathrm{DiT}}$ denotes full chunk latency in milliseconds.
This metric enables direct comparison across optimization stages on a fixed frame budget.
To isolate each gain before interactive serving, we first fix resolution and prompt length.
As shown in \cref{supp:fig:rt-dit-stages} and \cref{supp:tab:rt-dit}, four stages raise DiT throughput from 7.09 to 31.49\,FPS ($4.44\times$).

\begin{table*}[!t]
\caption{\textbf{Stage-by-stage DiT acceleration on steady-state chunks with fixed shapes.} Each chunk produces 5 latents (17 retained frames) via four denoising passes and one KV-cache refresh, preserving weights, step count, and context scope.}
\label{supp:tab:rt-dit}
\centering\memoryTableStyle
\begin{NiceTabular}{@{}>{\raggedright\arraybackslash}p{.24\textwidth}>{\raggedleft\arraybackslash}p{.11\textwidth}>{\raggedleft\arraybackslash}p{.09\textwidth}>{\raggedleft\arraybackslash}p{.08\textwidth}>{\raggedright\arraybackslash}p{\dimexpr.48\textwidth-8\tabcolsep\relax}@{}}
\CodeBefore \rowcolor{scoreblue}{6}
\Body
\toprule[.8pt]
\textbf{Optimization stage} & \textbf{Time / chunk} & \textbf{DiT FPS} & \textbf{Speedup} & \textbf{Main change}\\\midrule[.5pt]
Native baseline & 2,396.49\,ms & 7.09 & $1.00\times$ & Original eager execution path\\
+ Full-model Compile & 1,036.61\,ms & 16.40 & $2.31\times$ & Compile all 50 layers with \texttt{torch.compile} (\texttt{fullgraph=True})\\
+ Attention Backend & 767.00\,ms & 22.16 & $3.12\times$ & PyTorch SDPA (cuDNN) for video queries; FlashAttention for others\\
+ History K/V Packing Reuse & 733.11\,ms & 23.19 & $3.27\times$ & Preassemble per-layer historical K/V once during KV refresh\\
\textbf{+ DiT \& KV Refresh Graphs} & \textbf{539.91\,ms} & \textbf{31.49} & \textbf{$4.44\times$} & \textbf{Replay captured denoising and KV-refresh CUDA Graphs}\\\bottomrule[.8pt]
\end{NiceTabular}
\vspace{-6pt}
\end{table*}

\smallhead{Stage 1: Full-model compilation}
Beyond large matrix multiplications, normalization, activations, and tensor reshapes span all 50 transformer layers and repeat five times per chunk.
Under eager execution, each operator incurs Python dispatch overhead and writes intermediate tensors to memory.
To reduce this overhead, we compile the complete 50-layer forward pass with \texttt{torch.compile} and TorchInductor using \texttt{fullgraph=True}, enabling operator fusion across the forward graph.
In practice, history length increases during startup before stabilizing, and denoising differs from KV refresh.
Therefore, we warm up compiled entries for each shape and phase while updating noise, camera poses, and history tensors on each call.
Overall, full compilation reduces chunk latency from 2,396.49\,ms to 1,036.61\,ms (16.40\,FPS, $2.31\times$).

\smallhead{Stage 2: Selective attention backend}
MiniMax-H3 computes attention separately for conditioning, audio, and video query groups, with video queries attending over a much longer history window.
However, profiling after compilation shows that running FlashAttention uniformly across all three groups is suboptimal for these long video queries.
To address this mismatch, we switch only the video query group to PyTorch \texttt{scaled\_dot\_product\_attention} (SDPA), while retaining FlashAttention for conditioning and audio.
Runtime traces confirm that SDPA dispatches to cuDNN Attention while keeping context scope, RoPE, and PRoPE unchanged.
As a result, chunk latency decreases to 767.00\,ms (22.16\,FPS), cutting latency by 26.0\% relative to Stage~1.

\smallhead{Stage 3: Packed historical K/V reuse}
Profiling the compiled model reveals a second source of redundant work inside attention.
Although the KV cache stores past chunks, each layer concatenates those historical chunks anew before each attention call even though history remains fixed across four denoising steps.
To avoid repeated copies, we move per-layer history packing into KV refresh.
Each layer builds the packed tensor once per chunk and reuses it across all four denoising passes, rebuilding only when the window shifts.
This change reduces chunk time to 733.11\,ms (23.19\,FPS) and yields contiguous fixed buffers directly reusable during CUDA Graph replay steps.

\smallhead{Stage 4: CUDA Graph replay for denoising and KV refresh}
Even after kernel speedups, the CPU still launches GPU kernels individually on each pass across four denoising steps and one KV refresh.
Once steady-state history shapes stabilize, we capture separate CUDA Graphs for both denoising and KV refresh and replay them with persistent buffers.
Importantly, only the execution graph is reused, whereas noise, timestep, camera poses, and history contents update in place so new user actions enter the next chunk immediately.
Consequently, graph replay reduces full chunk latency to 539.91\,ms (31.49\,FPS, $4.44\times$ baseline) without altering step count or skipping cache refresh.

\subsection{VAE decoding acceleration and single-latent streaming}
\label{supp:rt-vae}
VAE latency stems from two separate factors: decoding compute time and temporal window availability.

\begin{figure*}[!t]
\centering
\begin{tikzpicture}[x=1cm,y=1cm,font=\sffamily\scriptsize]
\fill[rtpanel,rounded corners=4.5pt] (0,0) rectangle (17.20,6.08);
\draw[rtborder,line width=0.55pt,rounded corners=4.5pt] (0,0) rectangle (17.20,6.08);

\node[anchor=west,font=\sffamily\small\bfseries,text=rtink] at (0.38,5.72) {From action input to the first response frame};
\node[anchor=east,font=\sffamily\tiny,text=rtmuted,fill=white,draw=rtborder,rounded corners=2.5pt,inner xsep=5pt,inner ysep=2pt] at (16.82,5.72) {Recorded backend timestamps (excl.\ network \& browser)};
\draw[rtborder,line width=0.45pt] (0.38,5.42) -- (16.82,5.42);

\def\xl{0.38}
\def\xr{13.08}
\def\sx{1.8411}

\node[anchor=west,font=\sffamily\footnotesize\bfseries,text=rtink] at (\xl,5.12) {Original};
\node[anchor=west,font=\sffamily\scriptsize,text=rtmuted] at (1.72,5.12) {Native DiT + 7-latent H3 VAE};
\node[anchor=east,font=\sffamily\footnotesize\bfseries,text=rtink] at (\xr,5.12) {6.90\,s};

\pgfmathsetmacro{\xbA}{\xl + 2.413*\sx}
\pgfmathsetmacro{\xbB}{\xl + 5.859*\sx}
\pgfmathsetmacro{\xbM}{0.5*(\xbA+\xbB)}
\draw[rtwait!85,line width=0.7pt] (\xbA,4.42) -- (\xbA,4.55) -- (\xbB,4.55) -- (\xbB,4.42);
\node[fill=rtpanel,inner xsep=4pt,font=\sffamily\scriptsize,text=rtwaitink] at (\xbM,4.66) {Waiting for next chunk's latents (3.45\,s stall)};

\fill[rttrack,rounded corners=2pt] (\xl,4.02) rectangle (\xr,4.34);
\pgfmathsetmacro{\xsegA}{\xl + 2.413*\sx}
\pgfmathsetmacro{\xsegB}{\xl + 3.447*\sx}
\pgfmathsetmacro{\xsegC}{\xl + 5.859*\sx}
\pgfmathsetmacro{\xsegD}{\xl + 6.898*\sx}
\fill[rtdit,rounded corners=1.5pt] (\xl,4.02) rectangle (\xsegA,4.34);
\fill[rtprev] (\xsegA,4.02) rectangle (\xsegB,4.34);
\fill[rtwait] (\xsegB,4.02) rectangle (\xsegC,4.34);
\fill[rtvae,rounded corners=1.5pt] (\xsegC,4.02) rectangle (\xsegD,4.34);
\draw[rtpanel,line width=0.55pt] (\xsegA,4.02) -- (\xsegA,4.34);
\draw[rtpanel,line width=0.55pt] (\xsegB,4.02) -- (\xsegB,4.34);
\draw[rtpanel,line width=0.55pt] (\xsegC,4.02) -- (\xsegC,4.34);
\draw[rtmuted,line width=1.15pt] (\xsegD,3.95) -- (\xsegD,4.41);

\node[anchor=west,font=\sffamily\tiny,text=rtmuted] at (\xl,3.82) {0\,s};
\node[anchor=center,font=\sffamily\tiny,text=rtmuted] at (\xsegA,3.82) {2.41\,s};
\node[anchor=center,font=\sffamily\tiny,text=rtmuted] at (\xsegB,3.82) {3.45\,s};
\node[anchor=center,font=\sffamily\tiny,text=rtmuted] at (\xsegC,3.82) {5.86\,s};
\node[anchor=east,font=\sffamily\tiny\bfseries,text=rtink] at (\xr,3.82) {6.90\,s};

\def\lcA{0.38}
\def\lrA{6.45}
\def\lcB{6.95}
\def\lrB{13.08}
\fill[rtdit,rounded corners=0.8pt] (\lcA,3.41) rectangle (\lcA+0.16,3.57);
\node[anchor=west,font=\sffamily\scriptsize,text=rtmuted] at (\lcA+0.25,3.49) {DiT $\cdot$ current chunk};
\node[anchor=east,font=\sffamily\scriptsize\bfseries,text=rtink] at (\lrA,3.49) {2.41\,s};

\fill[rtprev,rounded corners=0.8pt] (\lcB,3.41) rectangle (\lcB+0.16,3.57);
\node[anchor=west,font=\sffamily\scriptsize,text=rtmuted] at (\lcB+0.25,3.49) {VAE $\cdot$ previous chunk};
\node[anchor=east,font=\sffamily\scriptsize\bfseries,text=rtink] at (\lrB,3.49) {1.03\,s};

\fill[rtwait,rounded corners=0.8pt] (\lcA,3.06) rectangle (\lcA+0.16,3.22);
\node[anchor=west,font=\sffamily\scriptsize,text=rtmuted] at (\lcA+0.25,3.14) {DiT $\cdot$ next chunk (lookahead)};
\node[anchor=east,font=\sffamily\scriptsize\bfseries,text=rtink] at (\lrA,3.14) {2.41\,s};

\fill[rtvae,rounded corners=0.8pt] (\lcB,3.06) rectangle (\lcB+0.16,3.22);
\node[anchor=west,font=\sffamily\scriptsize,text=rtmuted] at (\lcB+0.25,3.14) {VAE $\cdot$ response frame};
\node[anchor=east,font=\sffamily\scriptsize\bfseries,text=rtink] at (\lrB,3.14) {1.04\,s};

\node[anchor=north east,inner sep=0pt,draw=rtborder,line width=0.65pt] (th1) at (16.82,5.16) {\rtimg{3.20cm}{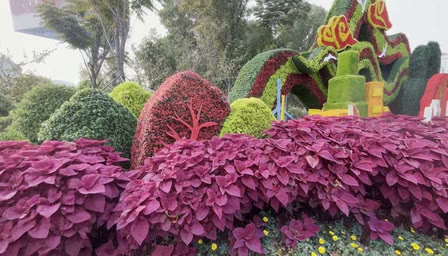}};
\node[anchor=north,font=\sffamily\tiny,text=rtmuted] at (th1.south) {First frame ready at 6.90\,s};

\draw[rtborder,line width=0.5pt] (0.38,2.80) -- (16.82,2.80);

\node[anchor=west,font=\sffamily\footnotesize\bfseries,text=rtdit] at (\xl,2.48) {Optimized};
\node[anchor=west,font=\sffamily\scriptsize,text=rtmuted] at (2.06,2.48) {Compiled/Graph DiT + StreamRender-H3 VAE};
\node[anchor=east,font=\sffamily\scriptsize\bfseries,text=rtdit,fill=rtdit!12,draw=rtdit!40,rounded corners=2pt,inner xsep=4.5pt,inner ysep=1.5pt] at (\xr-1.15,2.48) {11.9$\times$ faster};
\node[anchor=east,font=\sffamily\footnotesize\bfseries,text=rtdit] at (\xr,2.48) {0.58\,s};

\node[anchor=west,font=\sffamily\scriptsize\bfseries,text=rtdit] at (\xl,1.97) {No future-chunk dependency};

\fill[rttrack,rounded corners=2pt] (\xl,1.44) rectangle (\xr,1.76);
\pgfmathsetmacro{\xoptA}{\xl + 0.556*\sx}
\pgfmathsetmacro{\xoptB}{\xl + 0.581*\sx}
\fill[rtdit,rounded corners=1.2pt] (\xl,1.44) rectangle (\xoptA,1.76);
\fill[rtvae] (\xoptA,1.44) rectangle (\xoptB,1.76);
\draw[rtdit,line width=1.25pt] (\xoptB,1.37) -- (\xoptB,1.83);

\draw[{Stealth[length=3.5pt]}-{Stealth[length=3.5pt]},rtdit!60,line width=0.55pt,densely dashed] (\xoptB+0.14,1.60) -- (\xr-0.12,1.60);
\node[fill=rttrack,inner xsep=4pt,font=\sffamily\tiny\bfseries,text=rtdit!90] at (0.5*\xoptB+0.5*\xr,1.60) {6.32\,s saved (zero next-chunk stall)};

\node[anchor=west,font=\sffamily\tiny,text=rtmuted] at (\xl,1.22) {0\,s};
\node[anchor=center,font=\sffamily\tiny\bfseries,text=rtdit] at (\xoptB,1.22) {0.58\,s};
\node[anchor=east,font=\sffamily\tiny,text=rtmuted] at (\xr,1.22) {6.90\,s};

\fill[rtdit,rounded corners=0.8pt] (\lcA,0.68) rectangle (\lcA+0.16,0.84);
\node[anchor=west,font=\sffamily\scriptsize,text=rtmuted] at (\lcA+0.25,0.76) {DiT $\cdot$ current chunk};
\node[anchor=east,font=\sffamily\scriptsize\bfseries,text=rtink] at (\lrA,0.76) {556\,ms};

\fill[rtvae,rounded corners=0.8pt] (\lcB,0.68) rectangle (\lcB+0.16,0.84);
\node[anchor=west,font=\sffamily\scriptsize,text=rtmuted] at (\lcB+0.25,0.76) {StreamRender $\cdot$ first frame};
\node[anchor=east,font=\sffamily\scriptsize\bfseries,text=rtink] at (\lrB,0.76) {25\,ms};

\node[anchor=north east,inner sep=0pt,draw=rtdit!75,line width=0.75pt] (th2) at (16.82,2.52) {\rtimg{3.20cm}{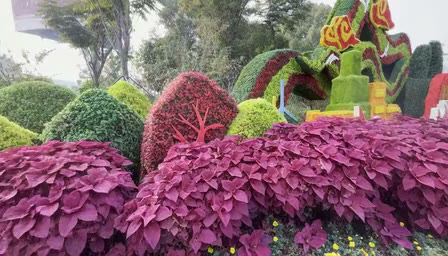}};
\node[anchor=north,font=\sffamily\tiny\bfseries,text=rtdit] at (th2.south) {First frame ready at 0.58\,s};
\end{tikzpicture}
\vspace{-4pt}
\caption{\textbf{Backend action-to-first-frame response timeline.}
The native 7-latent H3 VAE stalls for 3.45\,s across previous-chunk decoding and the next DiT chunk before decoding the action response at 6.90\,s.
Accelerated DiT with StreamRender-H3 single-latent decoding removes this stall, delivering the matching first frame in 0.58\,s ($11.9\times$ lower latency) with preserved visual quality (right).}
\label{supp:fig:rt-timeline}
\vspace{-4pt}
\end{figure*}

\smallhead{Compiling the native 7-latent decoder}
To accelerate compute, we compile the original H3 VAE decoder with \texttt{torch.compile} (\texttt{fullgraph=True}, \texttt{dynamic=False}).
This compilation preserves weights, spatial tiling, the 7-latent window, the 5-latent stride, and the 2-latent overlap.
As reported in \cref{supp:tab:rt-vae}, standalone decoding time per 5-latent advance decreases from 821.87\,ms (20.68\,FPS) to 450.84\,ms (37.71\,FPS), achieving a $1.823\times$ speedup and a 45.14\% compute latency reduction.

\begin{table}[htbp]
\caption{\textbf{Standalone compilation of the native 7-latent H3 VAE.} Fixed-window compilation cuts compute latency by 45.14\%, while still requiring two future latents per advance.}
\label{supp:tab:rt-vae}
\centering\memoryTableStyle
\begin{NiceTabular}{@{}p{\dimexpr\columnwidth-120pt-6\tabcolsep\relax}>{\raggedleft\arraybackslash}p{48pt}>{\raggedleft\arraybackslash}p{36pt}>{\raggedleft\arraybackslash}p{36pt}@{}}
\CodeBefore \rowcolor{scoreblue}{3}
\Body
\toprule[.8pt]
\textbf{Native VAE config.} & \textbf{ms / 5 lat.} & \textbf{VAE FPS} & \textbf{Speedup}\\\midrule[.5pt]
Uncompiled decoder & 821.87 & 20.68 & $1.00\times$\\
\textbf{Compiled decoder} & \textbf{450.84} & \textbf{37.71} & \textbf{$1.82\times$}\\\bottomrule[.8pt]
\end{NiceTabular}
\vspace{-3pt}
\end{table}

\smallhead{Single-latent streaming without future-chunk wait}
However, faster VAE kernels cannot eliminate the window stall of the native decoder.
Specifically, each DiT chunk emits 5 latents, whereas the 7-latent decoder requires two additional latents from the next chunk before decoding current frames.
To remove this wait in deployment, we adopt the distilled causal StreamRender-H3 decoder together with its single-latent streaming adaptation~\citep{chen2026h3streaming}.
While the DiT still generates 5 latents per chunk unchanged, the streaming decoder advances one latent at a time from cached causal state and decodes the first response frame in about 25\,ms.
Because StreamRender-H3 replaces both the native decoder weights and windowing schedule, it is benchmarked end to end alongside the accelerated DiT (\cref{supp:tab:rt-e2e}).

\subsection{Interactive serving and end-to-end latency}
\label{supp:rt-deploy}

\smallhead{Dynamic prompt compilation and shape-keyed Graph caching}
Interactive sessions switch scenes and prompts dynamically instead of running one fixed shape.
To preserve steady-state speedups in deployment, we enable dynamic compilation along the prompt length axis so prompts of varying lengths share compiled code.
Additionally, we cache captured denoising and KV refresh CUDA Graphs by input shape, allowing cache hits to reuse warm graphs across supported scenes without recapture pauses.

\begin{table}[!h]
\caption{\textbf{End-to-end throughput and latency summary.} Backend metrics exclude network and browser overhead; web deployment reports median keypress-to-screen latency (the unoptimized baseline is not web-deployed).}
\label{supp:tab:rt-e2e}
\centering\memoryTableStyle
\begin{NiceTabular}{@{}>{\raggedright\arraybackslash}p{.40\columnwidth}>{\raggedleft\arraybackslash}p{.20\columnwidth}>{\raggedleft\arraybackslash}p{.22\columnwidth}>{\raggedleft\arraybackslash}p{\dimexpr.18\columnwidth-6\tabcolsep\relax}@{}}
\CodeBefore \columncolor{scoreblue}{3}
\Body
\toprule[.8pt]
\textbf{Metric} & \textbf{Original} & \textbf{Optimized} & \textbf{Gain}\\\midrule[.5pt]
Static DiT throughput & 7.09\,FPS & \textbf{31.49\,FPS} & $4.44\times$\\
Serial DiT + VAE (steady) & 4.92\,FPS & \textbf{24.38\,FPS} & $4.95\times$\\
Backend action $\to$ 1st frame & 6.90\,s & \textbf{0.58\,s} & $11.9\times$\\
Web keypress $\to$ screen (med.) & --- & \textbf{1.15\,s} & ---\\\bottomrule[.8pt]
\end{NiceTabular}
\vspace{-4pt}
\end{table}

\newpage
\smallhead{End-to-end throughput and latency}
\Cref{supp:fig:rt-timeline} and \cref{supp:tab:rt-e2e} summarize the complete backend and web deployment performance.
Combining the accelerated DiT with the StreamRender-H3 single-latent decoder lifts complete serial steady-state throughput from 4.92 to 24.38\,FPS ($4.95\times$).
In the action response trace (\cref{supp:fig:rt-timeline}), removing the future-chunk stall reduces backend readiness for the first response frame from 6,897.95\,ms (6.90\,s) to 580.66\,ms (0.58\,s, $11.9\times$ faster), excluding network and browser time.
Finally, in live web deployment, the measured median latency from keypress to screen display reaches 1.15\,s across generation, network transfer, and browser rendering.

\smallhead{Benchmarking protocol}
All staged DiT and standalone VAE benchmarks warm up relevant shapes before timing steady-state chunks.
The serial DiT + VAE throughput comparison (4.92 vs.\ 24.38\,FPS) tracks a matched 102-frame segment at each pipeline's steady-state generation rate.
Moreover, the 0.58\,s action trace measures backend readiness for the first response frame rather than full 17-frame chunk decoding, isolating first-frame latency.

\clearpage

\clearpage
{
    \small
    \bibliographystyle{ieeenat_fullname}
    \bibliography{main}

\begin{thebibliography}{68}
\providecommand{\natexlab}[1]{#1}
\providecommand{\url}[1]{\texttt{#1}}
\expandafter\ifx\csname urlstyle\endcsname\relax
  \providecommand{\doi}[1]{doi: #1}\else
  \providecommand{\doi}{doi: \begingroup \urlstyle{rm}\Url}\fi

\bibitem[{AlayaWorld Team} et~al.(2026){AlayaWorld Team}, Zhang, Li, Zhan, Ge,
  Yin, Tan, He, Fan, Zhai, Liu, Xu, Chu, Li, Lin, Wang, Meng, and
  Gao]{alayaworld2026v11}
{AlayaWorld Team}, Kaipeng Zhang, Chuanhao Li, Yifan Zhan, Yongtao Ge, Yuanyang
  Yin, Jiaming Tan, Kang He, Liaoyuan Fan, Mingliang Zhai, Ruicong Liu, Xiaojie
  Xu, Xuangeng Chu, Zhen Li, Zhengyuan Lin, Zhixiang Wang, Zian Meng, and Zihui
  Gao.
\newblock Alayaworld: Interactive long-horizon world modeling -- full technical
  report (v1.1).
\newblock \emph{arXiv preprint arXiv:2608.13492}, 2026.

\bibitem[Alonso et~al.(2024)Alonso, Jelley, Micheli, Kanervisto, Storkey,
  Pearce, and Fleuret]{alonso2024diamond}
Eloi Alonso, Adam Jelley, Vincent Micheli, Anssi Kanervisto, Amos Storkey, Tim
  Pearce, and Fran{\c{c}}ois Fleuret.
\newblock Diffusion for world modeling: Visual details matter in atari.
\newblock \emph{arXiv preprint arXiv:2405.12399}, 2024.

\bibitem[Bai et~al.(2025)Bai, Xia, Fu, Wang, Mu, Cao, Liu, Hu, Bai, Wan, and
  Zhang]{bai2025recammaster}
Jianhong Bai, Menghan Xia, Xiao Fu, Xintao Wang, Lianrui Mu, Jinwen Cao, Zuozhu
  Liu, Haoji Hu, Xiang Bai, Pengfei Wan, and Di Zhang.
\newblock Recammaster: Camera-controlled generative rendering from a single
  video.
\newblock \emph{arXiv preprint arXiv:2503.11647}, 2025.

\bibitem[Bain et~al.(2021)Bain, Nagrani, Varol, and Zisserman]{bain2021frozen}
Max Bain, Arsha Nagrani, G{\"u}l Varol, and Andrew Zisserman.
\newblock Frozen in time: A joint video and image encoder for end-to-end
  retrieval.
\newblock In \emph{IEEE/CVF International Conference on Computer Vision}, 2021.

\bibitem[Blattmann et~al.(2023)Blattmann, Dockhorn, Kulal, Mendelevitch,
  Kilian, Lorenz, Levi, English, Voleti, Letts, Jampani, and
  Rombach]{blattmann2023stablevideodiffusionscaling}
Andreas Blattmann, Tim Dockhorn, Sumith Kulal, Daniel Mendelevitch, Maciej
  Kilian, Dominik Lorenz, Yam Levi, Zion English, Vikram Voleti, Adam Letts,
  Varun Jampani, and Robin Rombach.
\newblock Stable video diffusion: Scaling latent video diffusion models to
  large datasets, 2023.

\bibitem[Bruce et~al.(2024)Bruce, Dennis, Edwards, Parker-Holder, Shi, Hughes,
  Lai, Mavalankar, Steigerwald, Apps, Aytar, Bechtle, Behbahani, Chan, Heess,
  Gonzalez, Osindero, Ozair, Reed, Zhang, Zolna, Clune, de~Freitas, Singh, and
  Rockt{\"a}schel]{bruce2024genie}
Jake Bruce, Michael Dennis, Ashley Edwards, Jack Parker-Holder, Yuge Shi,
  Edward Hughes, Matthew Lai, Aditi Mavalankar, Richie Steigerwald, Chris Apps,
  Yusuf Aytar, Sarah Bechtle, Feryal Behbahani, Stephanie Chan, Nicolas Heess,
  Lucy Gonzalez, Simon Osindero, Sherjil Ozair, Scott Reed, Jingwei Zhang,
  Konrad Zolna, Jeff Clune, Nando de Freitas, Satinder Singh, and Tim
  Rockt{\"a}schel.
\newblock Genie: Generative interactive environments.
\newblock \emph{arXiv preprint arXiv:2402.15391}, 2024.

\bibitem[Che et~al.(2024)Che, He, Liu, Jin, and
  Chen]{che2024gamegenxinteractiveopenworldgame}
Haoxuan Che, Xuanhua He, Quande Liu, Cheng Jin, and Hao Chen.
\newblock Gamegen-x: Interactive open-world game video generation, 2024.

\bibitem[Chen et~al.(2024{\natexlab{a}})Chen, Mart{\'\i}~Mons{\'o}, Du,
  Simchowitz, Tedrake, and Sitzmann]{chen2024diffusion}
Boyuan Chen, Diego Mart{\'\i}~Mons{\'o}, Yilun Du, Max Simchowitz, Russ
  Tedrake, and Vincent Sitzmann.
\newblock Diffusion forcing: Next-token prediction meets full-sequence
  diffusion.
\newblock \emph{Advances in Neural Information Processing Systems},
  37:\penalty0 24081--24125, 2024{\natexlab{a}}.

\bibitem[Chen et~al.(2026{\natexlab{a}})Chen, Chen, Du, Huang, Fang, and
  Qian]{chen2026h3streaming}
Bohong Chen, Yajing Chen, Yihua Du, Junchao Huang, Guian Fang, and Shengju
  Qian.
\newblock H3 streaming vae decoder: Training-free streaming without future
  latents.
\newblock \url{https://solarx-team.github.io/H3-Streaming-VAE-Decoder/},
  2026{\natexlab{a}}.
\newblock SolarX-Team blog post.

\bibitem[Chen et~al.(2026{\natexlab{b}})Chen, Cheng, Deng, Hang, Hou, Li, Liu,
  Lu, Tang, Tang, Teng, Tian, Wang, Wang, Wang, Wu, Yang, Yu, Zhao, Cao, Chen,
  Duan, Han, Han, Jiang, Li, Liang, Ma, Wang, Wang, Wu, Xing, Ying, Yu, Zhang,
  Zhou, Zhou, and Zou]{chen2026hynomasfreeforminteractiveworld}
Qiaoling Chen, Jiaxiang Cheng, Xueqing Deng, Tiankai Hang, Ji Hou, Jiaqi Li,
  Yifan Liu, Tao Lu, Junshu Tang, Yu Tang, Yao Teng, Yu Tian, Heng Wang, Weizhi
  Wang, Xiyao Wang, Xilun Wu, Mingyu Yang, Yangbin Yu, Rui Zhao, Longjun Cao,
  Linghao Chen, Haoyi Duan, Jiaming Han, Mingji Han, Enhua Jiang, Shunkai Li,
  Yanzhe Liang, Qinwei Ma, Cong Wang, Lei Wang, Bing Wu, Ke Xing, Ray Ying,
  Zhentao Yu, Key Zhang, Yuan Zhou, Zhengguang Zhou, and Kai Zou.
\newblock Hy-nomas: Towards free-form interactive world generation,
  2026{\natexlab{b}}.

\bibitem[Chen et~al.(2024{\natexlab{b}})Chen, Siarohin, Menapace, Deyneka,
  Chao, Jeon, Fang, Lee, Ren, Yang, and Tulyakov]{chen2024panda70m}
Tsai-Shien Chen, Aliaksandr Siarohin, Willi Menapace, Ekaterina Deyneka,
  Hsiang-wei Chao, Byung~Eun Jeon, Yuwei Fang, Hsin-Ying Lee, Jian Ren,
  Ming-Hsuan Yang, and Sergey Tulyakov.
\newblock Panda-70m: Captioning 70m videos with multiple cross-modality
  teachers.
\newblock \emph{arXiv preprint arXiv:2402.19479}, 2024{\natexlab{b}}.

\bibitem[Chen et~al.(2026{\natexlab{c}})Chen, Wang, Shen, Yan, Yang, Xu, Du,
  Wang, Gui, Huang, and Chen]{chen2026reworldinteractiveworldmodel}
Zhifei Chen, Luozhou Wang, Guibao Shen, Dongyu Yan, Shuai Yang, Tianshuo Xu,
  Yihua Du, Wei Wang, Tianyi Gui, Lianghua Huang, and Yingcong Chen.
\newblock Reworld: An interactive world model with long-horizon memory,
  2026{\natexlab{c}}.

\bibitem[Dai et~al.(2023)Dai, Hou, Ma, Tsai, Wang, Wang, Zhang, Vandenhende,
  Wang, Dubey, Yu, Kadian, Radenovic, Mahajan, Li, Zhao, Petrovic, Singh,
  Motwani, Wen, Song, Sumbaly, Ramanathan, He, Vajda, and
  Parikh]{dai2023emuenhancingimagegeneration}
Xiaoliang Dai, Ji Hou, Chih-Yao Ma, Sam Tsai, Jialiang Wang, Rui Wang, Peizhao
  Zhang, Simon Vandenhende, Xiaofang Wang, Abhimanyu Dubey, Matthew Yu,
  Abhishek Kadian, Filip Radenovic, Dhruv Mahajan, Kunpeng Li, Yue Zhao, Vladan
  Petrovic, Mitesh~Kumar Singh, Simran Motwani, Yi Wen, Yiwen Song, Roshan
  Sumbaly, Vignesh Ramanathan, Zijian He, Peter Vajda, and Devi Parikh.
\newblock Emu: Enhancing image generation models using photogenic needles in a
  haystack, 2023.

\bibitem[{DreamX Team} et~al.(2026){DreamX Team}, Bai, Chen, Chu, Dang, Dou,
  Gao, Gu, Hong, Lei, Li, Li, Lin, Shi, Song, Sun, Tang, Tian, Wang, Wu, Zhang,
  Zhang, and Zhu]{dreamxteam2026dreamx}
{DreamX Team}, Yancheng Bai, Rui Chen, Xiangxiang Chu, Rujing Dang, Hao Dou,
  Bingjie Gao, Qiwen Gu, Siyu Hong, Jiachen Lei, Geng Li, Jifan Li, Ruimin Lin,
  Qingfeng Shi, Bingze Song, Lei Sun, Jing Tang, Ruitian Tian, Jun Wang,
  Jiahong Wu, Pengfei Zhang, Shen Zhang, and Jiashu Zhu.
\newblock Dreamx-world 1.0: A general-purpose interactive world model.
\newblock \emph{arXiv preprint arXiv:2606.16993}, 2026.

\bibitem[Gao et~al.(2026)Gao, Wang, Zhu, Chen, Liu, Bai, Wang, Yuan, Wang, Lu,
  Cheng, Zhang, Gao, Feng, Liu, Yao, Xu, Zhu, Shen, and
  Ouyang]{gao2026lingbot2}
Zelin Gao, Qiuyu Wang, Jiapeng Zhu, Jingye Chen, Zichen Liu, Qingyan Bai,
  Jiahao Wang, Yufeng Yuan, Hanlin Wang, Yichong Lu, Ka~Leong Cheng, Haojie
  Zhang, Jian Gao, Tianrui Feng, Yuzheng Liu, Yao Yao, Yinghao Xu, Xing Zhu,
  Yujun Shen, and Hao Ouyang.
\newblock Infinite worlds with versatile interactions.
\newblock \emph{arXiv preprint arXiv:2607.07534}, 2026.

\bibitem[Gu et~al.(2023)Gu, Wang, Wu, Shi, Chen, Fan, Xiao, Zhao, Chang, Wu,
  Ge, Shan, and Shou]{gu2023mixofshowdecentralizedlowrankadaptation}
Yuchao Gu, Xintao Wang, Jay~Zhangjie Wu, Yujun Shi, Yunpeng Chen, Zihan Fan,
  Wuyou Xiao, Rui Zhao, Shuning Chang, Weijia Wu, Yixiao Ge, Ying Shan, and
  Mike~Zheng Shou.
\newblock Mix-of-show: Decentralized low-rank adaptation for multi-concept
  customization of diffusion models, 2023.

\bibitem[Gu et~al.(2026)Gu, Fang, Jiang, Mao, Han, Cai, and
  Shou]{gu2026anyflowanystepvideodiffusion}
Yuchao Gu, Guian Fang, Yuxin Jiang, Weijia Mao, Song Han, Han Cai, and
  Mike~Zheng Shou.
\newblock Anyflow: Any-step video diffusion model with on-policy flow map
  distillation, 2026.

\bibitem[Guo et~al.(2025)Guo, Ye, He, Wu, Jiang, Pearce, and
  Bian]{guo2025mineworld}
Junliang Guo, Yang Ye, Tianyu He, Haoyu Wu, Yushu Jiang, Tim Pearce, and Jiang
  Bian.
\newblock Mineworld: a real-time and open-source interactive world model on
  minecraft.
\newblock \emph{arXiv preprint arXiv:2504.08388}, 2025.

\bibitem[He et~al.(2025)He, Peng, Liu, Wang, Zhang, Cui, Kang, Jiang, An, Ren,
  Xu, Guo, Gong, Wu, Li, Song, Liu, Li, and Zhou]{he2025matrixgame2}
Xianglong He, Chunli Peng, Zexiang Liu, Boyang Wang, Yifan Zhang, Qi Cui, Fei
  Kang, Biao Jiang, Mengyin An, Yangyang Ren, Baixin Xu, Hao-Xiang Guo,
  Kaixiong Gong, Cyrus Wu, Wei Li, Xuchen Song, Yang Liu, Eric Li, and Yahui
  Zhou.
\newblock Matrix-game 2.0: An open-source, real-time, and streaming interactive
  world model.
\newblock \emph{arXiv preprint arXiv:2508.13009}, 2025.

\bibitem[Hu et~al.(2022)Hu, yelong shen, Wallis, Allen-Zhu, Li, Wang, Wang, and
  Chen]{hu2022lora}
Edward~J Hu, yelong shen, Phillip Wallis, Zeyuan Allen-Zhu, Yuanzhi Li, Shean
  Wang, Lu Wang, and Weizhu Chen.
\newblock Lo{RA}: Low-rank adaptation of large language models.
\newblock In \emph{International Conference on Learning Representations}, 2022.

\bibitem[Hu et~al.(2026)Hu, Yang, Huang, Han, and
  Chen]{hu2026longliveraggeneralretrievalaugmentedframework}
Qixin Hu, Shuai Yang, Wei Huang, Song Han, and Yukang Chen.
\newblock Longlive-rag: A general retrieval-augmented framework for long video
  generation, 2026.

\bibitem[Huang et~al.(2025)Huang, Hu, Han, Shi, Tian, He, and
  Jiang]{huang2025memoryforcingspatiotemporalmemory}
Junchao Huang, Xinting Hu, Boyao Han, Shaoshuai Shi, Zhuotao Tian, Tianyu He,
  and Li Jiang.
\newblock Memory forcing: Spatio-temporal memory for consistent scene
  generation on minecraft, 2025.

\bibitem[Huang et~al.(2026{\natexlab{a}})Huang, Fang, Qian, Kong, Zhao, Huang,
  Du, Zhang, Cui, Gu, Chen, Hu, He, Shi, Tian, Wang, Shou, and
  Jiang]{huang2026solarwmopendatascalable}
Junchao Huang, Guian Fang, Shengju Qian, Xianghao Kong, Zhuoran Zhao, Wei
  Huang, Yihua Du, Zixin Zhang, Justin Cui, Yuchao Gu, Yukang Chen, Xinting Hu,
  Tianyu He, Shaoshuai Shi, Zhuotao Tian, Xin Wang, Mike~Zheng Shou, and Li
  Jiang.
\newblock Solarwm: Open data and scalable training for long-horizon video world
  models, 2026{\natexlab{a}}.

\bibitem[Huang et~al.(2026{\natexlab{b}})Huang, Ye, Hu, He, Zhang, Shi, Bian,
  and Jiang]{huang2026livelonghorizoninteractivevideo}
Junchao Huang, Ziyang Ye, Xinting Hu, Tianyu He, Guiyu Zhang, Shaoshuai Shi,
  Jiang Bian, and Li Jiang.
\newblock Live: Long-horizon interactive video world modeling,
  2026{\natexlab{b}}.

\bibitem[Huang et~al.(2026{\natexlab{c}})Huang, Li, He, Zhou, and
  Shechtman]{huang2026self}
Xun Huang, Zhengqi Li, Guande He, Mingyuan Zhou, and Eli Shechtman.
\newblock Self forcing: Bridging the train-test gap in autoregressive video
  diffusion.
\newblock \emph{Advances in Neural Information Processing Systems},
  38:\penalty0 167283--167308, 2026{\natexlab{c}}.

\bibitem[Jiang et~al.(2026)Jiang, Sun, Wang, Zhu, Wang, Zhang, Liu, Wang,
  Zheng, Sun, Ni, Pan, Sun, Yu, Ge, Du, Fan, Sun, Liu, Yongchang, Zhu, Wang,
  Ying, Xuan, Yang, Liu, Gao, Xu, Sui, Yang, Lai, Liu, Liu, Zhou, Peng, Cao,
  Sheng, Cai, Lu, Xu, and Guo]{jiang2026abotworld}
Fan Jiang, Zhaoxu Sun, Mengchao Wang, Ziyu Zhu, Chiyu Wang, Yunpeng Zhang,
  Wenlin Liu, Yun Wang, Xue Zheng, Rui Sun, Junfeng Ni, Hongyu Pan, Zhongxu
  Sun, Fei Yu, Zengye Ge, Mengmeng Du, Nianfei Fan, Mingchao Sun, Yu Liu,
  Yongchang, Yanqing Zhu, Jiahang Wang, Ning Ying, Yuze Xuan, Di Yang, Zhicheng
  Liu, Zhe Gao, Tingbing Xu, Jiacheng Sui, Wenjin Yang, Junnan Lai, Shufeng
  Liu, Yuan Liu, Zheng Zhou, Yingliang Peng, Dawei Cao, Kaifeng Sheng, Yuxiang
  Cai, Fei Lu, Mu Xu, and Ning Guo.
\newblock Abot-world-0: Infinite interactive world rollout on a single desktop
  gpu.
\newblock \emph{arXiv preprint arXiv:2607.19191}, 2026.

\bibitem[Ju et~al.(2024)Ju, Gao, Zhang, Yuan, Wang, Zeng, Xiong, Xu, and
  Shan]{ju2024miradata}
Xuan Ju, Yiming Gao, Zhaoyang Zhang, Ziyang Yuan, Xintao Wang, Ailing Zeng, Yu
  Xiong, Qiang Xu, and Ying Shan.
\newblock Miradata: A large-scale video dataset with long durations and
  structured captions.
\newblock \emph{arXiv preprint arXiv:2407.06358}, 2024.

\bibitem[Li et~al.(2026)Li, Xiang, and
  Guo]{li2026realtimejointaudiovideogeneration}
Jingyu Li, Xiaoxiao Xiang, and Yiwen Guo.
\newblock Real-time joint audio-video generation by parallel adapter
  composition, 2026.

\bibitem[Li et~al.(2025{\natexlab{a}})Li, Torr, Vedaldi, and
  Jakab]{li2025vmemconsistentinteractivevideo}
Runjia Li, Philip Torr, Andrea Vedaldi, and Tomas Jakab.
\newblock Vmem: Consistent interactive video scene generation with
  surfel-indexed view memory, 2025{\natexlab{a}}.

\bibitem[Li et~al.(2025{\natexlab{b}})Li, Yi, Liu, Gao, Ma, and
  Kanazawa]{li2025cameras}
Ruilong Li, Brent Yi, Junchen Liu, Hang Gao, Yi Ma, and Angjoo Kanazawa.
\newblock Cameras as relative positional encoding.
\newblock \emph{Advances in Neural Information Processing Systems},
  2025{\natexlab{b}}.

\bibitem[Li et~al.(2025{\natexlab{c}})Li, Li, Mao, Lin, Li, Zhao, Xu, Li, Feng,
  Sun, Li, Zhang, Ai, Wang, Wu, He, Pang, Qiao, Jia, and Zhang]{li2025sekai}
Zhen Li, Chuanhao Li, Xiaofeng Mao, Shaoheng Lin, Ming Li, Shitian Zhao,
  Zhaopan Xu, Xinyue Li, Yukang Feng, Jianwen Sun, Zizhen Li, Fanrui Zhang,
  Jiaxin Ai, Zhixiang Wang, Yuwei Wu, Tong He, Jiangmiao Pang, Yu Qiao, Yunde
  Jia, and Kaipeng Zhang.
\newblock Sekai: A video dataset towards world exploration.
\newblock \emph{arXiv preprint arXiv:2506.15675}, 2025{\natexlab{c}}.

\bibitem[Ling et~al.(2023)Ling, Sheng, Tu, Zhao, Xin, Wan, Yu, Guo, Yu, Lu, Li,
  Sun, Ashok, Mukherjee, Kang, Kong, Hua, Zhang, Benes, and
  Bera]{ling2023dl3dv}
Lu Ling, Yichen Sheng, Zhi Tu, Wentian Zhao, Cheng Xin, Kun Wan, Lantao Yu,
  Qianyu Guo, Zixun Yu, Yawen Lu, Xuanmao Li, Xingpeng Sun, Rohan Ashok,
  Aniruddha Mukherjee, Hao Kang, Xiangrui Kong, Gang Hua, Tianyi Zhang, Bedrich
  Benes, and Aniket Bera.
\newblock Dl3dv-10k: A large-scale scene dataset for deep learning-based 3d
  vision.
\newblock \emph{arXiv preprint arXiv:2312.16256}, 2023.

\bibitem[Lu et~al.(2026)Lu, Fang, Lim, Wu, Wang, Chen, Qian, Liao, Chow, Kong,
  Huang, Yang, Yang, Huang, Liang, Wang, Wang, Li, Chen, Wang, Ooi, Shou, and
  Yan]{lu2026orbia}
Dongyue Lu, Guian Fang, Hur Lim, Yonggang Wu, Yanrong Wang, Hongshan Chen,
  Shengju Qian, Yue Liao, Wei Chow, Lingdong Kong, Tianxin Huang, Yu Yang,
  Hongji Yang, Junchao Huang, Ao Liang, Yihao Wang, Zihan Wang, Rong Li, Hanlin
  Chen, Xin Wang, Wei~Tsang Ooi, Mike~Zheng Shou, and Shuicheng Yan.
\newblock {Orbia: Do Generated Videos Form a Consistent 3D World?}
\newblock \emph{arXiv preprint arXiv:2610.20693}, 2026.

\bibitem[Luo et~al.(2023)Luo, Tan, Patil, Gu, von Platen, Passos, Huang, Li,
  and Zhao]{Luo2023LCMLoRAAU}
Simian Luo, Yiqin Tan, Suraj Patil, Daniel Gu, Patrick von Platen, Apolin'ario
  Passos, Long-Bo Huang, Jian Li, and Hang Zhao.
\newblock Lcm-lora: A universal stable-diffusion acceleration module.
\newblock \emph{ArXiv}, abs/2311.05556, 2023.

\bibitem[Mao et~al.(2025)Mao, Lin, Li, Li, Peng, He, Pang, Chi, Qiao, and
  Zhang]{mao2025yume}
Xiaofeng Mao, Shaoheng Lin, Zhen Li, Chuanhao Li, Wenshuo Peng, Tong He,
  Jiangmiao Pang, Mingmin Chi, Yu Qiao, and Kaipeng Zhang.
\newblock Yume: An interactive world generation model.
\newblock \emph{arXiv preprint arXiv:2507.17744}, 2025.

\bibitem[{MiniMax}(2026)]{minimax2026h3}
{MiniMax}.
\newblock Minimax h3: An open model breaking the boundaries between tasks and
  modalities.
\newblock Official model release article, 2026.
\newblock Published July 31, 2026.

\bibitem[Parker-Holder and Fruchter(2025)]{parkerholder2025genie3}
Jack Parker-Holder and Shlomi Fruchter.
\newblock Genie 3: A new frontier for world models.
\newblock Google DeepMind technical article, 2025.
\newblock Published August 5, 2025; accessed August 18, 2026.

\bibitem[{Riemann Dynamics}(2026)]{riemanndynamics2026matrixgame35}
{Riemann Dynamics}.
\newblock Matrix-game 3.5: Enhancing real-time streaming interactive world
  models with patch memory.
\newblock Technical report, Riemann Dynamics, 2026.
\newblock Technical report.

\bibitem[{Robbyant Team} et~al.(2026){Robbyant Team}, Gao, Wang, Zeng, Zhu,
  Cheng, Li, Wang, Xu, Ma, Chen, Liu, Cheng, Yao, Zhu, Meng, Zheng, Bai, Chen,
  Shen, Yu, Zhu, Shen, and Ouyang]{robbyant2026lingbot}
{Robbyant Team}, Zelin Gao, Qiuyu Wang, Yanhong Zeng, Jiapeng Zhu, Ka~Leong
  Cheng, Yixuan Li, Hanlin Wang, Yinghao Xu, Shuailei Ma, Yihang Chen, Jie Liu,
  Yansong Cheng, Yao Yao, Jiayi Zhu, Yihao Meng, Kecheng Zheng, Qingyan Bai,
  Jingye Chen, Zehong Shen, Yue Yu, Xing Zhu, Yujun Shen, and Hao Ouyang.
\newblock Advancing open-source world models.
\newblock \emph{arXiv preprint arXiv:2601.20540}, 2026.

\bibitem[Shah et~al.(2026)Shah, Ruiz, Cole, Lu, Lazebnik, Li, and
  Jampani]{shah2026ziplorasubjectstyleeffectively}
Viraj Shah, Nataniel Ruiz, Forrester Cole, Erika Lu, Svetlana Lazebnik,
  Yuanzhen Li, and Varun Jampani.
\newblock Ziplora: Any subject in any style by effectively merging loras, 2026.

\bibitem[Sun et~al.(2025)Sun, Zhang, Wang, Wu, Wang, Wang, Wang, Zhang, Wang,
  and Guo]{sun2025worldplay}
Wenqiang Sun, Haiyu Zhang, Haoyuan Wang, Junta Wu, Zehan Wang, Zhenwei Wang,
  Yunhong Wang, Jun Zhang, Tengfei Wang, and Chunchao Guo.
\newblock Worldplay: Towards long-term geometric consistency for real-time
  interactive world modeling.
\newblock \emph{arXiv preprint arXiv:2512.14614}, 2025.

\bibitem[Tang et~al.(2026)Tang, Liu, Li, Wu, Yang, Zhao, Gong, Yuan, Shao,
  Zhang, and Lu]{tang2026hunyuangamecraft2instructionfollowinginteractivegame}
Junshu Tang, Jiacheng Liu, Jiaqi Li, Longhuang Wu, Haoyu Yang, Penghao Zhao,
  Siruis Gong, Xiang Yuan, Shuai Shao, Linfeng Zhang, and Qinglin Lu.
\newblock Hunyuan-gamecraft-2: Instruction-following interactive game world
  model, 2026.

\bibitem[Team et~al.(2026)Team, Bai, Bai, Bao, C., Cai, Cai, Cao, Cao, Chai,
  Charles, Che, Chen, Chen, Chen, Chen, Chen, Chen, Chen, Chen, Chen, Chen,
  Chen, Chen, Chen, Chen, Chen, Chen, Chen, Chen, Chen, Chen, Cheng, Cheng,
  Cui, Cui, Dai, Deng, Ding, Ding, Ding, Dong, Dong, Dong, Dong, Du, Du, Du,
  Du, Du, Fan, Feng, Feng, Feng, Fu, Fu, Gao, Gao, Gao, Gao, Gao, Geng, Gong,
  Gong, Gong, Gong, Gu, Gu, Guan, Guo, Guo, Guo, Guo, Hao, Hao, Hao, He, He,
  He, He, He, He, He, He, He, Hong, Hong, Hu, Hu, Hu, Hu, Hu, Hu, Hua, Huang,
  Huang, Huang, Huang, Huang, Huang, Huang, Huang, Hui, Jia, Jiang, Jiang,
  Jiang, Jin, Jin, Jing, Kong, Lai, Li, Li, Li, Li, Li, Li, Li, Li, Li, Li, Li,
  Li, Li, Li, Li, Li, Li, Li, Li, Li, Li, Li, Li, Li, Lin, Lin, Lin, Lin, Lin,
  Liu, Liu, Liu, Liu, Liu, Liu, Liu, Liu, Liu, Liu, Liu, Liu, Liu, Liu, Liu,
  Lu, Lu, Lu, Lu, Lu, Luo, Luo, Luo, Luo, Lyu, Lyu, Mao, Mei, Men, Ni, Niu,
  Pan, Peng, Qi, Qin, Qin, Qin, Qiu, Qiu, Qiu, Qu, Qu, Shang, Shao, Shen, Shi,
  Shi, Shi, Shi, Siu, Song, Song, Su, Su, Su, Sui, Sun, Sun, Sun, Sun, Sun,
  Sun, Tai, Tang, Tang, Tang, Tang, Tian, Tian, Tian, Tu, Wang, Wang, Wang,
  Wang, Wang, Wang, Wang, Wang, Wang, Wang, Wang, Wang, Wang, Wang, Wang, Wang,
  Wang, Wang, Wang, Wang, Wang, Wang, Wang, Wang, Wang, Wang, Wang, Wang, Wang,
  Wang, Wang, Wang, Wang, Wang, Wang, Wang, Wang, Wang, Wang, Wang, Wang, Wei,
  Wei, Wei, Wen, Wu, Wu, Wu, Wu, Wu, Wu, Wu, Wu, Wu, Xian, Xiang, Xiang, Xiao,
  Xiao, Xiao, Xie, Xie, Xie, Xie, Xing, Xiong, Xu, Xu, Xu, Xu, Xu, Xu, Xu, Xu,
  Xu, Xu, Xu, Xu, Xu, Xu, Xu, Xu, Xu, Xu, Xue, Yan, Yan, Yang, Yang, Yang,
  Yang, Yang, Yang, Yang, Yang, Yang, Yang, Yang, Yang, Yang, Yang, Yang, Yang,
  Yao, Ye, Ye, Ye, Ye, Yin, Yin, Yin, Yu, Yu, Yu, Yu, Yu, Yu, Yuan, Yuan, Yue,
  Yue, Yue, Zha, Zhan, Zhang, Zhang, Zhang, Zhang, Zhang, Zhang, Zhang, Zhang,
  Zhang, Zhang, Zhang, Zhang, Zhang, Zhang, Zhang, Zhang, Zhang, Zhang, Zhang,
  Zhang, Zhang, Zhang, Zhang, Zhang, Zhang, Zhang, Zhang, Zhang, Zhang, Zhang,
  Zhang, Zhao, Zhao, Zhao, Zhao, Zhao, Zhao, Zhao, Zhao, Zhao, Zhao, Zhao,
  Zheng, Zheng, Zheng, Zheng, Zheng, Zhong, Zhong, Zhong, Zhou, Zhou, Zhou,
  Zhou, Zhou, Zhou, Zhou, Zhu, Zhu, Zhu, Zhu, Zhu, Zhu, Zhuang, Zhuang, and
  Zu]{kimiteam2026kimik3openfrontier}
Kimi Team, Tongtong Bai, Yifan Bai, Yiping Bao, M. C., Jianfeng Cai, Xinyuan
  Cai, Peizhou Cao, Yuxuan Cao, Ziwei Chai, Y. Charles, H.~S. Che, Guanduo
  Chen, Guangyu Chen, Guanzheng Chen, Huarong Chen, Jia Chen, Jianlong Chen,
  Jun Chen, Kexin Chen, Peng Chen, Ruijue Chen, Wentao Chen, Xin Chen, Yang
  Chen, Yanru Chen, Yifei Chen, Yingjiang Chen, Yuankun Chen, Yujie Chen,
  Yutian Chen, Zhirong Chen, Dazhi Cheng, Yean Cheng, Jialei Cui, Jingbing Cui,
  Anqi Dai, Jiaqi Deng, Hao Ding, Rui Ding, Shaofeng Ding, Mengfan Dong,
  Mengnan Dong, Yuhao Dong, Yuxin Dong, Angang Du, Chenzhuang Du, Dikang Du,
  Jusen Du, Yulun Du, Yu Fan, Jing Feng, Qiulin Feng, Yichen Feng, Kelin Fu,
  Qiang Fu, Fuxuan Gao, Hongcheng Gao, Jingyue Gao, Tong Gao, Weijia Gao,
  Shangyi Geng, Jie Gong, Linhu Gong, Shengao Gong, Xiaochen Gong, Qizheng Gu,
  Yicheng Gu, Shuhao Guan, Haiqing Guo, Shiqi Guo, Xiang Guo, Zhengyan Guo,
  Beixi Hao, Wenxin Hao, Xiaoru Hao, Dailan He, Haotian He, Lehan He, Qi He,
  Weiran He, Xinran He, Xinyi He, Yibo He, Yunjia He, Chao Hong, Tiange Hong,
  Hao Hu, Jiaxi Hu, Ruikun Hu, Weiming Hu, Yangyang Hu, Zhenxing Hu, Liang Hua,
  Jinbin Huang, Ke Huang, Ruiyuan Huang, Siying Huang, Weixiao Huang, Yan
  Huang, Zhengjie Huang, Zhiqi Huang, Yulong Hui, Chaobo Jia, Yutong Jiang,
  Zhejun Jiang, Zuoyou Jiang, Wenyi Jin, Xinyi Jin, Yu Jing, Huanjun Kong,
  Guokun Lai, Aidi Li, Cheng Li, Chengyuan Li, Cong Li, Fang Li, Guanyu Li,
  Haoyang Li, Jia Li, Junxiong Li, Lei Li, Letian Li, Lincan Li, Weihong Li,
  Wentao Li, Xintong Li, Yang Li, Yishen Li, Yiwei Li, Yuxiao Li, Zhaowei Li,
  Zhaoxi Li, Zheming Li, Zhengxiao Li, Zhiyuan Li, Jiawei Lin, Xiaohan Lin,
  Yibo Lin, Zichao Lin, Ziyan Lin, Bill Liu, Boxiao Liu, Chuan Liu, Liang Liu,
  Shaowei Liu, Shudong Liu, Shuran Liu, Tianwei Liu, Weizhou Liu, Yangyang Liu,
  Yanming Liu, Yibo Liu, Yipeng Liu, Zhengying Liu, Zhiheng Liu, Enzhe Lu,
  Haoyu Lu, Linqiang Lu, Tingzhan Lu, Zhiyuan Lu, Aotian Luo, G. Luo, Junyu
  Luo, Yifan Luo, B. Lyu, Wenzhou Lyu, Shaoguang Mao, Yuan Mei, Xin Men,
  Minqing Ni, Yixuan Niu, Siyuan Pan, Shujun Peng, Zhangyang Qi, Ruoyu Qin,
  ZeChao Qin, Zeyu Qin, Haiquan Qiu, Jianxin Qiu, Jiezhong Qiu, Bowen Qu, Yuhao
  Qu, Zeyu Shang, Youbo Shao, Han Shen, Jincheng Shi, Juanfeng Shi, Lidong Shi,
  Shengyuan Shi, Wingchun Siu, Pengwei Song, Xiaoxi Song, Jianlin Su, Yunfeng
  Su, Zhaochen Su, Lin Sui, Jingsong Sun, Junyao Sun, Shaoning Sun, Shuzhe Sun,
  Tongyu Sun, Yujun Sun, Yunpeng Tai, Chuning Tang, Heyi Tang, Sirui Tang,
  Zecheng Tang, Chaoran Tian, Rongpeng Tian, Yu Tian, Wei Tu, Chensi Wang,
  Chuang Wang, Chunjie Wang, Dinglu Wang, Feng Wang, Hailong Wang, Haiming
  Wang, Hao Wang, Hao Wang, Huaqing Wang, Hui Wang, Jiayi Wang, Jinglong Wang,
  Jinhong Wang, Jiuzheng Wang, Linian Wang, Shaobo Wang, Shenzhi Wang, Shuyi
  Wang, Si Wang, Siyuan Wang, Tianfu Wang, Wenjue Wang, Xingran Wang, Xinmei
  Wang, Xinyuan Wang, Xusheng Wang, Yalin Wang, Yangkun Wang, Yao Wang, Yaoyu
  Wang, Yejie Wang, Yiqin Wang, Yucheng Wang, Yuzhi Wang, Zhaoji Wang, Zhaowei
  Wang, Zhengtao Wang, Zhenhao Wang, Zhongsheng Wang, Zifan Wang, Chu Wei, Ming
  Wei, Shouxin Wei, Zichen Wen, Fan Wu, Haoning Wu, Rucong Wu, Wenhao Wu,
  Xiaoxue Wu, Yingcong Wu, Yongqi Wu, Yuxin Wu, Zijian Wu, Xinglang Xian,
  Chenxuan Xiang, Yuye Xiang, Bocheng Xiao, Chenjun Xiao, Xin Xiao, Jin Xie,
  Xiaotong Xie, Yifeng Xie, Zhe Xie, Bowei Xing, Yiming Xiong, Baosheng Xu,
  Boyu Xu, Jiale Xu, Jianfan Xu, Jing Xu, Jinjing Xu, L.~H. Xu, Qingtao Xu,
  Shuyao Xu, Suting Xu, Tiantian Xu, Tianxiang Xu, Weixin Xu, Xinran Xu,
  Yangchuan Xu, Ye Xu, Yueni Xu, Ziyao Xu, Haonan Xue, Junjie Yan, Yaoyao Yan,
  Fan Yang, Guangyao Yang, Hao Yang, Junwei Yang, Ruoyu Yang, Wenjie Yang,
  Xiaofei Yang, Xinyu Yang, Yi Yang, Yiling Yang, Ying Yang, Yuchen Yang, Zhen
  Yang, Zhilin Yang, Zian Yang, Zuhao Yang, Haotian Yao, Dan Ye, Haoran Ye,
  Wenjie Ye, Zhanbo Ye, Bohong Yin, Haoxiang Yin, Xietong Yin, Chengzhen Yu,
  Haozhen Yu, Longhui Yu, Shengnan Yu, Shuying Yu, Tianxiang Yu, Enming Yuan,
  Mengjie Yuan, Tongtian Yue, Wei Yue, Yang Yue, Dunyuan Zha, Haobing Zhan,
  B.~H. Zhang, Dehao Zhang, Fei Zhang, Hao Zhang, Haoyuan Zhang, Huanyu Zhang,
  Jiapei Zhang, Jiaxuan Zhang, Jin Zhang, Kaiyi Zhang, Miaozhen Zhang, Puqi
  Zhang, Qinglei Zhang, Rong Zhang, Rui Zhang, Shaoshuai Zhang, Shiyi Zhang,
  Xiaobin Zhang, Xiaoyun Zhang, Y. Zhang, Yangkun Zhang, Ye Zhang, Yichi Zhang,
  Yikun Zhang, Yizhi Zhang, Yongting Zhang, Yu Zhang, Yutao Zhang, Yutong
  Zhang, Zheng Zhang, Zijing Zhang, Bin Zhao, Chenguang Zhao, Feifan Zhao,
  Jinglun Zhao, Jinxiang Zhao, Shuai Zhao, Wenshuo Zhao, Xiangyu Zhao, Xuanle
  Zhao, Yikai Zhao, Zijia Zhao, Haozhi Zheng, Huabin Zheng, Ruihan Zheng,
  Shaojie Zheng, Tengyang Zheng, Haofeng Zhong, Lei Zhong, Longguang Zhong, M.
  Zhou, Qiankang Zhou, Runjie Zhou, Ruozhang Zhou, Xinyu Zhou, Yiqiao Zhou,
  Zaida Zhou, Jinguo Zhu, Liya Zhu, Xinhao Zhu, Yangjunfeng Zhu, Yuxuan Zhu,
  Zhen Zhu, Chen Zhuang, Weiyu Zhuang, and Xinxing Zu.
\newblock Kimi k3: Open frontier intelligence, 2026.

\bibitem[Valevski et~al.(2024)Valevski, Leviathan, Arar, and
  Fruchter]{valevski2024gamengen}
Dani Valevski, Yaniv Leviathan, Moab Arar, and Shlomi Fruchter.
\newblock Diffusion models are real-time game engines.
\newblock \emph{arXiv preprint arXiv:2408.14837}, 2024.

\bibitem[Wang et~al.(2025{\natexlab{a}})Wang, Ouyang, Wang, Yu, Meng, Wang,
  Cheng, Ma, Bai, Li, Chen, Zeng, Zhu, Shen, and
  Chen]{wang2025worldcanvaspaintingpromptable}
Hanlin Wang, Hao Ouyang, Qiuyu Wang, Yue Yu, Yihao Meng, Wen Wang, Ka~Leong
  Cheng, Shuailei Ma, Qingyan Bai, Yixuan Li, Cheng Chen, Yanhong Zeng, Xing
  Zhu, Yujun Shen, and Qifeng Chen.
\newblock The world is your canvas: Painting promptable events with reference
  images, trajectories, and text, 2025{\natexlab{a}}.

\bibitem[Wang et~al.(2025{\natexlab{b}})Wang, Yuan, Zheng, Lin, Gao, Chen, Bao,
  Zhang, Zeng, Zhou, Long, Zhu, Zhang, Cao, and Yao]{wang2025spatialvid}
Jiahao Wang, Yufeng Yuan, Rujie Zheng, Youtian Lin, Jian Gao, Lin-Zhuo Chen,
  Yajie Bao, Yi Zhang, Chang Zeng, Yanxi Zhou, Xiao-Xiao Long, Hao Zhu,
  Zhaoxiang Zhang, Xun Cao, and Yao Yao.
\newblock Spatialvid: A large-scale video dataset with spatial annotations.
\newblock \emph{arXiv preprint arXiv:2509.09676}, 2025{\natexlab{b}}.

\bibitem[Wang et~al.(2024)Wang, He, Li, Li, Yu, Ma, Li, Chen, Chen, Wang, He,
  Luo, Liu, Wang, Wang, and Qiao]{wang2023internvid}
Yi Wang, Yinan He, Yizhuo Li, Kunchang Li, Jiashuo Yu, Xin Ma, Xinhao Li, Guo
  Chen, Xinyuan Chen, Yaohui Wang, Conghui He, Ping Luo, Ziwei Liu, Yali Wang,
  Limin Wang, and Yu Qiao.
\newblock Internvid: A large-scale video-text dataset for multimodal
  understanding and generation.
\newblock In \emph{International Conference on Learning Representations}, 2024.

\bibitem[Wang et~al.(2026{\natexlab{a}})Wang, Zhong, Bai, Zhou, Shao, Cheng,
  Chen, Yang, and Xie]{wang2026exploringdatafreeloratransferability}
Yuchen Wang, Wenliang Zhong, Lichen Bai, Zikai Zhou, Shitong Shao, Bojun Cheng,
  Shuo Chen, Shuo Yang, and Zeke Xie.
\newblock Exploring data-free lora transferability for video diffusion models,
  2026{\natexlab{a}}.

\bibitem[Wang et~al.(2026{\natexlab{b}})Wang, Liu, Li, Huang, Xu, Kang, An,
  Wang, Jiang, Wei, Xietian, Pei, Hu, Jiang, Xue, Wang, Sun, Li, Ouyang, He,
  Liu, Li, and Zhou]{wang2026matrixgame3}
Zile Wang, Zexiang Liu, Jiaxing Li, Kaichen Huang, Baixin Xu, Fei Kang, Mengyin
  An, Peiyu Wang, Biao Jiang, Yichen Wei, Yidan Xietian, Jiangbo Pei, Liang Hu,
  Boyi Jiang, Hua Xue, Zidong Wang, Haofeng Sun, Wei Li, Wanli Ouyang,
  Xianglong He, Yang Liu, Yangguang Li, and Yahui Zhou.
\newblock Matrix-game 3.0: Real-time and streaming interactive world model with
  long-horizon memory.
\newblock \emph{arXiv preprint arXiv:2604.08995}, 2026{\natexlab{b}}.

\bibitem[Xiao et~al.(2026)Xiao, Lan, Zhou, Ouyang, Yang, Zeng, and
  Pan]{xiao2026worldmemlongtermconsistentworld}
Zeqi Xiao, Yushi Lan, Yifan Zhou, Wenqi Ouyang, Shuai Yang, Yanhong Zeng, and
  Xingang Pan.
\newblock Worldmem: Long-term consistent world simulation with memory, 2026.

\bibitem[Xu et~al.(2025)Xu, Guo, Hu, Chu, Wang, He, Wang, Shi, He, Zhu, Lv,
  Wang, Guo, Wang, Ma, Zhang, Zhang, Hao, Guo, Yang, Zhang, Ma, Wei, Bai, Chen,
  Liu, Wang, Yang, Liu, Ren, Zheng, Men, Zhou, Yu, Yang, Yu, Zhou, and
  Lin]{xu2025qwen3omnitechnicalreport}
Jin Xu, Zhifang Guo, Hangrui Hu, Yunfei Chu, Xiong Wang, Jinzheng He, Yuxuan
  Wang, Xian Shi, Ting He, Xinfa Zhu, Yuanjun Lv, Yongqi Wang, Dake Guo, He
  Wang, Linhan Ma, Pei Zhang, Xinyu Zhang, Hongkun Hao, Zishan Guo, Baosong
  Yang, Bin Zhang, Ziyang Ma, Xipin Wei, Shuai Bai, Keqin Chen, Xuejing Liu,
  Peng Wang, Mingkun Yang, Dayiheng Liu, Xingzhang Ren, Bo Zheng, Rui Men, Fan
  Zhou, Bowen Yu, Jianxin Yang, Le Yu, Jingren Zhou, and Junyang Lin.
\newblock Qwen3-omni technical report, 2025.

\bibitem[Yang et~al.(2025)Yang, Huang, Chu, Xiao, Zhao, Wang, Li, Xie, Chen,
  Lu, Han, and Chen]{yang2025longliverealtimeinteractivelong}
Shuai Yang, Wei Huang, Ruihang Chu, Yicheng Xiao, Yuyang Zhao, Xianbang Wang,
  Muyang Li, Enze Xie, Yingcong Chen, Yao Lu, Song Han, and Yukang Chen.
\newblock Longlive: Real-time interactive long video generation, 2025.

\bibitem[Ye et~al.(2026)Ye, Lu, Jiang, Gu, Zhao, Liang, Pan, Zhang, Wu, and
  Wang]{ye2026mind}
Yixuan Ye, Xuanyu Lu, Yuxin Jiang, Yuchao Gu, Rui Zhao, Qiwei Liang, Jiachun
  Pan, Fengda Zhang, Weijia Wu, and {Alex Jinpeng} Wang.
\newblock Mind: Benchmarking memory consistency and action control in world
  models.
\newblock \emph{arXiv preprint arXiv:2602.08025}, 2026.

\bibitem[Yin et~al.(2024)Yin, Gharbi, Zhang, Shechtman, Durand, Freeman, and
  Park]{yin2024one}
Tianwei Yin, Micha{\"e}l Gharbi, Richard Zhang, Eli Shechtman, Fredo Durand,
  William~T Freeman, and Taesung Park.
\newblock One-step diffusion with distribution matching distillation.
\newblock In \emph{2024 IEEE/CVF Conference on Computer Vision and Pattern
  Recognition (CVPR)}, pages 6613--6623. IEEE, 2024.

\bibitem[Yin et~al.(2025)Yin, Zhang, Zhang, Freeman, Durand, Shechtman, and
  Huang]{yin2025slow}
Tianwei Yin, Qiang Zhang, Richard Zhang, William~T Freeman, Fredo Durand, Eli
  Shechtman, and Xun Huang.
\newblock From slow bidirectional to fast autoregressive video diffusion
  models.
\newblock In \emph{2025 IEEE/CVF Conference on Computer Vision and Pattern
  Recognition (CVPR)}, pages 22963--22974. IEEE, 2025.

\bibitem[Ying et~al.(2026)Ying, Hu, Ren, Li, Chen, Wang, Cao, Cai, and
  Ding]{ying2026wbench}
Kaining Ying, Hengrui Hu, Siyu Ren, Jiamu Li, Fengjiao Chen, Ziwen Wang, Xuezhi
  Cao, Xunliang Cai, and Henghui Ding.
\newblock Wbench: A comprehensive multi-turn benchmark for interactive video
  world model evaluation.
\newblock \emph{arXiv preprint arXiv:2605.25874}, 2026.

\bibitem[Yu et~al.(2026{\natexlab{a}})Yu, Liu, Hu, Yuan, Feng, Zhou, Huang,
  Wang, Zhao, Luo, and Shan]{yu2026worldcrafterconsistentvideoworld}
Wangbo Yu, Kunhao Liu, Wenbo Hu, Shenghai Yuan, Chaoran Feng, Haiyang Zhou,
  Yukun Huang, Yiran Wang, Wang Zhao, Yingmin Luo, and Ying Shan.
\newblock Worldcrafter: Consistent video world model with implicit 3d-aware
  memory, 2026{\natexlab{a}}.

\bibitem[Yu et~al.(2026{\natexlab{b}})Yu, Qian, Li, Wang, Yin, Chakaravarthy~P,
  Anthony, Ye, Li, Wan, and Garg]{yu2026mosaicmem}
Wei Yu, Runjia Qian, Yumeng Li, Liquan Wang, Songheng Yin, Sri~Siddarth
  Chakaravarthy~P, Dennis Anthony, Yang Ye, Yidi Li, Weiwei Wan, and Animesh
  Garg.
\newblock Mosaicmem: Hybrid spatial memory for controllable video world models.
\newblock \emph{arXiv preprint arXiv:2603.17117}, 2026{\natexlab{b}}.

\bibitem[Zhang et~al.(2023)Zhang, Rao, and
  Agrawala]{zhang2023addingconditionalcontroltexttoimage}
Lvmin Zhang, Anyi Rao, and Maneesh Agrawala.
\newblock Adding conditional control to text-to-image diffusion models, 2023.

\bibitem[Zhang et~al.(2026)Zhang, Li, Zhuang, Jin, Wang, Lu, Sun, Zhang, Li,
  Ma, Li, Liu, Su, Ma, Wu, Su, Ma, Zhang, Huang, Xue, Rao, and
  Duan]{zhang2026echowmopenenterableomnimodal}
Songchun Zhang, Yaowei Li, Junhao Zhuang, Weiyang Jin, Haoyu Wang, Xin Lu,
  Yilang Sun, Shiyi Zhang, Haoran Li, Xiaoxiao Ma, Yuming Li, Yijun Liu,
  Yaofeng Su, Yanwen Ma, Haoyu Wu, Zihan Su, Yue Ma, Lvmin Zhang, Haoyang
  Huang, Zeyue Xue, Anyi Rao, and Nan Duan.
\newblock Echowm: Open and enterable omnimodal world models, 2026.

\bibitem[Zhang et~al.(2025)Zhang, Peng, Wang, Wang, Zhu, Kang, Jiang, Gao, Li,
  Liu, and Zhou]{zhang2025matrixgame}
Yifan Zhang, Chunli Peng, Boyang Wang, Puyi Wang, Qingcheng Zhu, Fei Kang, Biao
  Jiang, Zedong Gao, Eric Li, Yang Liu, and Yahui Zhou.
\newblock Matrix-game: Interactive world foundation model.
\newblock \emph{arXiv preprint arXiv:2506.18701}, 2025.

\bibitem[Zhao et~al.(2026)Zhao, Zhu, Zheng, Zhou, Yan, Li, Yang, Li, and
  Zhu]{zhao2026causalforcingscalablefewstep}
Min Zhao, Hongzhou Zhu, Kaiwen Zheng, Zihan Zhou, Bokai Yan, Xinyuan Li, Xiao
  Yang, Chongxuan Li, and Jun Zhu.
\newblock Causal forcing++: Scalable few-step autoregressive diffusion
  distillation for real-time interactive video generation, 2026.

\bibitem[Zheng et~al.(2025)Zheng, Li, Zhou, and Li]{zheng2025realcam}
Guangcong Zheng, Teng Li, Xianpan Zhou, and Xi Li.
\newblock Realcam-vid: High-resolution video dataset with dynamic scenes and
  metric-scale camera movements.
\newblock \emph{arXiv preprint arXiv:2504.08212}, 2025.

\bibitem[Zhou et~al.(2023)Zhou, Liu, Xu, Iyer, Sun, Mao, Ma, Efrat, Yu, Yu,
  Zhang, Ghosh, Lewis, Zettlemoyer, and Levy]{zhou2023limaalignment}
Chunting Zhou, Pengfei Liu, Puxin Xu, Srini Iyer, Jiao Sun, Yuning Mao, Xuezhe
  Ma, Avia Efrat, Ping Yu, Lili Yu, Susan Zhang, Gargi Ghosh, Mike Lewis, Luke
  Zettlemoyer, and Omer Levy.
\newblock Lima: Less is more for alignment, 2023.

\bibitem[Zhou et~al.(2025)Zhou, Wang, Zhou, Chang, Guo, Li, Ma, Li, Wang, Zhu,
  Liu, Liu, Yang, Fu, Chen, Shen, Pang, Zhang, and He]{zhou2025omniworld}
Yang Zhou, Yifan Wang, Jianjun Zhou, Wenzheng Chang, Haoyu Guo, Zizun Li,
  Kaijing Ma, Xinyue Li, Yating Wang, Haoyi Zhu, Mingyu Liu, Dingning Liu,
  Jiange Yang, Zhoujie Fu, Junyi Chen, Chunhua Shen, Jiangmiao Pang, Kaipeng
  Zhang, and Tong He.
\newblock Omniworld: A multi-domain and multi-modal dataset for 4d world
  modeling.
\newblock \emph{arXiv preprint arXiv:2509.12201}, 2025.

\bibitem[Zhu et~al.(2026{\natexlab{a}})Zhu, Liu, Zhao, Ye, Chen, Yu, He, Han,
  and Xie]{zhu2026sanawm}
Haoyi Zhu, Haozhe Liu, Yuyang Zhao, Tian Ye, Junsong Chen, Jincheng Yu, Tong
  He, Song Han, and Enze Xie.
\newblock Sana-wm: Efficient minute-scale world modeling with hybrid linear
  diffusion transformer.
\newblock \emph{arXiv preprint arXiv:2605.15178}, 2026{\natexlab{a}}.

\bibitem[Zhu et~al.(2026{\natexlab{b}})Zhu, Zhao, He, Su, Li, and
  Zhu]{zhu2026causal}
Hongzhou Zhu, Min Zhao, Guande He, Hang Su, Chongxuan Li, and Jun Zhu.
\newblock Causal forcing: Autoregressive diffusion distillation done right for
  high-quality real-time interactive video generation.
\newblock \emph{arXiv preprint arXiv:2602.02214}, 2026{\natexlab{b}}.

\bibitem[Zhuang et~al.(2026)Zhuang, Zhang, Bian, Li, Luo, Liu, Jin, Zhang, He,
  Zhang, Li, Huang, Xue, and Duan]{zhuang2026selfgradientforcing}
Junhao Zhuang, Shiyi Zhang, Yuxuan Bian, Yaowei Li, Yawen Luo, Yijun Liu,
  Weiyang Jin, Songchun Zhang, Xianglong He, Xuying Zhang, Haoran Li, Haoyang
  Huang, Zeyue Xue, and Nan Duan.
\newblock Self gradient forcing: Native long video extrapolation, 2026.

\end{thebibliography}
}

\end{document}